%% file: full.tex
\pdfoutput=1
\documentclass[letterpaper]{article}
\usepackage[preprint]{aaai2027}
\usepackage[hyphens]{url}
\usepackage{graphicx}
\usepackage{natbib}
\usepackage{caption}
\input{shared/preamble}
\fullversiontrue
\newcommand{\extendedversionnote}{}
\usepackage{float}
\input{shared/frontmatter}

\copyrighttext{Extended version of the paper accepted at AAAI-27. Appendices~\mbox{\ref{app:reduction}--\ref{app:related}} add the complete proofs, the experimental details and a longer discussion of related work.}

\begin{document}
\maketitle

\input{shared/abstract}
\begin{links}
    \link{Code}{https://github.com/jiaruihub/qnsb}
\end{links}

\input{sections/1-introduction}
\input{sections/2-problem-setting}
\input{sections/3-quantum-mab}
\input{sections/4-coherence-window}
\input{sections/5-linear-bandits}
\input{sections/6-experiments}
\input{sections/7-conclusion}
\input{sections/acknowledgments}
\onecolumn
\raggedbottom
\appendix
\setcounter{secnumdepth}{3}
\renewcommand{\thesubparagraph}{\thesubsection.\arabic{subparagraph}}
\setcounter{figure}{0}\renewcommand{\thefigure}{S\arabic{figure}}
\setcounter{table}{0}\renewcommand{\thetable}{S\arabic{table}}
\setcounter{algorithm}{0}\renewcommand{\thealgorithm}{S\arabic{algorithm}}
\setcounter{definition}{0}\renewcommand{\thedefinition}{S\arabic{definition}}
\include{appendices}
\end{document}

%% file: shared/preamble.tex
\usepackage{algorithm}
\usepackage{algorithmic}
\usepackage{booktabs}
\usepackage{amsmath,amssymb,amsthm,mathtools}
\usepackage{tikz}
\usetikzlibrary{arrows.meta}

\newtheorem{theorem}{Theorem}
\newtheorem{lemma}{Lemma}
\newtheorem{proposition}{Proposition}

\newtheorem{assumption}{Assumption}
\theoremstyle{definition}
\newtheorem{definition}{Definition}

\newcommand{\Real}{\mathbb{R}}
\newcommand{\E}{\mathbb{E}}

\newcommand{\Tr}{\mathrm{Tr}}
\newcommand{\op}{\mathrm{op}}
\newcommand{\polylog}{\mathrm{polylog}}
\newcommand{\Otil}{\widetilde{O}}
\newcommand{\Thetil}{\widetilde{\Theta}}
\newcommand{\Omtil}{\widetilde{\Omega}}
\newcommand{\snorm}[1]{\lVert\sigma\rVert_{#1}}
\newcommand{\qmass}{Q_\sigma}
\newcommand{\A}{\mathcal{A}}
\newcommand{\Vpath}{\mathcal{V}}
\DeclareMathOperator*{\argmax}{arg\,max}
\newcommand{\tr}{\mathrm{tr}}

\newif\iffullversion

\newcommand{\sourav}[1]{\iffullversion{\color{blue}[Sourav: #1]}\else\ignorespaces\fi}

%% file: shared/frontmatter.tex
\title{Non-Stationary Quantum Bandits under a Variation Budget}
\newcommand{\authorcolumn}[1]{\makebox[0.31\textwidth]{#1}}
\newcommand{\affiliationcolumn}[1]{\parbox[t]{0.31\textwidth}{\centering #1}}
\author{%
    \authorcolumn{Jiarui Hu}%
    \authorcolumn{Sourav Chakraborty}%
    \authorcolumn{Lijun Chen}%
}
\affiliations{%
    \affiliationcolumn{Department of Computer Science\\University of Colorado Boulder\\hubery.hu@colorado.edu}%
    \affiliationcolumn{Department of Computer Science\\University of Colorado Boulder\\sourav.chakraborty@colorado.edu}%
    \affiliationcolumn{Department of Computer Science\\University of Colorado Boulder\\lijun.chen@colorado.edu}%
}

%% file: shared/abstract.tex
\begin{abstract}
We study stochastic multi-armed bandits whose mean rewards change over time. Quantum mean estimation can use fewer queries than classical sampling. It produces one estimate from many queries to the same arm. If the mean changes during the computation, the learner cannot give earlier queries less weight as it could with individual samples. We show that periodically restarting the learner preserves a quantum advantage. For $K$ arms with bounded rewards and known variation budget $V_T$, our algorithm achieves dynamic regret $\Otil(K+\sqrt{KV_TT})$ over $T$ rounds. We assume each reward oracle is Lipschitz in the arm's mean. In the moderate-drift regime, our bound improves the classical $T^{2/3}$ dependence to $\sqrt T$, optimal up to logarithmic factors for learners that query one arm at a time. We also learn the restart interval for unknown $V_T$, give a conditional reduction for quantum linear bandits, and test the predicted scaling in simulations.
\end{abstract}

%% file: sections/1-introduction.tex
\section{Introduction}\label{sec:intro}

A news site that recommends an article learns whether the reader clicks on it. It never learns whether the same reader would have clicked on a different article. As readers' interests shift, yesterday's clicks become less informative. Classical algorithms can discard or down-weight old observations.

With quantum access to a reward distribution, a learner can estimate its mean with fewer queries than classical sampling requires \citep{wan2023quantum}. Does this advantage persist when the mean changes during estimation?

In the classical stochastic multi-armed bandit (MAB) problem \citep{robbins1952some,lai1985asymptotically,auer2002finite,slivkins2019introduction}, a learner chooses one of $K$ arms in each of $T$ rounds and observes only the reward of the chosen arm. Bandit algorithms are used in clinical trials \citep{thompson1933likelihood,villar2015multi}\iffullversion, recommendation \citep{li2010contextual} and channel allocation in wireless networks \citep{gai2010learning}\else{} and recommendation \citep{li2010contextual}\fi. Linear bandits allow the learner to share information across arms \citep{dani2008linear,lattimore2020bandit}. Other variants restrict the learner to moves along a changing graph \citep{chakraborty2026learning} or let a principal pay myopic agents to explore \citep{frazier2014incentivizing,chakraborty2024incentivized}.

When expected rewards change over time, the best arm can change too. We measure performance by \emph{dynamic regret}, the cumulative gap in expected reward between the best arm in each round and the arm the learner chooses. The variation budget $V_T$ of \citet{besbes2014nonstationary} bounds the total change in the vector of mean rewards, allowing both gradual drift and abrupt jumps. Other models count change points \citep{garivier2011switching,auer2019adaptively}. For bounded rewards the classical minimax dynamic regret is $\Thetil((KV_T)^{1/3}T^{2/3})$ in the moderate-drift regime $\sqrt{K/T}\lesssim V_T\lesssim T/K$ (Appendix~\ref{app:moderate}).\extendedversionnote

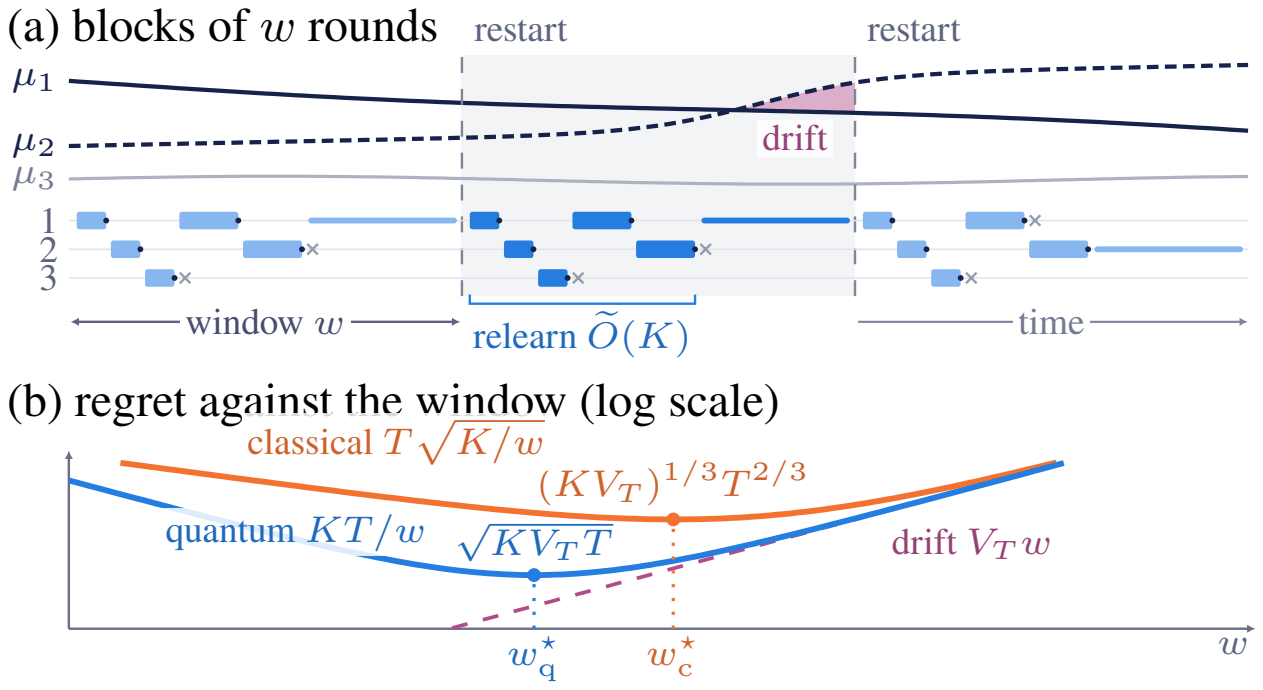
\begin{figure}[t]
\centering
\input{figures/coherence_window}
\caption{(a) Every $w$ rounds the learner discards its estimates and quantum state. Each bar is one coherent request to one arm, measured at its end. Shaded: the drift cost after arm~2 overtakes arm~1. (b) Cheaper relearning shortens the best window and lowers regret. Illustration with $K=4$, $T=10^6$, $V_T=10^2$; labels omit constants.}
\label{fig:coherence-window}
\end{figure}

Why does the exponent $2/3$ arise? A learner that restarts every $w$ rounds must relearn the best arm in each block, and in a long block it may keep playing an arm that is no longer best (Figure~\ref{fig:coherence-window}a). Classically, learning $K$ arms in one block costs $\Theta(\sqrt{Kw})$ regret. Over $T$ rounds the learning cost $T\sqrt{K/w}$ balances the drift cost $V_Tw$ at $w\asymp(T\sqrt K/V_T)^{2/3}$, giving $(KV_T)^{1/3}T^{2/3}$.

Quantum access reduces the cost of learning. A \emph{quantum reward oracle} prepares a quantum state that yields a sample from the arm's reward distribution when measured. Quantum Monte Carlo methods can query the same arm repeatedly within one computation without measuring the reward after each query. The queries are \emph{coherent} because the algorithm retains the quantum state between calls. Measuring the final state gives an estimate of the arm's mean reward.

For an arm with standard deviation $\sigma$, quantum mean estimation achieves additive error $\varepsilon$ with $O(\sigma/\varepsilon)$ queries, compared with $O(\sigma^2/\varepsilon^2)$ classical samples \citep{montanaro2015quantum,kothari2023mean}. An arm whose mean is $\Delta$ below the best can then be ruled out after about $\sigma/\Delta$ queries. This costs about $\sigma$ in regret even for small $\Delta$, compared with $\sigma^2/\Delta$ classically. For stationary bandits, \citet{wan2023quantum} use this speedup to achieve regret that grows only polylogarithmically with $T$. As in their model, a classical learning rule chooses which arm to query based on past measurement outcomes (Definition~\ref{def:oracle}).

Drift poses two problems. First, the learner can discard an estimate or give it less weight, but it cannot change the contribution of an individual query after measurement. Second, the oracle may change during estimation. Repeating the computation need not remove the resulting error.

We show that the quantum advantage persists if the learner restarts at suitable intervals. We run a stationary quantum bandit algorithm in blocks of $w$ rounds and call $w$ the \emph{coherence window}. Since the stationary algorithm's regret grows only polylogarithmically with the block length, relearning costs $\Otil(K)$ per block. Balancing the total learning cost $KT/w$ against the drift cost $V_Tw$ gives $w^\star\asymp\sqrt{KT/V_T}$ and dynamic regret $\Otil(\sqrt{KV_TT})$ in the moderate-drift regime (Figure~\ref{fig:coherence-window}b). We charge each block only for variation within it, so the changes can occur at any time.

Table~\ref{tab:rates} summarizes our four results. For known $V_T$, Theorem~\ref{thm:mab-ub} gives dynamic regret $\Otil(K+\sqrt{KV_TT})$ for every budget. We assume that a small change in an arm's mean causes at most a proportional change in its reward oracle (Assumption~\ref{ass:oracle-smooth}). A family of two-point rewards satisfies this condition and also gives our lower bound. In the moderate-drift regime, Theorem~\ref{thm:mab-lb} shows that the rate is optimal up to logarithmic factors for learners that query one arm at a time, even if they retain quantum memory across arm switches. For unequal standard deviation bounds $\sigma_k$, the lower bound replaces $K$ by $\snorm1=\sum_k\sigma_k$.

When $V_T$ is unknown, Theorem~\ref{thm:bob} gives regret $\Otil(\sqrt{KV_TT}+K^{1/3}T^{2/3})$. A second bandit algorithm learns which window to use. We give it feedback by measuring extra queries to the same arm without disturbing the ongoing computation (Section~\ref{sec:bob}). Theorem~\ref{thm:lin} extends the restart argument to quantum linear bandits. A stationary subroutine of complexity $C_d$ yields $\Otil(C_d+\sqrt{C_dB_TT})$ if it remains stable under drift within a block. We do not verify this condition for a particular algorithm.

The restart strategy itself is classical. Our analysis bounds the error of quantum estimates under drift (Lemma~\ref{lem:drift}) and shows how the lower cost of relearning changes the optimal restart interval. Section~\ref{sec:exp} tests the predicted scaling.

\subsection{Related Work}
\citet{besbes2014nonstationary,besbes2015nonstationary} developed the variation-budget model and established its classical minimax rate. Later work considers how to adapt when the learner does not know how much the rewards will change. \citet{cheung2019nonstationary} use a second bandit algorithm to select a window. \citet{auer2019adaptively} attain optimal switching regret without knowing the number of changes. \citet{wei2021nonstationary} show how to turn a suitable stationary algorithm into one with optimal dynamic regret. These methods limit the influence of old data through windows, restarts or adaptive weighting. In our setting, quantum estimation makes frequent restarts less costly.

Early work on quantum bandits focused on exploration and best-arm identification \citep{casale2020quantum,wang2021quantum}. For stationary MAB and linear bandits, \citet{wan2023quantum} showed that quantum mean estimation yields cumulative regret that grows only polylogarithmically with the horizon. Later work extended this approach to heavy-tailed rewards \citep{wu2023quantum} and Lipschitz action spaces \citep{yi2025quantum}. For sparse linear bandits, \citet{HuSparse2025} use smoothed exploration, while \citet{hu2027sparse} test groups of coordinates to identify which ones affect rewards. We study how long quantum estimates remain useful when rewards change over time.

The form of access matters. In the channel model studied by \citet{buchholz2025multiarmed}, a quantum learner needs as many queries as a classical learner. We assume access to unitary oracles and their inverses, as in \citet{wan2023quantum}. In a separate model, the environment is an unknown quantum state and the actions are measurements \citep{lumbreras2022multiarmed}. In our model, each arm's oracle encodes a classical reward distribution that can change over time. Appendix~\ref{app:related} discusses related work in more detail.

\begin{table*}[t]
\centering
\begin{tabular}{llll}
\toprule
Setting & Classical (known $V_T$) & This work (known $V_T$) & This work (unknown $V_T$)\\
\midrule
MAB, budget $V_T$ & $\Thetil((KV_T)^{1/3}T^{2/3})$ & $\Otil(K+\sqrt{KV_TT})$, $\Omtil(\sqrt{\snorm1V_TT})$ & $\Otil(\sqrt{KV_TT}+K^{1/3}T^{2/3})$\\
Linear, budget $B_T$ & $\Omega(d^{2/3}B_T^{1/3}T^{2/3})$ & $\Otil(d^2+d\sqrt{B_TT})$, $\Omega(\sqrt{dB_TT})$ & ---\\
\bottomrule
\end{tabular}
\caption{Dynamic-regret rates, with $\snorm1=\sum_k\sigma_k$; $\Otil$, $\Omtil$ and $\Thetil$ hide polylogarithmic factors. The classical MAB rate \citep{besbes2014nonstationary} is for the moderate-drift regime, and the classical linear entry is the lower bound of \citet{cheung2019nonstationary}. For constant-order deviations the quantum MAB bounds match up to logarithmic factors over the range of Theorem~\ref{thm:mab-lb}. Our upper bounds use Assumption~\ref{ass:oracle-smooth}. The linear result also requires the stability condition in Theorem~\ref{thm:lin}. The lower bounds hold for learners that query one arm at a time.}
\label{tab:rates}
\end{table*}

%% file: figures/coherence_window.tex
\definecolor{cwq}{RGB}{37,125,224}
\definecolor{cwc}{RGB}{244,114,48}
\definecolor{cwd}{RGB}{176,76,138}
\definecolor{cwn}{RGB}{22,34,74}
\begin{tikzpicture}[x=1cm,y=1cm,>={Latex[length=1.6pt,width=1.6pt]},
  every node/.style={font=\scriptsize,inner sep=1pt},
  lab/.style={fill=white,fill opacity=0.85,text opacity=1}]
\node[anchor=base west,font=\footnotesize] at (0.000,4.190) {(a) blocks of $w$ rounds};
\fill[cwn!5] (3.050,2.500) rectangle (5.650,4.090);
\fill[cwd!45] (4.855,3.730) -- (4.875,3.735) -- (4.895,3.740) -- (4.915,3.746) -- (4.935,3.751) -- (4.955,3.756) -- (4.975,3.761) -- (4.994,3.766) -- (5.014,3.771) -- (5.034,3.777) -- (5.054,3.782) -- (5.074,3.787) -- (5.094,3.792) -- (5.114,3.797) -- (5.133,3.803) -- (5.153,3.808) -- (5.173,3.813) -- (5.193,3.818) -- (5.213,3.823) -- (5.233,3.828) -- (5.253,3.833) -- (5.273,3.837) -- (5.292,3.842) -- (5.312,3.847) -- (5.332,3.851) -- (5.352,3.856) -- (5.372,3.860) -- (5.392,3.865) -- (5.412,3.869) -- (5.431,3.873) -- (5.451,3.877) -- (5.471,3.881) -- (5.491,3.885) -- (5.511,3.889) -- (5.531,3.893) -- (5.551,3.896) -- (5.571,3.900) -- (5.590,3.903) -- (5.610,3.906) -- (5.630,3.910) -- (5.650,3.913) -- (5.650,3.712) -- (5.630,3.712) -- (5.610,3.713) -- (5.590,3.713) -- (5.571,3.714) -- (5.551,3.714) -- (5.531,3.715) -- (5.511,3.715) -- (5.491,3.716) -- (5.471,3.716) -- (5.451,3.717) -- (5.431,3.717) -- (5.412,3.718) -- (5.392,3.718) -- (5.372,3.719) -- (5.352,3.719) -- (5.332,3.720) -- (5.312,3.720) -- (5.292,3.721) -- (5.273,3.721) -- (5.253,3.722) -- (5.233,3.722) -- (5.213,3.722) -- (5.193,3.723) -- (5.173,3.723) -- (5.153,3.724) -- (5.133,3.724) -- (5.114,3.725) -- (5.094,3.725) -- (5.074,3.726) -- (5.054,3.726) -- (5.034,3.726) -- (5.014,3.727) -- (4.994,3.727) -- (4.975,3.728) -- (4.955,3.728) -- (4.935,3.729) -- (4.915,3.729) -- (4.895,3.730) -- (4.875,3.730) -- (4.855,3.730) -- cycle;
\draw[cwn!35,line width=0.6pt] (0.450,3.275) -- (0.515,3.276) -- (0.580,3.278) -- (0.645,3.279) -- (0.710,3.280) -- (0.775,3.282) -- (0.840,3.283) -- (0.905,3.284) -- (0.970,3.285) -- (1.035,3.286) -- (1.100,3.287) -- (1.165,3.288) -- (1.230,3.289) -- (1.295,3.290) -- (1.360,3.291) -- (1.425,3.291) -- (1.490,3.292) -- (1.555,3.292) -- (1.620,3.293) -- (1.685,3.293) -- (1.750,3.293) -- (1.815,3.293) -- (1.880,3.293) -- (1.945,3.293) -- (2.010,3.293) -- (2.075,3.292) -- (2.140,3.292) -- (2.205,3.291) -- (2.270,3.291) -- (2.335,3.290) -- (2.400,3.289) -- (2.465,3.289) -- (2.530,3.288) -- (2.595,3.287) -- (2.660,3.286) -- (2.725,3.285) -- (2.790,3.283) -- (2.855,3.282) -- (2.920,3.281) -- (2.985,3.279) -- (3.050,3.278) -- (3.115,3.277) -- (3.180,3.275) -- (3.245,3.274) -- (3.310,3.272) -- (3.375,3.271) -- (3.440,3.269) -- (3.505,3.267) -- (3.570,3.266) -- (3.635,3.264) -- (3.700,3.263) -- (3.765,3.261) -- (3.830,3.260) -- (3.895,3.258) -- (3.960,3.257) -- (4.025,3.255) -- (4.090,3.254) -- (4.155,3.252) -- (4.220,3.251) -- (4.285,3.250) -- (4.350,3.249) -- (4.415,3.248) -- (4.480,3.247) -- (4.545,3.246) -- (4.610,3.245) -- (4.675,3.244) -- (4.740,3.243) -- (4.805,3.243) -- (4.870,3.242) -- (4.935,3.241) -- (5.000,3.241) -- (5.065,3.241) -- (5.130,3.241) -- (5.195,3.241) -- (5.260,3.241) -- (5.325,3.241) -- (5.390,3.241) -- (5.455,3.241) -- (5.520,3.241) -- (5.585,3.242) -- (5.650,3.242) -- (5.715,3.243) -- (5.780,3.244) -- (5.845,3.245) -- (5.910,3.246) -- (5.975,3.246) -- (6.040,3.248) -- (6.105,3.249) -- (6.170,3.250) -- (6.235,3.251) -- (6.300,3.252) -- (6.365,3.254) -- (6.430,3.255) -- (6.495,3.256) -- (6.560,3.258) -- (6.625,3.259) -- (6.690,3.261) -- (6.755,3.263) -- (6.820,3.264) -- (6.885,3.266) -- (6.950,3.267) -- (7.015,3.269) -- (7.080,3.270) -- (7.145,3.272) -- (7.210,3.273) -- (7.275,3.275) -- (7.340,3.276) -- (7.405,3.278) -- (7.470,3.279) -- (7.535,3.281) -- (7.600,3.282) -- (7.665,3.283) -- (7.730,3.284) -- (7.795,3.286) -- (7.860,3.287) -- (7.925,3.288) -- (7.990,3.289) -- (8.055,3.289) -- (8.120,3.290) -- (8.185,3.291) -- (8.250,3.291);
\node[anchor=east,text=cwn!60] at (0.420,3.275) {$\mu_3$};
\draw[cwn,line width=0.8pt] (0.450,3.924) -- (0.515,3.919) -- (0.580,3.915) -- (0.645,3.911) -- (0.710,3.906) -- (0.775,3.902) -- (0.840,3.898) -- (0.905,3.893) -- (0.970,3.889) -- (1.035,3.885) -- (1.100,3.881) -- (1.165,3.876) -- (1.230,3.872) -- (1.295,3.868) -- (1.360,3.864) -- (1.425,3.860) -- (1.490,3.856) -- (1.555,3.852) -- (1.620,3.848) -- (1.685,3.844) -- (1.750,3.840) -- (1.815,3.837) -- (1.880,3.833) -- (1.945,3.829) -- (2.010,3.826) -- (2.075,3.822) -- (2.140,3.819) -- (2.205,3.816) -- (2.270,3.812) -- (2.335,3.809) -- (2.400,3.806) -- (2.465,3.803) -- (2.530,3.800) -- (2.595,3.797) -- (2.660,3.794) -- (2.725,3.791) -- (2.790,3.789) -- (2.855,3.786) -- (2.920,3.783) -- (2.985,3.781) -- (3.050,3.778) -- (3.115,3.776) -- (3.180,3.774) -- (3.245,3.771) -- (3.310,3.769) -- (3.375,3.767) -- (3.440,3.765) -- (3.505,3.763) -- (3.570,3.761) -- (3.635,3.759) -- (3.700,3.757) -- (3.765,3.756) -- (3.830,3.754) -- (3.895,3.752) -- (3.960,3.751) -- (4.025,3.749) -- (4.090,3.747) -- (4.155,3.746) -- (4.220,3.744) -- (4.285,3.743) -- (4.350,3.741) -- (4.415,3.740) -- (4.480,3.738) -- (4.545,3.737) -- (4.610,3.736) -- (4.675,3.734) -- (4.740,3.733) -- (4.805,3.731) -- (4.870,3.730) -- (4.935,3.729) -- (5.000,3.727) -- (5.065,3.726) -- (5.130,3.724) -- (5.195,3.723) -- (5.260,3.721) -- (5.325,3.720) -- (5.390,3.718) -- (5.455,3.717) -- (5.520,3.715) -- (5.585,3.714) -- (5.650,3.712) -- (5.715,3.710) -- (5.780,3.708) -- (5.845,3.707) -- (5.910,3.705) -- (5.975,3.703) -- (6.040,3.701) -- (6.105,3.699) -- (6.170,3.697) -- (6.235,3.694) -- (6.300,3.692) -- (6.365,3.690) -- (6.430,3.688) -- (6.495,3.685) -- (6.560,3.683) -- (6.625,3.680) -- (6.690,3.677) -- (6.755,3.675) -- (6.820,3.672) -- (6.885,3.669) -- (6.950,3.666) -- (7.015,3.663) -- (7.080,3.660) -- (7.145,3.657) -- (7.210,3.654) -- (7.275,3.651) -- (7.340,3.647) -- (7.405,3.644) -- (7.470,3.640) -- (7.535,3.637) -- (7.600,3.633) -- (7.665,3.630) -- (7.730,3.626) -- (7.795,3.622) -- (7.860,3.618) -- (7.925,3.614) -- (7.990,3.611) -- (8.055,3.607) -- (8.120,3.602) -- (8.185,3.598) -- (8.250,3.594);
\node[anchor=east,text=cwn] at (0.420,3.924) {$\mu_1$};
\draw[cwn,line width=0.8pt,dash pattern=on 2.2pt off 1.2pt] (0.450,3.493) -- (0.515,3.494) -- (0.580,3.495) -- (0.645,3.497) -- (0.710,3.498) -- (0.775,3.499) -- (0.840,3.501) -- (0.905,3.502) -- (0.970,3.503) -- (1.035,3.505) -- (1.100,3.506) -- (1.165,3.507) -- (1.230,3.509) -- (1.295,3.510) -- (1.360,3.511) -- (1.425,3.513) -- (1.490,3.514) -- (1.555,3.515) -- (1.620,3.517) -- (1.685,3.518) -- (1.750,3.519) -- (1.815,3.521) -- (1.880,3.522) -- (1.945,3.523) -- (2.010,3.525) -- (2.075,3.526) -- (2.140,3.527) -- (2.205,3.529) -- (2.270,3.530) -- (2.335,3.531) -- (2.400,3.533) -- (2.465,3.534) -- (2.530,3.535) -- (2.595,3.537) -- (2.660,3.538) -- (2.725,3.540) -- (2.790,3.541) -- (2.855,3.543) -- (2.920,3.544) -- (2.985,3.546) -- (3.050,3.548) -- (3.115,3.549) -- (3.180,3.551) -- (3.245,3.553) -- (3.310,3.555) -- (3.375,3.557) -- (3.440,3.560) -- (3.505,3.562) -- (3.570,3.565) -- (3.635,3.568) -- (3.700,3.571) -- (3.765,3.574) -- (3.830,3.578) -- (3.895,3.582) -- (3.960,3.587) -- (4.025,3.592) -- (4.090,3.598) -- (4.155,3.604) -- (4.220,3.612) -- (4.285,3.620) -- (4.350,3.628) -- (4.415,3.638) -- (4.480,3.649) -- (4.545,3.661) -- (4.610,3.674) -- (4.675,3.688) -- (4.740,3.702) -- (4.805,3.718) -- (4.870,3.734) -- (4.935,3.751) -- (5.000,3.768) -- (5.065,3.785) -- (5.130,3.802) -- (5.195,3.818) -- (5.260,3.834) -- (5.325,3.850) -- (5.390,3.864) -- (5.455,3.878) -- (5.520,3.891) -- (5.585,3.902) -- (5.650,3.913) -- (5.715,3.922) -- (5.780,3.931) -- (5.845,3.939) -- (5.910,3.946) -- (5.975,3.952) -- (6.040,3.958) -- (6.105,3.963) -- (6.170,3.968) -- (6.235,3.972) -- (6.300,3.976) -- (6.365,3.979) -- (6.430,3.982) -- (6.495,3.985) -- (6.560,3.988) -- (6.625,3.990) -- (6.690,3.992) -- (6.755,3.994) -- (6.820,3.996) -- (6.885,3.998) -- (6.950,4.000) -- (7.015,4.002) -- (7.080,4.003) -- (7.145,4.005) -- (7.210,4.007) -- (7.275,4.008) -- (7.340,4.010) -- (7.405,4.011) -- (7.470,4.012) -- (7.535,4.014) -- (7.600,4.015) -- (7.665,4.017) -- (7.730,4.018) -- (7.795,4.019) -- (7.860,4.021) -- (7.925,4.022) -- (7.990,4.024) -- (8.055,4.025) -- (8.120,4.026) -- (8.185,4.028) -- (8.250,4.029);
\node[anchor=east,text=cwn] at (0.420,3.493) {$\mu_2$};
\draw[cwn!55,dashed,line width=0.45pt] (3.050,2.500) -- (3.050,4.170);
\node[anchor=base west,text=cwn!70] at (3.090,4.190) {restart};
\draw[cwn!55,dashed,line width=0.45pt] (5.650,2.500) -- (5.650,4.170);
\node[anchor=base west,text=cwn!70] at (5.690,4.190) {restart};
\node[anchor=north,text=cwd!85!black,lab] at (5.253,3.672) {drift};
\node[anchor=east,text=cwn!70] at (0.420,3.000) {1};
\draw[cwn!12,line width=0.3pt] (0.450,3.000) -- (8.250,3.000);
\node[anchor=east,text=cwn!70] at (0.420,2.810) {2};
\draw[cwn!12,line width=0.3pt] (0.450,2.810) -- (8.250,2.810);
\node[anchor=east,text=cwn!70] at (0.420,2.620) {3};
\draw[cwn!12,line width=0.3pt] (0.450,2.620) -- (8.250,2.620);
\fill[cwq!55,rounded corners=0.5pt] (0.502,2.942) rectangle (0.697,3.058);
\fill[cwn] (0.697,3.000) circle (0.55pt);
\fill[cwq!55,rounded corners=0.5pt] (0.728,2.752) rectangle (0.923,2.868);
\fill[cwn] (0.923,2.810) circle (0.55pt);
\fill[cwq!55,rounded corners=0.5pt] (0.954,2.562) rectangle (1.149,2.678);
\fill[cwn] (1.149,2.620) circle (0.55pt);
\fill[cwq!55,rounded corners=0.5pt] (1.181,2.942) rectangle (1.571,3.058);
\fill[cwn] (1.571,3.000) circle (0.55pt);
\fill[cwq!55,rounded corners=0.5pt] (1.602,2.752) rectangle (1.992,2.868);
\fill[cwn] (1.992,2.810) circle (0.55pt);
\draw[cwn!45,line width=0.45pt] (2.027,2.775) -- (2.097,2.845) (2.027,2.845) -- (2.097,2.775);
\draw[cwn!45,line width=0.45pt] (1.184,2.585) -- (1.254,2.655) (1.184,2.655) -- (1.254,2.585);
\draw[cwq!55,line width=1.1pt,line cap=round] (2.053,3.000) -- (2.998,3.000);
\fill[cwq,rounded corners=0.5pt] (3.102,2.942) rectangle (3.297,3.058);
\fill[cwn] (3.297,3.000) circle (0.55pt);
\fill[cwq,rounded corners=0.5pt] (3.328,2.752) rectangle (3.523,2.868);
\fill[cwn] (3.523,2.810) circle (0.55pt);
\fill[cwq,rounded corners=0.5pt] (3.554,2.562) rectangle (3.749,2.678);
\fill[cwn] (3.749,2.620) circle (0.55pt);
\fill[cwq,rounded corners=0.5pt] (3.781,2.942) rectangle (4.171,3.058);
\fill[cwn] (4.171,3.000) circle (0.55pt);
\fill[cwq,rounded corners=0.5pt] (4.202,2.752) rectangle (4.592,2.868);
\fill[cwn] (4.592,2.810) circle (0.55pt);
\draw[cwn!45,line width=0.45pt] (4.627,2.775) -- (4.697,2.845) (4.627,2.845) -- (4.697,2.775);
\draw[cwn!45,line width=0.45pt] (3.784,2.585) -- (3.854,2.655) (3.784,2.655) -- (3.854,2.585);
\draw[cwq,line width=1.1pt,line cap=round] (4.653,3.000) -- (5.598,3.000);
\draw[cwq,line width=0.45pt] (3.102,2.510) -- (3.102,2.450) -- (4.592,2.450) -- (4.592,2.510);
\node[anchor=north,text=cwq!85!black] at (3.847,2.440) {relearn $\widetilde O(K)$};
\fill[cwq!55,rounded corners=0.5pt] (5.702,2.942) rectangle (5.897,3.058);
\fill[cwn] (5.897,3.000) circle (0.55pt);
\fill[cwq!55,rounded corners=0.5pt] (5.928,2.752) rectangle (6.123,2.868);
\fill[cwn] (6.123,2.810) circle (0.55pt);
\fill[cwq!55,rounded corners=0.5pt] (6.154,2.562) rectangle (6.349,2.678);
\fill[cwn] (6.349,2.620) circle (0.55pt);
\fill[cwq!55,rounded corners=0.5pt] (6.381,2.942) rectangle (6.771,3.058);
\fill[cwn] (6.771,3.000) circle (0.55pt);
\fill[cwq!55,rounded corners=0.5pt] (6.802,2.752) rectangle (7.192,2.868);
\fill[cwn] (7.192,2.810) circle (0.55pt);
\draw[cwn!45,line width=0.45pt] (6.806,2.965) -- (6.876,3.035) (6.806,3.035) -- (6.876,2.965);
\draw[cwn!45,line width=0.45pt] (6.384,2.585) -- (6.454,2.655) (6.384,2.655) -- (6.454,2.585);
\draw[cwq!55,line width=1.1pt,line cap=round] (7.253,2.810) -- (8.198,2.810);
\draw[<->,cwn!70,line width=0.45pt] (0.460,2.330) -- (3.040,2.330);
\node[fill=white,text=cwn!80] at (1.750,2.330) {window $w$};
\draw[->,cwn!55,line width=0.4pt] (5.670,2.330) -- (8.250,2.330);
\node[fill=white,text=cwn!60] at (6.950,2.330) {time};
\node[anchor=base west,font=\footnotesize] at (0.000,1.710) {(b) regret against the window (log scale)};
\draw[->,cwn!65,line width=0.45pt] (0.450,0.300) -- (8.300,0.300);
\draw[->,cwn!65,line width=0.45pt] (0.450,0.300) -- (0.450,1.480);
\node[anchor=north east,text=cwn!70] at (8.300,0.280) {$w$};
\draw[cwd,dashed,line width=0.7pt] (2.985,0.304) -- (3.034,0.318) -- (3.083,0.331) -- (3.131,0.344) -- (3.180,0.357) -- (3.229,0.370) -- (3.278,0.383) -- (3.326,0.396) -- (3.375,0.410) -- (3.424,0.423) -- (3.473,0.436) -- (3.521,0.449) -- (3.570,0.462) -- (3.619,0.475) -- (3.668,0.488) -- (3.716,0.502) -- (3.765,0.515) -- (3.814,0.528) -- (3.863,0.541) -- (3.911,0.554) -- (3.960,0.567) -- (4.009,0.580) -- (4.058,0.594) -- (4.106,0.607) -- (4.155,0.620) -- (4.204,0.633) -- (4.253,0.646) -- (4.301,0.659) -- (4.350,0.672) -- (4.399,0.686) -- (4.448,0.699) -- (4.496,0.712) -- (4.545,0.725) -- (4.594,0.738) -- (4.643,0.751) -- (4.691,0.764) -- (4.740,0.778) -- (4.789,0.791) -- (4.838,0.804) -- (4.886,0.817) -- (4.935,0.830) -- (4.984,0.843) -- (5.033,0.856) -- (5.081,0.870) -- (5.130,0.883) -- (5.179,0.896) -- (5.228,0.909) -- (5.276,0.922) -- (5.325,0.935) -- (5.374,0.948) -- (5.423,0.962) -- (5.471,0.975) -- (5.520,0.988) -- (5.569,1.001) -- (5.617,1.014) -- (5.666,1.027) -- (5.715,1.041) -- (5.764,1.054) -- (5.812,1.067) -- (5.861,1.080) -- (5.910,1.093) -- (5.959,1.106) -- (6.008,1.119) -- (6.056,1.133) -- (6.105,1.146) -- (6.154,1.159) -- (6.203,1.172) -- (6.251,1.185) -- (6.300,1.198) -- (6.349,1.211) -- (6.397,1.225) -- (6.446,1.238) -- (6.495,1.251) -- (6.544,1.264) -- (6.593,1.277) -- (6.641,1.290) -- (6.690,1.303) -- (6.739,1.317) -- (6.787,1.330) -- (6.836,1.343) -- (6.885,1.356) -- (6.934,1.369) -- (6.982,1.382) -- (7.031,1.395);
\draw[cwc,line width=1.1pt] (0.791,1.397) -- (0.840,1.391) -- (0.889,1.384) -- (0.938,1.378) -- (0.986,1.371) -- (1.035,1.365) -- (1.084,1.358) -- (1.133,1.352) -- (1.181,1.346) -- (1.230,1.339) -- (1.279,1.333) -- (1.327,1.326) -- (1.376,1.320) -- (1.425,1.313) -- (1.474,1.307) -- (1.522,1.300) -- (1.571,1.294) -- (1.620,1.288) -- (1.669,1.281) -- (1.718,1.275) -- (1.766,1.269) -- (1.815,1.262) -- (1.864,1.256) -- (1.912,1.250) -- (1.961,1.244) -- (2.010,1.237) -- (2.059,1.231) -- (2.107,1.225) -- (2.156,1.219) -- (2.205,1.213) -- (2.254,1.206) -- (2.302,1.200) -- (2.351,1.194) -- (2.400,1.188) -- (2.449,1.182) -- (2.498,1.176) -- (2.546,1.170) -- (2.595,1.165) -- (2.644,1.159) -- (2.692,1.153) -- (2.741,1.147) -- (2.790,1.142) -- (2.839,1.136) -- (2.888,1.131) -- (2.936,1.125) -- (2.985,1.120) -- (3.034,1.115) -- (3.083,1.109) -- (3.131,1.104) -- (3.180,1.099) -- (3.229,1.094) -- (3.278,1.089) -- (3.326,1.085) -- (3.375,1.080) -- (3.424,1.076) -- (3.473,1.071) -- (3.521,1.067) -- (3.570,1.063) -- (3.619,1.059) -- (3.668,1.055) -- (3.716,1.052) -- (3.765,1.048) -- (3.814,1.045) -- (3.863,1.042) -- (3.911,1.039) -- (3.960,1.036) -- (4.009,1.034) -- (4.058,1.032) -- (4.106,1.030) -- (4.155,1.028) -- (4.204,1.027) -- (4.253,1.025) -- (4.301,1.024) -- (4.350,1.024) -- (4.399,1.023) -- (4.448,1.023) -- (4.496,1.023) -- (4.545,1.024) -- (4.594,1.024) -- (4.643,1.025) -- (4.691,1.027) -- (4.740,1.028) -- (4.789,1.030) -- (4.838,1.033) -- (4.886,1.035) -- (4.935,1.038) -- (4.984,1.042) -- (5.033,1.045) -- (5.081,1.049) -- (5.130,1.054) -- (5.179,1.058) -- (5.228,1.063) -- (5.276,1.069) -- (5.325,1.074) -- (5.374,1.080) -- (5.423,1.086) -- (5.471,1.093) -- (5.520,1.100) -- (5.569,1.107) -- (5.617,1.114) -- (5.666,1.122) -- (5.715,1.129) -- (5.764,1.138) -- (5.812,1.146) -- (5.861,1.155) -- (5.910,1.163) -- (5.959,1.173) -- (6.008,1.182) -- (6.056,1.191) -- (6.105,1.201) -- (6.154,1.211) -- (6.203,1.221) -- (6.251,1.231) -- (6.300,1.241) -- (6.349,1.252) -- (6.397,1.263) -- (6.446,1.273) -- (6.495,1.284) -- (6.544,1.296) -- (6.593,1.307) -- (6.641,1.318) -- (6.690,1.329) -- (6.739,1.341) -- (6.787,1.353) -- (6.836,1.364) -- (6.885,1.376) -- (6.934,1.388) -- (6.982,1.400);
\draw[cwq,line width=1.1pt] (0.450,1.281) -- (0.499,1.268) -- (0.547,1.255) -- (0.596,1.242) -- (0.645,1.229) -- (0.694,1.216) -- (0.742,1.203) -- (0.791,1.190) -- (0.840,1.177) -- (0.889,1.164) -- (0.938,1.152) -- (0.986,1.139) -- (1.035,1.126) -- (1.084,1.113) -- (1.133,1.100) -- (1.181,1.087) -- (1.230,1.074) -- (1.279,1.062) -- (1.327,1.049) -- (1.376,1.036) -- (1.425,1.024) -- (1.474,1.011) -- (1.522,0.999) -- (1.571,0.986) -- (1.620,0.974) -- (1.669,0.962) -- (1.718,0.949) -- (1.766,0.937) -- (1.815,0.925) -- (1.864,0.913) -- (1.912,0.901) -- (1.961,0.889) -- (2.010,0.878) -- (2.059,0.866) -- (2.107,0.855) -- (2.156,0.843) -- (2.205,0.832) -- (2.254,0.821) -- (2.302,0.811) -- (2.351,0.800) -- (2.400,0.790) -- (2.449,0.780) -- (2.498,0.770) -- (2.546,0.761) -- (2.595,0.751) -- (2.644,0.742) -- (2.692,0.734) -- (2.741,0.725) -- (2.790,0.718) -- (2.839,0.710) -- (2.888,0.703) -- (2.936,0.696) -- (2.985,0.690) -- (3.034,0.684) -- (3.083,0.679) -- (3.131,0.674) -- (3.180,0.670) -- (3.229,0.666) -- (3.278,0.663) -- (3.326,0.660) -- (3.375,0.658) -- (3.424,0.656) -- (3.473,0.655) -- (3.521,0.655) -- (3.570,0.655) -- (3.619,0.656) -- (3.668,0.658) -- (3.716,0.659) -- (3.765,0.662) -- (3.814,0.665) -- (3.863,0.669) -- (3.911,0.673) -- (3.960,0.678) -- (4.009,0.683) -- (4.058,0.688) -- (4.106,0.695) -- (4.155,0.701) -- (4.204,0.708) -- (4.253,0.716) -- (4.301,0.723) -- (4.350,0.732) -- (4.399,0.740) -- (4.448,0.749) -- (4.496,0.758) -- (4.545,0.768) -- (4.594,0.777) -- (4.643,0.787) -- (4.691,0.798) -- (4.740,0.808) -- (4.789,0.819) -- (4.838,0.830) -- (4.886,0.841) -- (4.935,0.852) -- (4.984,0.863) -- (5.033,0.875) -- (5.081,0.886) -- (5.130,0.898) -- (5.179,0.910) -- (5.228,0.922) -- (5.276,0.934) -- (5.325,0.946) -- (5.374,0.958) -- (5.423,0.971) -- (5.471,0.983) -- (5.520,0.996) -- (5.569,1.008) -- (5.617,1.021) -- (5.666,1.033) -- (5.715,1.046) -- (5.764,1.059) -- (5.812,1.071) -- (5.861,1.084) -- (5.910,1.097) -- (5.959,1.110) -- (6.008,1.123) -- (6.056,1.135) -- (6.105,1.148) -- (6.154,1.161) -- (6.203,1.174) -- (6.251,1.187) -- (6.300,1.200) -- (6.349,1.213) -- (6.397,1.226) -- (6.446,1.239) -- (6.495,1.252) -- (6.544,1.265) -- (6.593,1.278) -- (6.641,1.291) -- (6.690,1.304) -- (6.739,1.317) -- (6.787,1.330) -- (6.836,1.344) -- (6.885,1.357) -- (6.934,1.370) -- (6.982,1.383) -- (7.031,1.396);
\draw[cwq,dotted,line width=0.6pt] (3.527,0.300) -- (3.527,0.655);
\fill[cwq] (3.527,0.655) circle (1.3pt);
\node[anchor=north,text=cwq!85!black] at (3.527,0.290) {$w^\star_{\mathrm q}$};
\node[anchor=south,text=cwq!85!black] at (3.527,0.705) {$\sqrt{KV_TT}$};
\draw[cwc,dotted,line width=0.6pt] (4.448,0.300) -- (4.448,1.023);
\fill[cwc] (4.448,1.023) circle (1.3pt);
\node[anchor=north,text=cwc!85!black] at (4.448,0.290) {$w^\star_{\mathrm c}$};
\node[anchor=south,text=cwc!85!black] at (4.448,1.073) {$(KV_T)^{1/3}T^{2/3}$};
\node[anchor=south west,text=cwc!85!black,lab] at (1.589,1.342) {classical $T\sqrt{K/w}$};
\node[anchor=north west,text=cwq!85!black,lab] at (1.049,1.103) {quantum $KT/w$};
\node[anchor=north west,text=cwd!85!black,lab] at (5.852,1.004) {drift $V_Tw$};
\end{tikzpicture}

%% file: sections/2-problem-setting.tex
\section{Problem Setting and Preliminaries}\label{sec:model}

Arm $k\in[K]$ at round $t$ has reward distribution $P_{k,t}$ on $[0,1]$, with mean $\mu_{k,t}$ and standard deviation at most $\sigma_k\le\tfrac12$. The bounds $\sigma_k$ are known and hold at every round. The sequence $\{P_{k,t}\}$ is fixed in advance and does not react to the learner.

At round $t$ the learner selects an arm $a_t\in[K]$. The best arm at that round has mean reward $\mu_t^\star=\max_{k\in[K]}\mu_{k,t}$. The variation budget bounds the total change in the means, $\sum_{t=1}^{T-1}\max_{k\in[K]}|\mu_{k,t+1}-\mu_{k,t}|\le V_T$. Dynamic regret is the expected cumulative gap to the best arm at each round,
\begin{equation}\label{eq:regret}
R(T)=\E\left[\textstyle\sum_{t=1}^T\big(\mu_t^\star-\mu_{a_t,t}\big)\right],
\end{equation}
where the expectation is over the learner's randomization and measurement outcomes. Setting $V_T=0$ recovers the stationary bandit.

To choose the restart interval, we use the query mass $\qmass=K+\snorm1$, where $\snorm1=\sum_k\sigma_k$. Estimating all arms takes at least $K$ queries, one per arm. For a given accuracy, the variance-dependent cost is proportional to $\sigma_k$ for arm $k$. Since $K\le\qmass\le3K/2$, we can state our upper bounds in $K$ without changing the rates. The lower bound in Section~\ref{ssec:mab-lb} scales with $\snorm1$.

In a stochastic linear bandit the learner chooses from a compact action set $\A\subset\Real^d$. An unknown parameter sequence $\{\theta_t\}$, fixed in advance, determines the mean reward $\langle x,\theta_t\rangle\in[0,1]$ of each action $x$. We compare $x_t$ with $x_t^\star\in\argmax_{x\in\A}\langle x,\theta_t\rangle$, giving dynamic regret $R(T)=\E[\sum_{t=1}^T\langle x_t^\star-x_t,\theta_t\rangle]$. We bound the total change in mean rewards across the action set by $\sum_{t=1}^{T-1}\sup_{x\in\A}|\langle x,\theta_{t+1}-\theta_t\rangle|\le B_T$. Taking $\A=\{e_1,\dots,e_d\}$ recovers a $d$-armed bandit. We focus on the finite-arm model.

Quantum access changes how the learner observes rewards. The actions and regret are the same as in a classical bandit. Suppose $P_{k,t}$ has finite support $\mathcal Y\subset[0,1]$. As in \citet{wan2023quantum}, the reward oracle is a unitary operator that prepares the state
\[
\mathcal O_{k,t}|0\rangle=\textstyle\sum_{y\in\mathcal Y}\sqrt{P_{k,t}(y)}\,|y\rangle .
\]
Here $|0\rangle$ is a fixed input state, orthogonal to every reward state $|y\rangle$ (also when $0\in\mathcal Y$). Measuring the reward register immediately gives an ordinary sample from $P_{k,t}$. The learner can also use the oracle, its inverse and their controlled versions in a quantum computation. For example, amplitude estimation combines many calls before measuring the result. We specify the full unitary, including how it acts on states other than $|0\rangle$. Each forward, inverse or controlled call takes one round and incurs regret $\mu_t^\star-\mu_{a_t,t}$, even if the learner makes no measurement.

Our algorithms use the following access model.
\begin{definition}[Per-arm access]\label{def:oracle}
The interaction is divided into stages. At the start of a stage the learner chooses one arm as a function of its classical record (its random seed and all measurement outcomes so far). During the stage it calls only that arm's oracle, which continues to drift, and between calls it may apply unitaries that do not depend on the environment and measure. The stage ends with a measurement, and no quantum state is carried into the next stage.
\end{definition}
\noindent The lower bound in Section~\ref{ssec:mab-lb} also covers learners that retain quantum memory across arm switches. They still query one arm at a time and choose that arm from their classical record (Definition~\ref{def:one-arm}, Appendix~\ref{app:lb-com}). \iffullversion\citet{hu2026regret} prove stationary lower bounds for learners of this kind. \fi Neither model allows queries to a superposition of arms. Such queries speed up best-arm identification \citep{wang2021quantum}, but whether they reduce cumulative regret remains open (Appendix~\ref{app:coherent}).

The speedup comes from quantum mean estimation, which gives the following standard guarantee for a fixed oracle \citep{montanaro2015quantum,kothari2023mean,nayak1999quantum}.

\begin{lemma}\label{lem:check}
For $\varepsilon,\delta\in(0,1/2)$, the mean of a stationary arm with variance at most $\sigma_k^2$ can be estimated to additive error $\varepsilon$ with probability at least $1-\delta$ using $\lceil C_{\mathrm{me}}\max\{1,\sigma_k/\varepsilon\}\log(1/\delta)\rceil$ oracle queries, for an absolute constant $C_{\mathrm{me}}$, and the dependence on $\max\{1,\sigma_k/\varepsilon\}$ is optimal up to logarithmic factors.
\end{lemma}

Why do we need an assumption beyond the variation budget? Two reward distributions can have the same mean yet correspond to very different quantum states. Even for a fixed distribution, the oracle can act in many ways on inputs other than $|0\rangle$. This part of the unitary, called its completion, also affects the computation. We therefore bound how much the entire oracle can change as the mean changes.

\begin{assumption}\label{ass:oracle-smooth}
There is an absolute constant $L_{\mathcal O}$ such that $\|\mathcal O_{k,t+1}-\mathcal O_{k,t}\|_{\op}\le L_{\mathcal O}|\mu_{k,t+1}-\mu_{k,t}|/\sigma_k$ for every arm with $\sigma_k>0$ and every $t<T$.
\end{assumption}

\noindent The two-point example below explains the factor $1/\sigma_k$. The closer the two reward values are, the more their probabilities must change to produce a given shift in the mean. Assumption~\ref{ass:oracle-smooth} excludes arms with $\sigma_k=0$. For these arms, a change in the mean produces an orthogonal reward state, and one measured query reveals the current mean exactly.

\begin{proposition}[Appendix~\ref{app:lb-family}]\label{prop:family}
Fix $\sigma_k\in(0,\tfrac12]$ and let arm $k$ take the two values $v_\pm=\tfrac12\pm\sigma_k$ with $\Pr[v_+]=p_k(\mu)=\tfrac12+\frac{\mu-1/2}{2\sigma_k}$, a valid law of mean $\mu$ and variance at most $\sigma_k^2$ whenever $|\mu-\tfrac12|\le\sigma_k/2$. Let $|\phi_{k,\mu}\rangle=\sqrt{1-p_k(\mu)}\,|v_-\rangle+\sqrt{p_k(\mu)}\,|v_+\rangle$, and let $\mathcal O_{k,\mu}$ be its canonical Givens completion: the rotation that maps $|0\rangle$ to $|\phi_{k,\mu}\rangle$ and $|\phi_{k,\mu}\rangle$ to $-|0\rangle$ and fixes every state orthogonal to both. Then $\|\mathcal O_{k,\mu}-\mathcal O_{k,\mu'}\|_{\op}\le3|\mu-\mu'|/\sigma_k$ for all admissible $\mu,\mu'$, and the same bound holds for the corresponding inverse and controlled calls. Every mean path in this family therefore satisfies Assumption~\ref{ass:oracle-smooth} with $L_{\mathcal O}=3$.
\end{proposition}

\noindent In this family, the mean determines the probabilities of the two fixed rewards, and the specified oracle varies smoothly with those probabilities. In general, the distribution can change even if the mean stays fixed, so the variation budget alone does not imply Assumption~\ref{ass:oracle-smooth}. We use the same two-point family for the lower bound.

%% file: sections/3-quantum-mab.tex
\section{Non-Stationary Quantum MAB}\label{sec:mab}

\subsection{Upper bound}\label{ssec:mab-ub}
The proof of Theorem~\ref{thm:mab-ub} has three steps. First we use Assumption~\ref{ass:oracle-smooth} to bound the error of a quantum estimate under drift (Lemma~\ref{lem:drift}). We then express dynamic regret in terms of regret within each block (Proposition~\ref{prop:template}). Finally, we bound the regret of quantum successive elimination in a block, first for stationary rewards and then under drift (Lemmas~\ref{lem:stat-block} and~\ref{lem:robust}).

\begin{lemma}[Appendix~\ref{app:drift}]\label{lem:drift}
Let $\mathcal B=\{b,\ldots,e\}$ and define $\Vpath(\mathcal B)=\sum_{t=b}^{e-1}\max_k|\mu_{k,t+1}-\mu_{k,t}|$. For an arm $k$ with $\sigma_k>0$, run the estimator of Lemma~\ref{lem:check} on arm $k$ during a stage contained in $\mathcal B$, and let $\widehat\mu_k$ be its output. Under Assumption~\ref{ass:oracle-smooth}, there is a constant $C_0$, depending only on $L_{\mathcal O}$, such that if $\varepsilon\ge C_0\Vpath(\mathcal B)$, then with probability at least $1-\delta$,
\begin{equation}\label{eq:driftP}
|\widehat\mu_k-\mu_{k,t}|
\le\varepsilon+\Vpath(\mathcal B)
\qquad\text{for all }t\in\mathcal B.
\end{equation}
If $\sigma_k=0$, one measured query returns the current mean exactly, and the same conclusion holds deterministically.
\end{lemma}

The estimator in Lemma~\ref{lem:check} takes the median of $O(\log(1/\delta))$ runs. For a fixed oracle, each run succeeds with probability at least $2/3$. When $\varepsilon<4\sigma_k$, a run uses $O(\sigma_k/\varepsilon)$ queries. By Assumption~\ref{ass:oracle-smooth}, the oracle changes by at most $L_{\mathcal O}\Vpath(\mathcal B)/\sigma_k$ within the block. A hybrid argument replaces each call in turn with a call to the oracle at the start of the stage. The total variation distance between the two output distributions is $O(\Vpath(\mathcal B)/\varepsilon)$. This change is small when $\varepsilon\ge C_0\Vpath(\mathcal B)$. For $\varepsilon\ge4\sigma_k$, one direct measurement per run suffices. In either case, each run succeeds with probability above $1/2$, and the median raises it to at least $1-\delta$. Comparing one run at a time keeps the factor $\log(1/\delta)$ out of the drift condition.

We now analyze the cost of restarting. Each block begins with fresh estimates. The next proposition applies to any stationary bandit algorithm whose regret within a block satisfies the stated bound under drift.

\begin{proposition}[Appendix~\ref{app:reduction}]\label{prop:template}
For an integer $w\in[1,T]$, partition $[T]$ into $\lceil T/w\rceil$ consecutive blocks of length at most $w$, restarting (discarding all coherent state) at each block. For a block $\mathcal B$ let $k_{\mathcal B}^\star$ be the arm best at the block's start and $R_{\mathcal B}^{\mathrm{fix}} =\E[\sum_{t\in\mathcal B}(\mu_{k_{\mathcal B}^\star,t}-\mu_{a_t,t})]$. Then, with no assumption on how $V_T$ is distributed across blocks,
\begin{equation}\label{eq:decomp}
R(T)\;\le\;\sum_{\mathcal B}\Big(R_{\mathcal B}^{\mathrm{fix}}+2w\,\Vpath(\mathcal B)\Big).
\end{equation}
Suppose in addition that, for some drift-sensitivity factor $\kappa(w)\ge0$ and stationary-block regret bound $R_{\mathrm{stat}}(w)$, the subroutine satisfies
\begin{equation}\label{eq:robust}
R_{\mathcal B}^{\mathrm{fix}}\;\le\;R_{\mathrm{stat}}(w)+\kappa(w)\,w\,\Vpath(\mathcal B)
\end{equation}
on every block. Then $R(T)\le\lceil T/w\rceil R_{\mathrm{stat}}(w)+(\kappa(w)+2)V_Tw$.
\end{proposition}

To see why~\eqref{eq:decomp} holds, consider the best arm at the start of a block. Each arm's mean changes by at most $\Vpath(\mathcal B)$, so the initial best arm trails the current best by at most $2\Vpath(\mathcal B)$ per round. Balancing the learning and drift costs gives the coherence window $w^\star\asymp\sqrt{\qmass T/V_T}$ up to logarithmic factors (Figure~\ref{fig:restart-balance}). Theorem~\ref{thm:bob} explains how to learn the window when $V_T$ is unknown.

Within each block, quantum successive elimination (Algorithm~\ref{alg:elim}) maintains a set $S$ of arms that may be best. At level $r=1,2,\ldots$, it estimates each arm in $S$ to resolution (additive error) $\varepsilon_r=2^{-r}$. It removes an arm if its upper confidence bound falls below another arm's lower bound. If too few rounds remain to complete the next level, it plays a surviving arm for the rest of the block. At resolution $\varepsilon$, estimating arm $k$ costs $\Otil(\max\{1,\sigma_k/\varepsilon\})$ queries. Even a coarse estimate requires one query. The floor $\varepsilon_{\mathrm{flr}}$ limits how far the algorithm refines its estimates so that all levels fit within the block.

\begin{algorithm}[t]
\caption{Quantum successive elimination (one block)}
\label{alg:elim}
\begin{algorithmic}[1]
\STATE \textbf{Input:} block length $w$; confidence $\delta$; deviations $\{\sigma_k\}_{k\in[K]}$.
\STATE $S\leftarrow[K]$; $r\leftarrow1$; $r_{\max}\leftarrow\lceil\log_2(\max\{2,w/\qmass\})\rceil$; $L\leftarrow\log(Kr_{\max}/\delta)$; $\varepsilon_{\mathrm{flr}}\leftarrow C_{\mathrm{flr}}\qmass Lr_{\max}/w$ for a large absolute constant $C_{\mathrm{flr}}$
\WHILE{$|S|>1$, $\varepsilon_r:=2^{-r}\ge\varepsilon_{\mathrm{flr}}$, and the level-$r$ estimates below fit in the block's remaining rounds}
\STATE for each $k\in S$, estimate $\widehat\mu_k$ to resolution $\varepsilon_r$ at confidence $\delta/(Kr_{\max})$ using $\lceil C_{\mathrm{me}}\max\{1,\sigma_k/\varepsilon_r\}L\rceil$ queries (Lemma~\ref{lem:check})
\STATE remove from $S$ every $k$ with $\widehat\mu_k+\varepsilon_r<\max_{j\in S}\widehat\mu_j-\varepsilon_r$;\quad $r\leftarrow r+1$
\ENDWHILE
\STATE play an arbitrary surviving arm for the block's remaining rounds
\end{algorithmic}
\end{algorithm}

Consider a stationary block. A suboptimal arm with gap $\Delta_k=\mu^\star-\mu_k$ can be eliminated at resolution $\Theta(\Delta_k)$ after $\Otil(\max\{1,\sigma_k/\Delta_k\})$ queries. Multiplying the query count by the gap gives a regret bound of $\Otil(\Delta_k+\sigma_k)$. Summing over arms and using $\Delta_k\le1$ gives $\Otil(K+\snorm1)=\Otil(\qmass)$. When refinement stops at the floor $\varepsilon_{\mathrm{flr}}=\Otil(\qmass/w)$, each survivor's gap is $O(\varepsilon_{\mathrm{flr}})$. Playing a survivor for the remaining rounds therefore costs at most $\Otil(\qmass)$ in regret.

\begin{lemma}[Appendix~\ref{app:stat-block}]\label{lem:stat-block}
On a stationary block of length $w$, Algorithm~\ref{alg:elim} incurs $R_{\mathrm{stat}}(w)\le\qmass\polylog(Kw/\delta)+\delta w=\Otil(\qmass)+\delta w$: the dependence on $w$ is only poly-logarithmic.
\end{lemma}

Under drift, Lemma~\ref{lem:drift} guarantees accuracy only while the resolution is large compared with the block's variation $D=\Vpath(\mathcal B)$. At each such level, at least one surviving arm is within $O(D\log w)$ of the current optimum. By the time the resolution falls below this threshold, every surviving arm is nearly optimal. The remaining rounds then cost only $\Otil(wD)$ in regret. This establishes the robustness condition~\eqref{eq:robust}.

\begin{lemma}[Appendix~\ref{app:robust}]\label{lem:robust}
On any block $\mathcal B$, Algorithm~\ref{alg:elim}'s expected regret against the moving optimum is $\Otil(\qmass+w\Vpath(\mathcal B))+\delta w$. Since $\mu^\star_t\ge\mu_{k^\star_{\mathcal B},t}$, this also bounds $R^{\mathrm{fix}}_{\mathcal B}$, so \eqref{eq:robust} holds with $R_{\mathrm{stat}}(w)=\Otil(\qmass)+\delta w$ and $\kappa(w)=\polylog(Kw/\delta)$.
\end{lemma}

\begin{theorem}[Appendix~\ref{app:mab-ub}]\label{thm:mab-ub}
Under Assumption~\ref{ass:oracle-smooth}, run Algorithm~\ref{alg:elim} with hard restarts every $w$ rounds at $\delta=1/(2T)$. For every integer $w\in[1,T]$, $R(T)=\Otil(T\qmass/w+V_T w)$, and the window $w^\star=\min\{T,\lceil\sqrt{\qmass T/V_T}\rceil\}$ ($w^\star=T$ if $V_T=0$) gives
\[
R(T)=\Otil\big(K+\sqrt{K V_T T}\big)\qquad\text{for every }V_T\ge0.
\]
\end{theorem}

The result follows by inserting Lemma~\ref{lem:robust} into Proposition~\ref{prop:template} and balancing relearning, $T\qmass/w$, against drift, $V_Tw$. In the moderate-drift regime the rate is $\Otil(\sqrt{KV_TT})$, which is the classical rate multiplied by $(KV_T/T)^{1/6}\le1$ (Appendix~\ref{app:moderate}).

For piecewise constant means with $\Upsilon_T$ change points, $V_T\le\Upsilon_T$. Theorem~\ref{thm:mab-ub} then gives $\Otil(K+\sqrt{K\Upsilon_TT})$. With at least one change point, this matches the best classical switching rate \citep{auer2019adaptively} up to logarithmic factors. Classical algorithms already achieve a $\sqrt T$ dependence for a fixed number of abrupt changes. Many small changes can instead force classical regret to grow as $T^{2/3}$.

\subsection{Lower bound}\label{ssec:mab-lb}
We show that no learner querying one arm at a time can improve the square-root rate in the moderate-drift regime. We divide the horizon into batches of length $H$ and randomly perturb one arm's mean at the start of each batch. If the gap $\varepsilon$ is small enough, the learner cannot reliably identify the best arm in $H$ queries. This forces regret $\Omega(\varepsilon H)$ per batch while using only $O(\varepsilon T/H)$ variation overall. In the two-point family of Proposition~\ref{prop:family}, the oracle changes by at most $3\varepsilon/\sigma_k$ when its mean changes by $\varepsilon$. The next lemma uses this bound to show how hard it is to distinguish two environments, even for a learner that retains quantum memory across arm switches and delays measurement (Definition~\ref{def:one-arm}).

\begin{lemma}[Appendix~\ref{app:lb-com}]\label{lem:com}
Let environments $\nu$ and $\nu'$ from the family of Proposition~\ref{prop:family} differ only in arm $k$'s means, by at most $\varepsilon$ at every round. Run a learner that queries one arm at a time over an interval of rounds, starting from the same classical--quantum state under $\nu$ and $\nu'$; let $N_k$ be its number of calls to arm $k$ in the interval and $\rho^{\nu},\rho^{\nu'}$ its final states (record and workspace). Then $\|\rho^{\nu}-\rho^{\nu'}\|_{\mathrm{tr}}\le(6\varepsilon/\sigma_k)\,\E_{\nu'}[N_k]$.
\end{lemma}

We use two constructions. For a large group of arms with comparable bounds on their standard deviations, we raise the mean of one arm chosen uniformly at random. The learner must locate this arm, which we call the ``location needle''.

\begin{lemma}[Appendix~\ref{app:lb-location}]\label{lem:perbatch}
Let $G\subseteq[K]$ with $|G|=K_G\ge8$ and $\sigma_j\in(\bar\sigma/2,\bar\sigma]$ for $j\in G$; write $S_G=\sum_{j\in G}\sigma_j$. Under the location needle on $G$, which raises one uniformly random arm of $G$ to mean $\tfrac12+\varepsilon$ and keeps every other arm at $\tfrac12$, with $\varepsilon\le\bar\sigma/4$: if $\varepsilon\le S_G/(c_0H)$ for a suitable absolute constant $c_0$, the expected within-batch regret is $\ge\varepsilon H/4$.
\end{lemma}

For a small group of arms, we instead vary the sign of the change in one arm's mean. The learner must decide whether to play that arm or avoid it.

\begin{lemma}[Appendix~\ref{app:lb-sign}]\label{lem:sign}
Under the sign needle on arm $k_0$, which sets $\mu_{k_0}=\tfrac12\pm\varepsilon$ with a uniformly random sign and keeps every other arm at $\tfrac12$, with $\varepsilon\le\sigma_{k_0}/4$: if $\varepsilon\le\sigma_{k_0}/(c_0H)$, the expected within-batch regret is $\ge\varepsilon H/8$.
\end{lemma}

In both constructions, the relation between $\varepsilon$ and $H$ makes the batch too short to distinguish the alternatives reliably. By Lemma~\ref{lem:com}, detecting a shift of $\varepsilon$ in arm $j$ requires about $\sigma_j/\varepsilon$ queries to that arm, regardless of queries to other arms. Locating the changed arm thus requires about $S_G/\varepsilon$ queries, and determining the sign takes about $\sigma_{k_0}/\varepsilon$.

For general deviation profiles, we group arms whose deviation bounds differ by at most a factor of two. One group captures the sum of the bounds up to a logarithmic factor.

\begin{theorem}[Appendix~\ref{app:lb-theorem}]\label{thm:mab-lb}
There are absolute constants $c,c_1,c_2>0$ such that the following holds for every $K\ge2$ and every learner that queries one arm at a time (Definition~\ref{def:one-arm}), with the supremum taken over environments from the family of Proposition~\ref{prop:family} with variation at most $V_T$. If $\sigma_k=\tfrac12$ for every $k$, then $\sup R(T)\ge c\sqrt{KV_TT}$ for every $V_T\in[c_1K/T,\,c_2T/K]$. For every deviation profile, $\sup R(T)=\Omtil(\sqrt{\snorm1V_TT})$ on a range of $V_T$ given in Appendix~\ref{app:lb-theorem}.
\end{theorem}

Summing over batches, Lemmas~\ref{lem:perbatch} and~\ref{lem:sign} give regret $\Omega(\varepsilon T)$ if $\varepsilon\lesssim S_G/H$ and $2\varepsilon T/H\le V_T$. Choosing $H\asymp\sqrt{S_GT/V_T}$ yields $\Omega(\sqrt{S_GV_TT})$. For bounded rewards with $\sigma_k=\tfrac12$ for all arms and $V_T\in[c_1K/T,c_2T/K]$, the bounds therefore match at $\Thetil(\sqrt{KV_TT})$. For fixed $K$ and $V_T$ in the moderate-drift regime, quantum access improves the dependence on the horizon from $T^{2/3}$ to $T^{1/2}$. Drift can force the learner to identify the best arm repeatedly, so even a quantum learner that queries one arm at a time cannot recover the polylogarithmic regret of the stationary case.

%% file: sections/4-coherence-window.tex
\section{Learning the Coherence Window}\label{sec:bob}

Section~\ref{sec:mab} assumes that the learner knows $V_T$. Without this information, the learner can use the same base algorithm and learn how often to restart it.

\begin{algorithm}[h]
\caption{Learning the coherence window with EXP3}
\label{alg:bob}
\begin{algorithmic}[1]
\STATE \textbf{Input:} horizon $T$; deviations $\{\sigma_k\}$.
\STATE $E\leftarrow\min\{T,\lceil\qmass^{2/3}T^{1/3}\rceil\}$; $W\leftarrow\max\{1,\lfloor E/2\rfloor\}$; $J\leftarrow\{2^j:0\le j\le\lfloor\log_2W\rfloor\}$; initialize EXP3 over $J$
\FOR{epoch $i=1,\dots,\lceil T/E\rceil$}
\STATE draw $w_i\in J$ from EXP3; from a fresh state, run Algorithm~\ref{alg:elim} at confidence $1/(2T)$, restarting it after every $w_i$ of its calls
\STATE follow each of its calls by a companion call, a fresh forward call to the same arm measured at once; play arbitrarily on at most one leftover round
\STATE give EXP3 gain $2Z_i/E$, where $Z_i$ is the sum of companion rewards
\ENDFOR
\end{algorithmic}
\end{algorithm}

Algorithm~\ref{alg:bob} treats a geometric grid of candidate windows as the arms of a second bandit problem \citep{cheung2019nonstationary}. At the start of each epoch of length $E$, EXP3 \citep{auer2002nonstochastic} selects a window. Algorithm~\ref{alg:elim} starts afresh at each epoch and restarts after the selected number of its own calls. Its payoff for a given window is independent of earlier window choices. EXP3 retains its weights across epochs.

EXP3 needs one payoff per epoch. Classical methods for detecting changes \citep{wei2021nonstationary} use the rewards observed by the base learner. Here each coherent query incurs regret but yields no separate reward sample. We therefore follow every call of Algorithm~\ref{alg:elim} with a fresh forward call to the same arm. We measure this companion call immediately to obtain a reward without disturbing the ongoing computation. A full epoch holds $\lfloor E/2\rfloor$ pairs, so the grid stops at $W$ and the gain $2Z_i/E$ lies in $[0,1]$. Pairing doubles the number of rounds. The variation between consecutive rounds bounds the cost of sampling one step later.

\begin{theorem}[Appendix~\ref{app:bob}]\label{thm:bob}
Under Assumption~\ref{ass:oracle-smooth}, Algorithm~\ref{alg:bob}, run without knowledge of $V_T$, achieves for every $V_T\in[0,T]$
\[
R(T)\;=\;\Otil\Big(\sqrt{K V_T T}\;+\;K^{1/3}T^{2/3}\Big).
\]
\end{theorem}

Learning the window adds a term independent of $V_T$. We recover the rate of Theorem~\ref{thm:mab-ub} when $V_T\ge(T/K)^{1/3}$ and match or improve on the classical rate for known $V_T$ when $1\lesssim V_T\le T/K$. For the grid window closest to the ideal one, the base algorithm contributes $\Otil(T\qmass/w+wV_T)$. Over $\lceil T/E\rceil$ epochs with payoffs in $[0,E]$, EXP3 adds $\Otil(\sqrt{ET})$. If the ideal window exceeds the grid maximum, using the largest available window costs an additional $O(T\qmass/E)$. Choosing $E\asymp\qmass^{2/3}T^{1/3}$ balances these last two costs.

\begin{figure*}[t]
\centering
\includegraphics{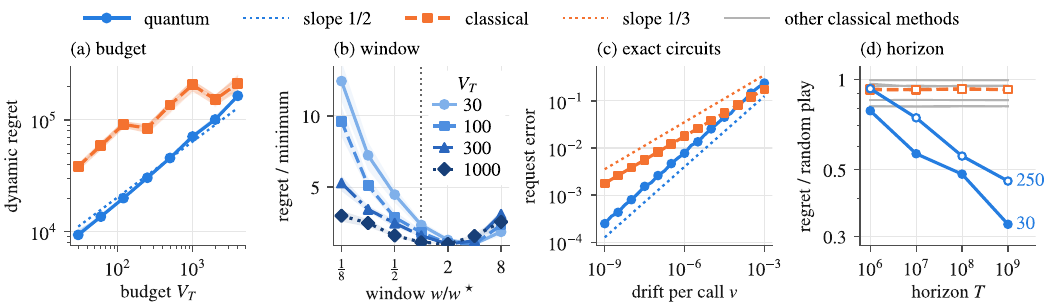}
\caption{(a) Simulated regret at $T=10^6$ with the quantum window set to $2w^\star$ and the classical window at its theoretical value. Bands show the $10$th--$90$th percentiles around the medians. (b) Quantum regret relative to its minimum across windows. (c) Smallest $99$th-percentile error for a single estimate ($\sigma=\tfrac12$). (d) Regret relative to random play as the best arm switches ($K=8$). All methods are tuned. Filled and open markers indicate $V_T=30$ and $250$, respectively.}
\label{fig:scaling}
\end{figure*}

%% file: sections/5-linear-bandits.tex
\section{Non-Stationary Quantum Linear Bandits}\label{sec:lin}

With a large or infinite action set, estimating each action separately becomes impractical. In a linear bandit, the reward of one action gives information about others through the shared parameter. With $\A$ and $\{\theta_t\}$ as in Section~\ref{sec:model}, the learner chooses $x_t\in\A$ at round $t$ and makes one call to that action's quantum oracle. The reward lies in $[0,1]$ and has mean $\langle x_t,\theta_t\rangle$. For a block $\mathcal B=\{b,\ldots,e\}$, define its variation as $\Vpath_{\A}(\mathcal B)=\sum_{t=b}^{e-1}\sup_{x\in\A}|\langle x,\theta_{t+1}-\theta_t\rangle|$. These variations sum to at most $B_T$. Fix an action $x_{\mathcal B}^\star\in\argmax_{x\in\A}\langle x,\theta_b\rangle$ that is optimal at the start of the block. The regret relative to that action is $R_{\mathcal B}^{\mathrm{fix}}:=\E[\sum_{t\in\mathcal B}\langle x_{\mathcal B}^\star-x_t,\theta_t\rangle]$.

Within each block we run a stationary quantum linear bandit algorithm. For example, the quantum linear UCB algorithm (QLinUCB) of \citet{wan2023quantum} uses quantum mean estimation to evaluate an optimistic action. It fits the parameter by weighted least squares, assigning each estimate of accuracy $\varepsilon$ a weight of $\varepsilon^{-2}$. For bounded rewards it needs only $\Otil(d)$ updates and incurs $\Otil(d^2)$ stationary regret. Our restart procedure (Algorithm~\ref{alg:lin-restart}, Appendix~\ref{app:lin-reduction}) starts a fresh copy of the chosen algorithm in each block, discarding its confidence set and quantum state at the boundary. Classical restarted LinUCB uses the same structure \citep{zhao2020simple}. Here the oracle can change during a quantum computation, so Theorem~\ref{thm:lin} requires the subroutine to remain stable under drift within each block.

As in Proposition~\ref{prop:template}, we first bound the cost of comparing against the best action at each round. The variation over the action set replaces $\Vpath(\mathcal B)$. Both the optimal mean reward and the mean reward of $x_{\mathcal B}^\star$ change by at most this amount. The comparison therefore adds at most $2w\Vpath_{\A}(\mathcal B)$ to the regret relative to $x_{\mathcal B}^\star$.

\begin{theorem}[Appendix~\ref{app:lin-reduction}]\label{thm:lin}
Let $R_{\mathrm{stat}}^{\mathrm{lin}}(w,d,\A)$ be the stationary regret of the restarted subroutine, and suppose that on every block of length at most $w$ it satisfies $R_{\mathcal B}^{\mathrm{fix}}\le R_{\mathrm{stat}}^{\mathrm{lin}}(w,d,\A)+\kappa_{\mathrm{lin}}(w)w\Vpath_{\A}(\mathcal B)$. Hard restarts every $w$ rounds then give
\[
R(T)\le\left\lceil\frac{T}{w}\right\rceil
R_{\mathrm{stat}}^{\mathrm{lin}}(w,d,\A)
+(\kappa_{\mathrm{lin}}(w)+2)B_Tw.
\]
If $R_{\mathrm{stat}}^{\mathrm{lin}}=\Otil(C_d)$ with $C_d\ge1$ and $\kappa_{\mathrm{lin}}(w)=\polylog(T)$, the window $w=\min\{T,\lceil\sqrt{C_dT/B_T}\rceil\}$ ($w=T$ if $B_T=0$) gives $R(T)=\Otil(C_d+\sqrt{C_dB_TT})$ for every $B_T\in[0,T]$.
\end{theorem}

Theorem~\ref{thm:lin} gives a conditional reduction. With QLinUCB's stationary complexity $C_d=d^2$ \citep{wan2023quantum}, it would give $\Otil(d^2+d\sqrt{B_TT})$ if QLinUCB satisfies the stability condition (Appendix~\ref{app:lin-qlinucb}). We expect that adjusting the confidence sets and weights to account for drift could ensure stability, but we leave this step open. Improvements in the stationary dependence on dimension would carry over directly. For learners that query one action at a time, the following lower bound shows why the dependence on $B_T$ and $T$ is unavoidable. Taking the standard basis as the action set turns a $d$-dimensional linear bandit into a $d$-armed MAB.

\begin{proposition}[Appendix~\ref{app:lin-lb}]\label{prop:lin-lb}
With $\A=\{e_1,\dots,e_d\}$ and the constants of Theorem~\ref{thm:mab-lb}, every learner that queries one action at a time has
\[
\sup R(T)\ge c\sqrt{dB_TT},
\qquad B_T\in[c_1d/T,c_2T/d].
\]
\end{proposition}

%% file: sections/6-experiments.tex
\section{Experiments}\label{sec:exp}

How does drift affect regret over many rounds? How accurately can a quantum circuit estimate a single changing mean? We study these questions separately (Appendix~\ref{app:experiments}). Figure~\ref{fig:scaling}(a), (b) and (d) simulate restarted elimination using an idealized cost model. An estimate with accuracy $\varepsilon$ costs $\lceil\sigma_k/\varepsilon\rceil$ rounds for the quantum learner and $\lceil(\sigma_k/\varepsilon)^2\rceil$ for the classical learner. The learners use the same elimination rule but can restart at different intervals. Panel~(c) compares exact simulations of amplitude estimation with classical sampling for one estimate. This lets us compare the idealized query costs with the number of calls each method needs.

In panels~(a) and (b), two arms alternate as the best arm. Their means rise and fall linearly between turning points, while the other arms have constant means. In panel~(a) the quantum learner has lower median regret at every budget. We also vary the number of arms by adding arms whose means stay fixed. The medians nearly coincide at $K=512$ (Figure~\ref{fig:arm-sweep}).

At $T=10^6$ the quantum log--log slopes are $0.583$ in $V_T$ and $0.631$ in $K$. Both exceed the predicted $\tfrac12$ because the drift cost has yet to reach its worst-case value and short blocks allow few refinement levels. Both effects diminish as $T$ grows. With the failure probability proportional to $1/T$, as in Theorem~\ref{thm:mab-ub}, the slopes fall to $0.507$ and $0.556$ at $T=10^9$. In panel~(b) the best window is $2w^\star$ or $4w^\star$ at every budget.

Panel~(c) shows why the cost of a single estimate matters. Using more queries can improve precision, but the mean also has more time to change. When the mean changes by $v$ per call, the smallest error at $99\%$ confidence scales as $v^{0.498}$ for amplitude estimation and $v^{0.333}$ for the sample mean. These exponents match the predicted rates per round with $v=V_T/T$.

For a given accuracy, canonical amplitude estimation requires $57$--$126$ times as many queries as the model assumes. The corresponding factor for sampling is $12$--$17$. In these simulations, amplitude estimation is more accurate only below $v\approx10^{-4}$. The budget and arm sweeps include drift rates near and above this value. The gap between the two learners in these sweeps therefore depends on the assumption that both cost multipliers equal one. In separate gate-level simulations with depolarizing noise, the probability of exceeding the error bound in Lemma~\ref{lem:drift} stayed below the target for the two-point rewards tested. Doubling the circuit length roughly halved the tolerable gate error rate (Appendix~\ref{app:exp-circuits}).

How much of the difference in regret comes from the choice of window? We tune each method's window on held-out paths (Appendix~\ref{app:exp-baselines}). Across most of the budget and arm sweeps, classical restarted elimination incurs $1.4$--$1.8$ times the regret of its quantum counterpart under the cost model. The gap narrows when both restart at most once. We test sliding-window and discounted UCB \citep{garivier2011switching} on sampled rewards. The better of the two matches the quantum learner at the smallest budget and outperforms it elsewhere. Once UCB identifies the arms with constant means, it rarely samples them again. The restart algorithms explore all arms in every block.

Panel~(d) uses a different environment. The best arm switches over time, and its lead shrinks as $T$ grows. We divide each method's regret by the expected regret of choosing arms uniformly at random on the same path. From $T=10^6$ to $10^9$, each tuned classical method, including Rexp3 \citep{besbes2014nonstationary}, incurs a nearly constant fraction of the regret of uniform random play. For $V_T=30$ and $250$, the quantum learner's fraction declines with log--log slopes $-0.120$ and $-0.105$, respectively, compared with the asymptotic prediction of $-\tfrac16$.

At $T=10^9$ the quantum learner incurs $0.40$ and $0.56$ times the regret of discounted UCB, the best classical method tested. In this cost model, the quantum advantage disappears at about $11$ and $7$ times the idealized query cost, respectively. Both thresholds fall below the cost of canonical amplitude estimation in panel~(c).

%% file: sections/7-conclusion.tex
\section{Conclusion}\label{sec:disc}

With quantum mean estimation, a learner can identify promising arms in fewer queries and can therefore afford to restart more often. In the moderate-drift regime, balancing the cost of relearning against drift improves the horizon dependence of dynamic regret from $T^{2/3}$ to $\sqrt T$. This rate is optimal up to logarithmic factors for learners that query one arm at a time. With an unknown budget, the learner can choose the interval adaptively at an additional cost.

The regret bounds count oracle calls. Our main upper bound requires a Lipschitz condition on how the oracles change with the means. In our simulations of a single estimate, canonical amplitude estimation outperformed sampling only below a drift of about $10^{-4}$ per call. Longer circuits also required lower gate error rates. Open questions include whether weaker oracle assumptions suffice, whether querying arms in superposition helps, and which linear bandit algorithms remain stable under drift. We also leave open how to adapt the window to local drift and how much regret is unavoidable when the budget is unknown.

%% file: sections/acknowledgments.tex
\section*{Acknowledgments}
This work has been supported in part by NSF grant 2128659.

%% file: appendices.tex
\input{appendix/overview}
\input{appendix/A-hard-restart-reduction}
\input{appendix/B-stationary-block}
\input{appendix/C-drift-within-block}
\input{appendix/D-mab-upper-bound}
\input{appendix/E-unknown-budget}
\input{appendix/F-lower-bounds}
\input{appendix/G-linear-bandits}
\input{appendix/H-estimation-under-drift}
\input{appendix/I-experiments}
\input{appendix/J-superposition}
\input{appendix/K-related-work}

%% file: appendix/overview.tex
\section*{Appendices}
Appendices~\ref{app:reduction}--\ref{app:drift} give the proofs of the main results. Appendix~\ref{app:experiments} describes the experiments. Appendix~\ref{app:coherent} considers queries to a superposition of arms, and Appendix~\ref{app:related} discusses related work in more detail. Appendix figures, tables, definitions, the algorithm and tagged equations use the prefix S. Other numbered references point to the main text.

%% file: appendix/A-hard-restart-reduction.tex
\section{Proof of the Hard-Restart Reduction (Proposition~\ref{prop:template})}\label{app:reduction}
We bound regret in each of the $m=\lceil T/w\rceil$ blocks and then sum over blocks. The last block may be shorter than $w$, so we take $R_{\mathrm{stat}}(w)$ to be the largest stationary regret bound over all block lengths $h\le w$.

Fix a block $\mathcal B=\{b,\dots,e\}$ with $|\mathcal B|\le w$. Let $k_{\mathcal B}^\star\in\argmax_k\mu_{k,b}$ be an arm with the highest mean at the start of the block. Using this arm as a fixed reference, we can write the regret at each round as
\[
\mu_t^\star-\mu_{a_t,t}
=\underbrace{\big(\mu_t^\star-\mu_{k_{\mathcal B}^\star,t}\big)}_{\text{drift within }\mathcal B}
+\underbrace{\big(\mu_{k_{\mathcal B}^\star,t}-\mu_{a_t,t}\big)}_{\text{regret vs.\ fixed }k_{\mathcal B}^\star}.
\]
To bound the first term, note that $\mu_t^\star$ and $\mu_{k_{\mathcal B}^\star,t}$ each change from their values at round $b$ by at most the variation in $\mathcal B$ up to round $t$. Since $\mu_{b}^\star=\mu_{k_{\mathcal B}^\star,b}$, we have
\[
\mu_t^\star-\mu_{k_{\mathcal B}^\star,t}\;\le\;2\sum_{s=b}^{t-1}\max_k|\mu_{k,s+1}-\mu_{k,s}|\;\le\;2\,\Vpath(\mathcal B),
\qquad\text{hence}\qquad
\sum_{t\in\mathcal B}\big(\mu_t^\star-\mu_{k_{\mathcal B}^\star,t}\big)\;\le\;2w\,\Vpath(\mathcal B),
\]
regardless of how the means change within $\mathcal B$ subject to $\Vpath(\mathcal B)$. Summing the second term over the block and taking expectations gives the regret against the fixed arm, $R_{\mathcal B}^{\mathrm{fix}} =\E[\sum_{t\in\mathcal B}(\mu_{k_{\mathcal B}^\star,t}-\mu_{a_t,t})]$. Equation~\eqref{eq:robust} accounts separately for the effect of drift on the subroutine's estimates.

Summing over the $m$ disjoint blocks gives~\eqref{eq:decomp} for any distribution of the variation across blocks. Applying the robustness bound~\eqref{eq:robust} and using $\sum_{\mathcal B}\Vpath(\mathcal B)\le V_T$ gives
\[
\begin{aligned}
R(T)
&\;\le\;\sum_{\mathcal B}\big(R_{\mathrm{stat}}(w)+(\kappa(w)+2)\,w\,\Vpath(\mathcal B)\big)\\
&\;=\;\left\lceil\frac{T}{w}\right\rceil R_{\mathrm{stat}}(w)
 +(\kappa(w)+2)\,w\!\sum_{\mathcal B}\Vpath(\mathcal B)\\
&\;\le\;\left(\frac{T}{w}+1\right)R_{\mathrm{stat}}(w)+(\kappa(w)+2)\,V_T w,
\end{aligned}
\]
as claimed. We need no bound on the change in any one round. A block with larger $\Vpath(\mathcal B)$ contributes a proportionally larger term $\kappa(w)w\,\Vpath(\mathcal B)$ to the bound. \hfill$\square$

\begin{figure}[H]
\centering
\input{figures/restart_balance}
\caption{Choosing the window. The cost of relearning decreases as $TQ_\sigma/w$, while the cost of drift increases as $V_Tw$. Balancing the two gives $w^\star\asymp\sqrt{Q_\sigma T/V_T}$ up to logarithmic factors.}
\label{fig:restart-balance}
\end{figure}
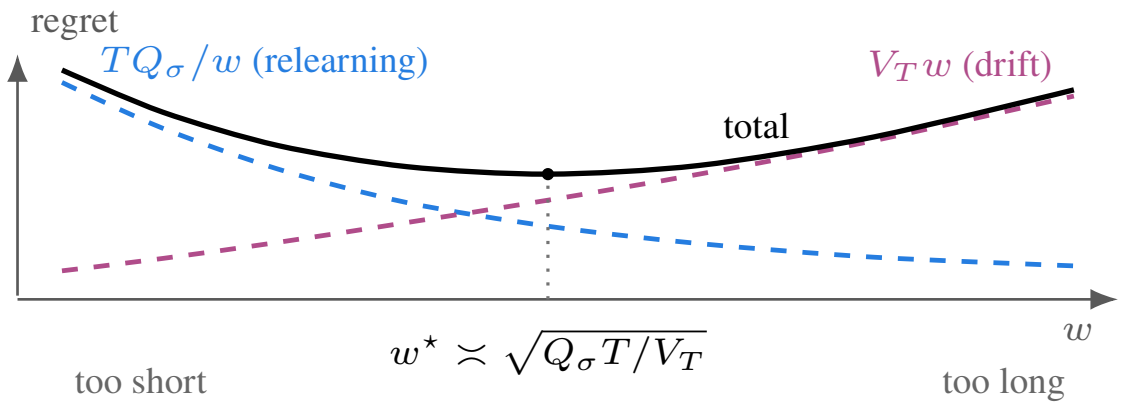

%% file: figures/restart_balance.tex
\definecolor{cwq}{RGB}{37,125,224}
\definecolor{cwd}{RGB}{176,76,138}
\begin{tikzpicture}[
    x=0.98cm,
    y=0.82cm,
    >=Latex,
    every node/.style={font=\scriptsize},
]
\draw[->,black!65,line width=0.5pt] (0.42,0.55) -- (7.85,0.55)
  node[below left=1pt] {$w$};
\draw[->,black!65,line width=0.5pt] (0.42,0.58) -- (0.42,2.53)
  node[above right=-1pt] {regret};

\draw[cwq,dashed,line width=0.9pt]
  plot[smooth] coordinates {(0.72,2.30) (1.40,1.93) (2.18,1.60) (3.05,1.33)
                            (4.00,1.14) (5.02,1.00) (6.20,0.89) (7.55,0.82)};
\draw[cwd,dashed,line width=0.9pt]
  plot[smooth] coordinates {(0.72,0.78) (1.40,0.88) (2.18,1.01) (3.05,1.17)
                            (4.00,1.35) (5.02,1.56) (6.20,1.83) (7.55,2.19)};
\draw[black,line width=1pt]
  plot[smooth] coordinates {(0.72,2.40) (1.40,2.06) (2.18,1.79) (3.05,1.62)
                            (4.00,1.56) (5.02,1.63) (6.20,1.86) (7.55,2.24)};

\draw[black!55,dotted,line width=0.6pt] (4.00,0.55) -- (4.00,1.56);
\fill[black] (4.00,1.56) circle (1.15pt);
\node[anchor=south west,text=cwq] at (0.85,2.16)
  {$TQ_\sigma/w$ (relearning)};
\node[anchor=south east,text=cwd] at (7.53,2.15)
  {$V_Tw$ (drift)};
\node[anchor=west,fill=white,inner sep=0.8pt] at (5.15,1.95) {total};
\node[below=2pt] at (4.00,0.55)
  {$w^\star\asymp\sqrt{Q_\sigma T/V_T}$};
\node[anchor=north west,text=black!60] at (0.68,0.15) {too short};
\node[anchor=north east,text=black!60] at (7.62,0.15) {too long};
\end{tikzpicture}

%% file: appendix/B-stationary-block.tex
\section{Regret in a Stationary Block (Lemma~\ref{lem:stat-block})}\label{app:stat-block}
Let $\qmass=K+\snorm1$, $r_{\max}=\lceil\log_2(\max\{2,w/\qmass\})\rceil=O(\log w)$, $L=\log(Kr_{\max}/\delta)$, and $\varepsilon_{\mathrm{flr}}=C_{\mathrm{flr}}\qmass Lr_{\max}/w$, where $C_{\mathrm{flr}}$ is a sufficiently large absolute constant. Estimating the mean of arm $k$ at resolution $\varepsilon_r$ with failure probability at most $\delta_r=\delta/(Kr_{\max})$ takes $m_{k,r}=\lceil C_{\mathrm{me}}\max\{1,\sigma_k/\varepsilon_r\}L\rceil$ queries (Lemma~\ref{lem:check}). If $\varepsilon_{\mathrm{flr}}>1/2$, the loop never runs and the block regret is at most $w<2C_{\mathrm{flr}}\qmass Lr_{\max}=\Otil(\qmass)$. We therefore assume $\varepsilon_{\mathrm{flr}}\le1/2$.

Let $\mathcal E$ be the event that $|\widehat\mu_k-\mu_k|\le\varepsilon_r$ at every level $r$ for every active arm $k$. As we show next, the algorithm makes at most $Kr_{\max}$ estimates, each with failure probability $\le\delta_r$. A union bound gives $\Pr(\mathcal E)\ge1-Kr_{\max}\delta_r=1-\delta$. We first bound regret on $\mathcal E$ and account for failures at the end.

To count the estimates, note that $\varepsilon_{\mathrm{flr}}\le1/2$ implies $w/\qmass\ge2C_{\mathrm{flr}}Lr_{\max}>2$. At each level the algorithm executes, we have
\[
2^{-r}=\varepsilon_r\ge\varepsilon_{\mathrm{flr}}
>\frac{\qmass}{w},
\]
where the strict inequality follows from $C_{\mathrm{flr}}Lr_{\max}>1$. Thus $r<\log_2(w/\qmass)\le r_{\max}$, so the algorithm runs at most $r_{\max}$ levels and makes at most $Kr_{\max}$ estimates.

On this event, the algorithm never eliminates an optimal arm. For any optimal arm $k^\star$, we have $\widehat\mu_{k^\star}\ge\mu^\star-\varepsilon_r$. The largest estimate $\widehat\mu_{\max}:=\max_{j\in S}\widehat\mu_j$ satisfies $\widehat\mu_{\max}\le\mu^\star+\varepsilon_r$ because no arm's mean exceeds $\mu^\star$. Thus $\widehat\mu_{k^\star}+\varepsilon_r\ge\mu^\star\ge\widehat\mu_{\max}-\varepsilon_r$, so $k^\star$ survives the elimination test.

Now consider an arm with a large gap $\Delta_k>8\varepsilon_{\mathrm{flr}}$. Let $r_k$ be the first level with $\varepsilon_{r_k}<\Delta_k/4$. The preceding resolution is at least $\Delta_k/4$, so $\varepsilon_{r_k}\ge\Delta_k/8>\varepsilon_{\mathrm{flr}}$. If the arm is still active, this level fits within the block, as shown below. On $\mathcal E$,
\[
\widehat\mu_k+\varepsilon_{r_k}\;\le\;\mu_k+2\varepsilon_{r_k}\;=\;\mu^\star-\Delta_k+2\varepsilon_{r_k}\;<\;\mu^\star-2\varepsilon_{r_k}\;\le\;\widehat\mu_{\max}-\varepsilon_{r_k},
\]
so the algorithm eliminates $k$ by level $r_k$, where $\varepsilon_{r_k}=\Theta(\Delta_k)$. It queries this arm only at levels $r\le r_k$, for a total of
\[
\sum_{s\le r_k}m_{k,s}
=O\!\left(Lr_k+\frac{\sigma_kL}{\varepsilon_{r_k}}\right)
=\Otil\!\left(1+\frac{\sigma_k}{\Delta_k}\right),
\]
where the variance-dependent terms form a geometric sum dominated by its last term. The unit floor adds one query per level before the confidence factor is applied. Each query incurs regret $\Delta_k$, so arm $k$ contributes $\Otil(\Delta_k+\sigma_k)$. Since $\Delta_k\le1$, summing over the large-gap arms gives $\Otil(K+\snorm1)=\Otil(\qmass)$.

If only one arm remains, it must be optimal, so committing to it incurs no regret. Otherwise let $\varepsilon_R$ be the resolution of the last level executed. Then $\varepsilon_{\mathrm{flr}}\le\varepsilon_R<2\varepsilon_{\mathrm{flr}}$. Every surviving arm passed the elimination test at this level, so on $\mathcal E$,
\[
\mu_k+2\varepsilon_R\;\ge\;\widehat\mu_k+\varepsilon_R\;\ge\;\widehat\mu_{\max}-\varepsilon_R\;\ge\;\mu^\star-2\varepsilon_R,
\qquad\text{i.e.}\qquad \Delta_k\le4\varepsilon_R<8\varepsilon_{\mathrm{flr}}.
\]
Committing to any survivor thus costs less than $8\varepsilon_{\mathrm{flr}}$ per round, or $\Otil(\qmass)$ over the block. The same bound applies to queries of arms with $\Delta_k\le8\varepsilon_{\mathrm{flr}}$. There are at most $w$ such queries, each incurring regret at most $8\varepsilon_{\mathrm{flr}}$.

We now check that all levels down to the accuracy floor fit within the block's budget of $w$ queries. Even if all arms remain active, the total number of queries satisfies
\[
\sum_{r:\,\varepsilon_r\ge\varepsilon_{\mathrm{flr}}}\sum_k
\left\lceil C_{\mathrm{me}}\max\{1,\sigma_k/\varepsilon_r\}L\right\rceil
\le C_q\left(KLr_{\max}+\frac{2\snorm1 L}{\varepsilon_{\mathrm{flr}}}\right)
\le w,
\]
for an absolute constant $C_q$. The geometric sum satisfies $\sum_r1/\varepsilon_r\le2/\varepsilon_{\mathrm{flr}}$. Also, $\varepsilon_{\mathrm{flr}}\le1/2$ implies $w\ge2C_{\mathrm{flr}}\qmass Lr_{\max}$. Substituting the definition of $\varepsilon_{\mathrm{flr}}$ bounds the two terms in parentheses by $w/(2C_{\mathrm{flr}})$ and $2w/C_{\mathrm{flr}}$, respectively, before multiplication by $C_q$. The last inequality therefore holds for $C_{\mathrm{flr}}$ sufficiently large relative to $C_q$. Every level prescribed by Algorithm~\ref{alg:elim} fits within the block, so the check on the remaining rounds never stops refinement early.

Combining the large- and small-gap bounds gives $R_{\mathrm{stat}}(w)\le\qmass\,\polylog(Kw/\delta)$ on $\mathcal E$. The probability that $\mathcal E$ fails is $\le\delta$. In that case bounded rewards give per-round regret $\le1$ and block regret $\le w$. This adds at most $\delta w$ in expectation, so
\[
R_{\mathrm{stat}}(w)\;\le\;\qmass\,\polylog(Kw/\delta)+\delta w
\;=\;\Otil(\qmass)+\delta w. \tag*{$\square$}
\]

%% file: appendix/C-drift-within-block.tex
\section{Regret under Drift within a Block (Lemma~\ref{lem:robust})}\label{app:robust}
Write $D:=\Vpath(\mathcal B)$. Lemma~\ref{lem:drift} bounds the estimation error by $\widetilde\varepsilon_r:=\varepsilon_r+D$ at each level with $\varepsilon_r\ge C_0 D$. We call these levels reliable and analyze them first. A union bound over at most $Kr_{\max}$ estimates controls the probability that any estimate at a reliable level violates this bound. On the good event that all these estimates satisfy the bound, we analyze regret against the moving optimum $\mu_t^\star$. This also bounds the regret against the fixed arm in Proposition~\ref{prop:template}.

If the elimination loop never runs, then $w<2C_{\mathrm{flr}}\qmass Lr_{\max}=\Otil(\qmass)$ and the claim follows immediately. If $C_0D>1/2$, no level need be reliable, but the block regret is at most $w<2C_0wD$. We may therefore assume the loop runs and its first level is reliable.

We show that a near-optimal arm remains active at every reliable level and that the algorithm eliminates arms with persistently large gaps once the resolution is comparable to those gaps.

Let $S_r$ be the active set at level $r$ and $t_r$ its first query round. Write $M_r:=\max_{k\in S_r}\mu_{k,t_r}$ for the largest mean in $S_r$ at that round and let $k_r^\star$ attain it. Lemma~\ref{lem:drift} bounds all estimation errors relative to the means at $t_r$, even though the learner estimates different arms at different rounds. If $k_r^\star$ survives, then $k_r^\star\in S_{r+1}$ and $M_{r+1}\ge\mu_{k_r^\star,t_{r+1}}\ge\mu_{k_r^\star,t_r}-D=M_r-D$. Otherwise, let $\hat k_r\in\argmax_{j\in S_r}\widehat\mu_j$. The elimination test always retains the arm $\hat k_r$ with the largest estimate, so $\hat k_r\in S_{r+1}$. Since eliminating $k_r^\star$ requires $\widehat\mu_{\hat k_r}>\widehat\mu_{k_r^\star}+2\varepsilon_r$, the error bounds give
\[
\begin{gathered}
\mu_{\hat k_r,t_r}\;\ge\;\widehat\mu_{\hat k_r}-\widetilde\varepsilon_r
\;>\;\mu_{k_r^\star,t_r}+2\varepsilon_r-2\widetilde\varepsilon_r
\;=\;M_r-2D,\\
\text{whence}\qquad
M_{r+1}\;\ge\;\mu_{\hat k_r,t_{r+1}}
\;\ge\;\mu_{\hat k_r,t_r}-D
\;>\;M_r-3D.
\end{gathered}
\]
In either case $M_{r+1}\ge M_r-3D$ at reliable levels. Since the resolution decreases geometrically, all reliable levels come before any unreliable ones. Starting from $S_1=[K]$ and summing over at most $r_{\max}$ reliable levels gives
\[
M_r\ge M_1-3D(r-1)=\mu^\star_{t_1}-3D(r-1).
\]
The moving optimum changes by at most $D$ across the block. Thus at each reliable level the active set contains an arm whose gap throughout that level is at most
\[
\gamma:=3Dr_{\max}+2D=O(D\log w).
\]

We next bound the gaps of the surviving arms. Fix an active arm $k$ at a reliable level $r$. The gap of $k_r^\star$ is at most $\gamma$. Writing $\widehat\mu_{\max}:=\max_{j\in S_r}\widehat\mu_j$, we have
\[
\widehat\mu_{\max}\ge\widehat\mu_{k_r^\star}
\ge\mu^\star_{t_r}-\gamma-\widetilde\varepsilon_r,
\qquad
\widehat\mu_k\le\mu_{k,t_r}+\widetilde\varepsilon_r.
\]
If $\Delta_{k,t_r}:=\mu^\star_{t_r}-\mu_{k,t_r}>4\varepsilon_r+2D+\gamma$, then $\widehat\mu_{\max}-\widehat\mu_k>2\varepsilon_r$ and the algorithm eliminates $k$. For $r>1$, every arm active at level $r$ survived the preceding reliable level, whose resolution was $2\varepsilon_r$. Its gap at $t_{r-1}$ was therefore at most $8\varepsilon_r+2D+\gamma$. By any round of level $r$, that gap can have increased by at most $2D$. At the first level we use $\Delta_{k,t}\le1=2\varepsilon_1$. Thus each query at a reliable level $r$ incurs regret $O(\varepsilon_r+\gamma)$.

Let $\varepsilon_{\min}$ be the resolution of the last reliable level executed. Summing the per-query bound over the $m_{k,r}=\lceil C_{\mathrm{me}}\max\{1,\sigma_k/\varepsilon_r\}L\rceil$ calls for each active arm gives
\[
\sum_{r\ \mathrm{reliable}}\sum_{k\in S_r} m_{k,r}\,O(\varepsilon_r+\gamma)
=O\!\left(
LK+LKr_{\max}\gamma+Lr_{\max}\snorm1
+\frac{L\snorm1\gamma}{\varepsilon_{\min}}
\right)
=\Otil(\qmass)+\Otil(KD),
\]
where we used $\sum_r\varepsilon_r\le1$, $\sum_r1/\varepsilon_r\le2/\varepsilon_{\min}$, $\varepsilon_{\min}\ge C_0D$, and $\gamma=O(Dr_{\max})$. Since the loop runs, $\varepsilon_{\mathrm{flr}}\le1/2$ and therefore $w\ge2C_{\mathrm{flr}}\qmass Lr_{\max}\ge K$. We can thus absorb $\Otil(KD)$ into $\Otil(wD)$.

If only one arm remains after a reliable level, the preceding argument shows that its gap stays within $O(\gamma)=\Otil(D)$ for the rest of the block. Committing to it costs $\Otil(wD)$. Otherwise, the algorithm either continues to an unreliable level or stops at the accuracy floor.

If the next level is unreliable, then $\varepsilon_{\min}/2<C_0D$, so $\varepsilon_{\min}<2C_0D$. By the elimination test at the last reliable level, \emph{every} surviving arm has gap $O(\varepsilon_{\min}+\gamma+D)=O(D\log w)$ throughout the block. Later levels can only remove arms. Even if their estimates are unreliable, each subsequent query or commitment round incurs regret $\Otil(D)$, for a total of $\Otil(wD)$. If all levels executed are reliable and the loop stops at the accuracy floor, then $\varepsilon_{\min}<2\varepsilon_{\mathrm{flr}}$ and hence $D<2\varepsilon_{\mathrm{flr}}/C_0$. The same elimination test bounds every survivor's gap by $O(\varepsilon_{\mathrm{flr}}+\gamma)$, so commitment costs $\Otil(\qmass+wD)$.

Combining the query and commitment bounds gives regret $\Otil(\qmass+wD)$ against the moving optimum on the good event. On the complementary event, whose probability is at most $\delta$, regret is at most $w$. Since the moving optimum is at least as good as the fixed arm at every round, we obtain
\[
R_{\mathcal B}^{\mathrm{fix}}
\le\Otil\big(\qmass+w\Vpath(\mathcal B)\big)+\delta w.
\]
This is~\eqref{eq:robust} with $R_{\mathrm{stat}}(w)=\Otil(\qmass)+\delta w$ and $\kappa(w)=\polylog(Kw/\delta)$. When $\Vpath(\mathcal B)\le\varepsilon_{\mathrm{flr}}/C_0$, all levels are reliable and the regret on the good event has the stationary order $\Otil(\qmass)$. For larger $\Vpath(\mathcal B)$, the $\Otil(wD)$ term dominates. Summing this term over blocks uses only $\sum_{\mathcal B}\Vpath(\mathcal B)\le V_T$, with no restriction on how much the means change in any one round. Replacing $\Vpath(\mathcal B)$ by the action-induced variation $\Vpath_{\A}(\mathcal B)$ motivates the hypothesis of Theorem~\ref{thm:lin}. A separate argument is needed to verify it for a particular linear-bandit subroutine. \hfill$\square$

%% file: appendix/D-mab-upper-bound.tex
\section{Proof of the MAB Upper Bound (Theorem~\ref{thm:mab-ub})}\label{app:mab-ub}
By Lemma~\ref{lem:stat-block}, $R_{\mathrm{stat}}(w)=\Otil(\qmass)+\delta w=\Otil(\qmass)$ at $\delta=1/(2T)$, and Lemma~\ref{lem:robust} establishes~\eqref{eq:robust} with $\kappa(w)=\polylog(Kw/\delta)$. Proposition~\ref{prop:template} then gives
\[
R(T)=\Otil\left(\frac{T}{w}\qmass+V_Tw\right).
\]
The learning term $\frac{T}{w}\qmass$ decreases as $w$ grows, while the drift term $V_T w$ increases. For a positive budget, the sum is minimized when the two terms are equal, giving
\[
\frac{T}{w}\,\qmass=V_T w\quad\Longleftrightarrow\quad w^\star=\sqrt{\tfrac{\qmass T}{V_T}},
\]
up to logarithmic factors. For $V_T\ge\qmass/T$, rounding this window up and capping it at $T$ changes the bound by at most an absolute factor and gives $R(T)=\Otil(\sqrt{\qmass V_TT})$. If $V_T<\qmass/T$, taking $w=T$ gives $R(T)=\Otil(\qmass+V_TT)=\Otil(\qmass)$. Combining the two cases yields $R(T)=\Otil(\qmass+\sqrt{\qmass V_TT})$. Since $\qmass\le3K/2$, this is $\Otil(K+\sqrt{KV_TT})$, as stated in Theorem~\ref{thm:mab-ub}. \hfill$\square$

\subsection{The moderate-drift regime}\label{app:moderate}
For bounded rewards we call
\[
\sqrt{K/T}\;\lesssim\;V_T\;\lesssim\;T/K
\]
the moderate-drift regime, where $\lesssim$ hides constant and logarithmic factors. In this range, the variation term governs the classical minimax rate $\Thetil(\sqrt{KT}+(KV_T)^{1/3}T^{2/3})$. The two terms are equal at the lower endpoint, since $(KV_T)^{1/3}T^{2/3}=\sqrt{KT}$ exactly when $V_T=\sqrt{K/T}$. Below this point the stationary term $\sqrt{KT}$ dominates. At the upper endpoint, the variation term reaches $T$, since $(KV_T)^{1/3}T^{2/3}=T$ exactly when $V_T=T/K$. Above this point the classical rate is linear in $T$. The regime is nonempty when $T\ge K$. Then every $V_T$ in this range satisfies $V_T\ge\sqrt{K/T}\ge K/T$. The variation term therefore dominates $\qmass=\Theta(K)$ in Theorem~\ref{thm:mab-ub}, giving the quantum rate $\Otil(\sqrt{KV_TT})$. The ratio of the quantum and classical rates is
\[
\frac{\sqrt{KV_TT}}{(KV_T)^{1/3}T^{2/3}}=\Big(\frac{KV_T}{T}\Big)^{1/6}\le1,
\]
which decreases from $1$ at the upper endpoint to $(K/T)^{1/4}$ at the lower endpoint. The variation term in the quantum rate dominates over the wider range $K/T\lesssim V_T\lesssim T/K$, where Theorem~\ref{thm:mab-lb} gives a matching lower bound.

%% file: appendix/E-unknown-budget.tex
\section{Upper Bound for an Unknown Variation Budget (Theorem~\ref{thm:bob})}\label{app:bob}
If $\qmass>T$, then $\qmass^{1/3}T^{2/3}\ge T$ and the theorem follows from $R(T)\le T$. Assume $\qmass\le T$. The epoch length $E=\min\{T,\lceil\qmass^{2/3}T^{1/3}\rceil\}$ satisfies $E\le T$, so the number of epochs $m=\lceil T/E\rceil$ satisfies $m\le2T/E$. If $E=1$, then $T=1$ and the result again follows from $R(T)\le T$. We therefore assume $E\ge2$. Let $e_i\le E$ and $\Vpath_i$ denote the length and internal variation of epoch $i$, respectively. Then $\sum_i\Vpath_i\le V_T$.

Algorithm~\ref{alg:bob} uses companion calls because an oracle query inside a quantum computation yields no separate reward sample for EXP3. We group consecutive rounds into pairs. The first call in each pair is the \emph{primary} call, the next query of Algorithm~\ref{alg:elim}. The second is a forward query to the same arm on a fresh register. We measure it immediately to obtain $X_{i,s}\in[0,1]$. The base algorithm ignores this sample. Each epoch contains $n_i=\lfloor e_i/2\rfloor$ pairs and at most one unpaired round. For fixed $w\in J$, let $\mathrm{base}(w)$ restart Algorithm~\ref{alg:elim} every $w$ primary calls and at every epoch boundary, with confidence $1/(2T)$ per block. Let
\[
Z_i(w):=\sum_{s=1}^{n_i}X_{i,s}
\]
be the sum of the companion rewards in epoch $i$. The corresponding payoff is $2Z_i(w)\in[0,E]$. Algorithm~\ref{alg:bob} observes $Z_i=Z_i(w_i)$.

We first bound regret on the primary rounds. Between two successive primary calls, a mean can change and then return to its original value. We therefore bound changes in both the means and the oracles by summing over all intervening rounds, including the companion calls. The proof of Lemma~\ref{lem:drift} then applies to the primary calls with total variation at most $\Vpath_i$ for the epoch. Proposition~\ref{prop:template} and Lemmas~\ref{lem:stat-block}--\ref{lem:robust} give
\[
R_i^{\rm pri}(w)
\le\Otil\left(\left(\frac{n_i}{w}+1\right)\qmass+w\Vpath_i\right).
\]
Write $d_t=\max_k|\mu_{k,t+1}-\mu_{k,t}|$ and let $\Delta_{a,t}=\mu_t^\star-\mu_{a,t}$ denote the instantaneous gap. The companion call uses the same arm one round later, so $\Delta_{a,t+1}\le\Delta_{a,t}+2d_t$. Over the epoch, the companion calls incur at most the regret of the primary calls plus $2\Vpath_i$. Any unpaired round costs at most one. Summing over epochs gives
\[
R(\mathrm{base}(w))
\le\Otil\left(\left(\frac{T}{w}+m\right)\qmass+wV_T\right)+2V_T+m
=\Otil\left(\frac{T}{w}\qmass+wV_T\right). \tag{S1}
\]
The last equality follows from $w\le\lfloor E/2\rfloor$, which implies $m\le2T/E\le T/w$, together with $\qmass\ge1$ and $w\ge1$.

We next bound the error in expected reward when we use twice the companion reward to represent both rounds of a pair. Let $\mathcal F_{i,s}$ denote the history just before pair $s$ in epoch $i$, including the choice of primary action $a_{i,s}$ at round $t_{i,s}$. Since the companion call uses a fresh register and the base algorithm ignores its outcome, we have
\[
\left|2\E Z_i(w)
-\E\sum_{s=1}^{n_i}\big(\mu_{a_{i,s},t_{i,s}}+\mu_{a_{i,s},t_{i,s}+1}\big)\right|
\le\sum_{s=1}^{n_i}d_{t_{i,s}}\le\Vpath_i, \tag{S2}
\]
where we used $\E[X_{i,s}\mid\mathcal F_{i,s}]=\mu_{a_{i,s},t_{i,s}+1}$ and $|\mu_{a_{i,s},t_{i,s}+1}-\mu_{a_{i,s},t_{i,s}}|\le d_{t_{i,s}}$. An unpaired round adds at most one. Thus replacing total reward by twice the sum of the companion rewards, $2\sum_iZ_i$, changes the expectation by at most $V_T+m$. This holds both for a fixed window and for the windows chosen by EXP3.

To apply the EXP3 guarantee, imagine sampling a table of payoffs in advance, independently of the random seed of EXP3. For each epoch $i$ and window $w\in J$, simulate an independent run of $\mathrm{base}(w)$ from a fresh state, including all random choices and measurement outcomes. Record its companion sum $Z_i(w)$. In epoch $i$, use the run for the window selected by EXP3. This gives the same distribution as Algorithm~\ref{alg:bob} because the environment is fixed in advance and the base learner starts each epoch from a fresh state. Conditional on this table, EXP3 faces a standard adversarial bandit problem with gains $2Z_i(w)/E\in[0,1]$. For every fixed $w\in J$, its regret guarantee gives
\[
\E\sum_{i=1}^m2\big(Z_i(w)-Z_i(w_i)\big)
\le2E\sqrt{(e-1)m|J|\log|J|}
=\Otil\big(\sqrt{ET}\big), \tag{S3}
\]
with zero regret from window selection when $|J|=1$. Write $\mathrm{Rew}(\cdot)$ for a policy's total reward. Combining (S1)--(S3) gives, for every $w\in J$,
\[
\begin{aligned}
R(T)
&\le\left(\E\sum_t\mu_t^\star-\E\sum_i2Z_i(w)\right)
 +\E\sum_i2\big(Z_i(w)-Z_i(w_i)\big)\\
&\qquad+\left(\E\sum_i2Z_i(w_i)-\E\mathrm{Rew}(\text{Algorithm \ref{alg:bob}})\right)\\
&\le\Otil\left(\frac{T}{w}\qmass+wV_T+\sqrt{ET}\right).
\end{aligned}
\tag{S4}
\]
The bound absorbs the payoff approximation error $V_T+m$ because $V_T\le\sqrt{\qmass V_TT}$ for $V_T\le T$ and $m=O(T\qmass/E)=O(T\qmass/w)$ for $w\le E/2$.

Finally, let $W=\max\{1,\lfloor E/2\rfloor\}=\Theta(E)$. For $V_T>0$, set $w^\star=\sqrt{\qmass T/V_T}$. Take $w^\star=\infty$ when $V_T=0$. Choose $w^\dagger$ as the largest power of two at most $\min\{w^\star,W\}$. Then $w^\dagger\ge\tfrac12\min\{w^\star,W\}$. If $w^\star\le W$, we have
\[
\frac{T}{w^\dagger}\qmass+w^\dagger V_T
=O\big(\sqrt{\qmass V_TT}\big).
\]
If $w^\star>W$, then $V_T<\qmass T/W^2$ and, since $W=\Theta(E)$,
\[
\frac{T}{w^\dagger}\qmass+w^\dagger V_T
=O\left(\frac{T}{E}\qmass\right).
\]
For $E=\Theta(\qmass^{2/3}T^{1/3})$, $T\qmass/E\asymp\sqrt{ET}\asymp\qmass^{1/3}T^{2/3}$, so (S4) proves
\[
R(T)\le\Otil\left(\sqrt{\qmass V_TT}+\qmass^{1/3}T^{2/3}\right)
\]
for every $V_T\in[0,T]$. Algorithm~\ref{alg:bob} does not need to know $V_T$.

Since $\qmass\le3K/2$, this gives $\Otil(\sqrt{KV_TT}+K^{1/3}T^{2/3})$ as stated in Theorem~\ref{thm:bob}. The first term dominates the second exactly when $V_T\ge(T/K)^{1/3}$. For bounded rewards, both terms are at most the classical known-$V_T$ rate $\Thetil((KV_T)^{1/3}T^{2/3})$ whenever $1\lesssim V_T\le T/K$. \hfill$\square$

%% file: appendix/F-lower-bounds.tex
\section{Lower-Bound Proofs}\label{app:lb}

\subsection{The common-support reward family}\label{app:lb-family}
In every lower-bound instance, each arm keeps the same set of possible rewards. Changing an arm's mean changes the probabilities of these rewards, so observing a reward value alone cannot identify the environment with certainty. We use this family to derive the oracle distance bound in Lemma~\ref{lem:com}.

\begin{definition}[Per-arm common-support family]\label{def:family}
For an arm $k$ with $\sigma_k>0$, rewards take the two values $v^{(k)}_\pm=\tfrac12\pm\sigma_k$, with $\Pr[v^{(k)}_+]=p_k(\mu)=\tfrac12+\tfrac{\mu-1/2}{2\sigma_k}$ for target mean $\mu$. Whenever $|\mu-\tfrac12|\le\sigma_k/2$ this is a valid distribution with mean $\mu$, weight $p_k\in[\tfrac14,\tfrac34]$, and variance $4\sigma_k^2p_k(1-p_k)\le\sigma_k^2$. The support does not depend on $\mu$: only the amplitude weight moves. Arms with $\sigma_k=0$ are pinned at mean $\tfrac12$ and are never used as needles.

To specify the full reward oracle, let the distinguished initialization state $|0\rangle$ and the two value states $|v^{(k)}_-\rangle,|v^{(k)}_+\rangle$ be orthonormal, and set
\[
|\phi_{k,\mu}\rangle
=\sqrt{1-p_k(\mu)}\,|v^{(k)}_-\rangle+\sqrt{p_k(\mu)}\,|v^{(k)}_+\rangle.
\]
On their ambient register define the canonical Givens completion
\[
\mathcal O_{k,\mu}
=I-|0\rangle\langle0|-|\phi_{k,\mu}\rangle\langle\phi_{k,\mu}|
{}+|\phi_{k,\mu}\rangle\langle0|-|0\rangle\langle\phi_{k,\mu}|.
\]
This unitary maps $|0\rangle$ to $|\phi_{k,\mu}\rangle$, maps $|\phi_{k,\mu}\rangle$ to $-|0\rangle$, and is the identity on their joint orthogonal complement.
\end{definition}

We need to bound the effect of changing the mean on any state the learner might query. First compare the two states that the oracles prepare. If $p=p_k(\mu)$ and $q=p_k(\mu')$, then for $p,q\in[\tfrac14,\tfrac34]$ the mean-value theorem gives
\[
\big\||\phi_{k,\mu}\rangle-|\phi_{k,\mu'}\rangle\big\|_2
\le2|p-q|\le\frac{|\mu-\mu'|}{\sigma_k}.
\]
Subtracting the two Givens completions leaves a difference of rank-one projectors and two rank-one cross terms. Bounding each by the distance between the prepared states gives
\[
\|\mathcal O_{k,\mu}-\mathcal O_{k,\mu'}\|_\op
\le3\big\||\phi_{k,\mu}\rangle-|\phi_{k,\mu'}\rangle\big\|_2
\le C_{\rm rot}\frac{|\mu-\mu'|}{\sigma_k}
\]
with $C_{\rm rot}=3$. This proves Proposition~\ref{prop:family}, since every mean path in the family satisfies Assumption~\ref{ass:oracle-smooth} with $L_{\mathcal O}=3$. For a mean shift of at most $\varepsilon$, the largest possible oracle distance is $\eta_k(\varepsilon):=\max\{\|\mathcal O_{k,\mu}-\mathcal O_{k,\mu'}\|_\op:|\mu-\mu'|\le\varepsilon\}$. The bound $\eta_k(\varepsilon)\le C_{\rm rot}\varepsilon/\sigma_k$ gives the factor $6\varepsilon/\sigma_k$ in Lemma~\ref{lem:com}. The same bound holds for inverse calls because $\|U^\dagger-V^\dagger\|_\op=\|U-V\|_\op$. For controlled calls, adding an identity block leaves the operator norm of the difference unchanged.

In each construction below, the gap satisfies $\varepsilon\le\bar\sigma/4<\sigma_j/2$ for every arm whose mean changes. The resulting means therefore stay in the permitted range.

\subsection{Access model and change of measure for the lower bound (Lemma~\ref{lem:com})}\label{app:lb-com}
Our algorithms use per-arm access (Definition~\ref{def:oracle}). The lower bound also covers learners that retain quantum memory when they switch arms. We define this larger class before proving Lemma~\ref{lem:com}.

\begin{definition}[Learners that query one arm at a time]\label{def:one-arm}
A learner holds a classical record and a quantum workspace. The record contains its random seed and the outcome of every measurement it has made so far. The workspace is a quantum register of any finite dimension, which starts in a fixed state that is the same in every environment. At each query-round $t\in[T]$ the learner makes exactly one oracle call. As a function of its current record, it chooses the arm $a_t\in[K]$ that the call addresses and the type of the call: $\mathcal O_{a_t,t}$, its inverse, or either of these controlled on a qubit of the workspace. It applies that call to registers of the workspace. Between calls it may apply any unitary to the workspace that does not depend on the environment (it may depend on the record), and it may measure any part of the workspace; each outcome is appended to the record. Round $t$ is charged the regret $\mu_t^\star-\mu_{a_t,t}$ of the arm the call addresses, as in~\eqref{eq:regret}.
\end{definition}

The learner's quantum memory consists of the registers it has yet to measure. Under Definition~\ref{def:one-arm}, the learner may keep these registers for as many rounds as it wishes, even as it switches arms or measures other registers. Its memory may remain entangled with outputs of earlier calls. The learner may even postpone all measurements until the end of the horizon.

A segment consists of the query-rounds between two consecutive measurements. The learner receives no new classical information during a segment. Thus its record at the start determines which arm to query and which type of call to make at every round in that segment. These calls may address several arms.

The restriction concerns how the learner chooses an arm. It must use its classical record to make that choice. For example, a query to $\sum_a|a\rangle\langle a|\otimes\mathcal O_{a,t}$ with the arm register in superposition falls outside this class. Appendix~\ref{app:coherent} discusses this stronger form of access.

Per-arm access is a special case. Under Definition~\ref{def:oracle}, each stage queries a single arm and ends with a measurement. The learner carries no quantum state into the next stage, so it retains no quantum memory when switching arms. Lemma~\ref{lem:com} and Theorem~\ref{thm:mab-lb} therefore cover our algorithms.

To prove Lemma~\ref{lem:com}, we use the unhalved trace norm $\|A\|_{\tr}=\Tr\sqrt{A^\dagger A}$. Consider any interval of at most $H$ query-rounds. The learner may start this interval in any classical--quantum state shared by the two environments. If an endpoint falls inside a segment, we split the segment there for the analysis without taking an extra measurement. Each nonempty segment contains at least one call. We can therefore fix an upper bound $P$ on the number of segments and pad shorter sequences with identity operations that use no calls.

Segment $p$ runs from the $(p-1)$st to the $p$th measurement. Its length $L_p$ and the arm $a_{p,s}$ addressed by each call $s\le L_p$ depend only on the initial record $R_{p-1}$. This is enough even if the learner switches arms and retains quantum memory within a segment. After $p$ segments in environment $\nu$, the state is $\rho_p^{\nu}=\sum_r\Pr_{\nu}(R_p=r)|r\rangle\langle r|\otimes\omega_r^{\nu}$. It is block-diagonal in the record, with $\omega_r^{\nu}$ the quantum state conditional on record $r$. The same representation holds under $\nu'$. Let $\Phi_p^{\nu}$ denote the channel for segment $p$ in environment $\nu$. On each branch it applies the unitary $V_r^{\nu}=W_{L_p(r)}\mathcal O^{\nu}_{a_{p,L_p(r)}(r),t_{L_p(r)}}\cdots W_1\mathcal O^{\nu}_{a_{p,1}(r),t_1}W_0$ with input-independent $W_i$, followed by a fixed measurement $M_p$. Define $\Phi_p^{\nu'}$ in the same way. The triangle inequality gives
\[
\|\rho_p^{\nu}-\rho_p^{\nu'}\|_{\tr}\le
\underbrace{\|\Phi_p^{\nu}(\rho_{p-1}^{\nu})-\Phi_p^{\nu}(\rho_{p-1}^{\nu'})\|_{\tr}}_{\le\|\rho_{p-1}^{\nu}-\rho_{p-1}^{\nu'}\|_{\tr}\ (\Phi_p^{\nu}\ \mathrm{CPTP})}
+\;\|\Phi_p^{\nu}(\rho_{p-1}^{\nu'})-\Phi_p^{\nu'}(\rho_{p-1}^{\nu'})\|_{\tr}.
\]
The first term measures how much of the difference from earlier segments remains. The second measures the effect of applying the two channels to the same input. Conditioning on the classical record to compare $\nu$ and $\nu'$ gives
\[
\|\Phi_p^{\nu}(\rho_{p-1}^{\nu'})-\Phi_p^{\nu'}(\rho_{p-1}^{\nu'})\|_{\tr}\;\le\;\sum_r\Pr\nolimits_{\nu'}(R_{p-1}=r)\,\|\Phi_{p,r}^{\nu}(\omega_r^{\nu'})-\Phi_{p,r}^{\nu'}(\omega_r^{\nu'})\|_{\tr}.
\]
On each branch $r$ the schedule fixes the arm for every call. The unitaries $V_r^{\nu}$ and $V_r^{\nu'}$ therefore differ only at calls to arm $k$. Replacing one factor at a time and using unitary invariance of the operator norm gives
\[
\big\|V_r^{\nu}-V_r^{\nu'}\big\|_\op
\;\le\;\sum_{s=1}^{L_p(r)}\big\|\mathcal O^{\nu}_{a_{p,s}(r),t_s}-\mathcal O^{\nu'}_{a_{p,s}(r),t_s}\big\|_\op
\;\le\;n_k(p,r)\,\eta_k(\varepsilon),
\]
where $n_k(p,r)$ counts the calls in segment $p$ to arm $k$. Terms with $a_{p,s}(r)\ne k$ vanish because $\nu$ and $\nu'$ use identical oracles for all arms other than $k$ at every round. Measurement cannot increase trace distance, and $\|V\omega V^\dagger-W\omega W^\dagger\|_{\tr}\le2\|V-W\|_\op$ for every state $\omega$. Thus the second term is at most $2\eta_k(\varepsilon)\,\E_{\nu'}[n_k(p)]$. Summing over $p$ and using $\rho_0^{\nu}=\rho_0^{\nu'}$ gives $\|\rho_P^{\nu}-\rho_P^{\nu'}\|_{\tr}\le2\eta_k(\varepsilon)\,\E_{\nu'}[N_k]\le(6\varepsilon/\sigma_k)\,\E_{\nu'}[N_k]$. The final states are denoted by $\rho^{\nu}$ and $\rho^{\nu'}$ in Lemma~\ref{lem:com}. The last inequality uses $\eta_k(\varepsilon)\le3\varepsilon/\sigma_k$ (Appendix~\ref{app:lb-family}).

Each branch satisfies $\sum_p n_k(p)=N_k$. Even if the learner switches arms several times before measuring, the bound counts only its calls to arm $k$. This counting argument relies on the classical record specifying one arm per call. If the learner instead queries $\sum_a|a\rangle\langle a|\otimes\mathcal O_{a,t}$ with the arm index in superposition, the difference between $\nu$ and $\nu'$ can persist on a branch that queries several arms at once. Appendix~\ref{app:coherent} considers this case. Throughout the proof we required only that the two input states agree. This allows the learner to start the interval with a workspace entangled with earlier outputs.
\hfill$\square$

\subsection{Location needle (Lemma~\ref{lem:perbatch})}\label{app:lb-location}
In the null environment $\nu_0$, all arms have mean $\tfrac12$. Environment $\nu_j$ places the needle on arm $j\in G$. Write $n_j=\E_{\nu_0}[N_j]$, where $N_j$ counts the batch's queries to arm $j$. The learner may query arms outside $G$, but these queries use up rounds without revealing the needle's location, since their means stay at $\tfrac12$ in every environment. In particular, $\sum_{j\in G}n_j\le H$. The learner can record $N_j$ in a classical counter without changing its behavior. We can therefore compare the expectation of $N_j$ across environments as an observable with values in $[0,H]$. Environments $\nu_0$ and $\nu_j$ differ only in the mean of arm $j$, by $\varepsilon\le\sigma_j/2$. Applying Lemma~\ref{lem:com} with $\eta_j(\varepsilon)\le C_{\rm rot}\varepsilon/\sigma_j$ gives
\[
\E_{\nu_j}[N_j]\;\le\;n_j+H\,\|\rho_P^{\nu_0}-\rho_P^{\nu_j}\|_{\tr}
\;\le\;n_j\big(1+2C_{\rm rot}H\varepsilon/\sigma_j\big)
\;\le\;n_j\big(1+4C_{\rm rot}H\varepsilon/\bar\sigma\big),
\]
using $\sigma_j>\bar\sigma/2$ in the last step. Under $\nu_j$ the unique best arm is $j$ and its gap over every other arm is $\varepsilon$. The expected regret in the batch is therefore at least $\varepsilon(H-\E_{\nu_j}[N_j])$. Call the position $j$ resolved if $\E_{\nu_j}[N_j]>H/2$. At an unresolved position the expected regret is $\ge\varepsilon H/2$. Each resolved position requires $n_j>\tfrac{H/2}{1+4C_{\rm rot}H\varepsilon/\bar\sigma}$, so the query budget limits the number of resolved positions to at most
\[
2\big(1+4C_{\rm rot}H\varepsilon/\bar\sigma\big)
\;\le\;2+8C_{\rm rot}\,\frac{S_G}{c_0\bar\sigma}
\;\le\;2+\frac{8C_{\rm rot}}{c_0}\,K_G\;\le\;\frac{K_G}{2},
\]
where the middle steps use $H\varepsilon\le S_G/c_0$ and $S_G\le K_G\bar\sigma$. The last inequality follows from $K_G\ge8$ and $c_0\ge32C_{\rm rot}$, which give $2\le K_G/4$ and $8C_{\rm rot}K_G/c_0\le K_G/4$. Thus at least half the positions remain unresolved. For a uniformly placed needle, the expected regret in the batch is $\ge\tfrac12\cdot\tfrac{\varepsilon H}{2}=\varepsilon H/4$.
\hfill$\square$

\subsection{Sign needle (Lemma~\ref{lem:sign})}\label{app:lb-sign}
Write $\nu_\pm$ for the two environments with $\mu_{k_0}=\tfrac12\pm\varepsilon$ and every other arm fixed at $\tfrac12$. Let $N:=\E_{\nu_-}[N_{k_0}]$ and $N':=\E_{\nu_+}[N_{k_0}]$. Queries to arms other than $k_0$ reveal nothing about the sign. Since $\nu_+$ and $\nu_-$ differ only at arm $k_0$, by $2\varepsilon\le\sigma_{k_0}/2$, Lemma~\ref{lem:com} gives $\|\rho_P^{\nu_+}-\rho_P^{\nu_-}\|_{\tr} \le4C_{\rm rot}(\varepsilon/\sigma_{k_0})N$. Under $\nu_-$ every fixed arm is optimal and each play of $k_0$ costs $\varepsilon$, so $R_-\ge\varepsilon N$. Under $\nu_+$ the best arm is $k_0$ and each play of a fixed arm costs $\varepsilon$, so $R_+\ge\varepsilon(H-N')$. If $N\ge H/4$, then $R_-\ge\varepsilon H/4$. Otherwise $N<H/4$, and the constraint $\varepsilon H\le\sigma_{k_0}/c_0$ with $c_0\ge8C_{\rm rot}$ gives $\|\rho_P^{\nu_+}-\rho_P^{\nu_-}\|_{\tr} \le C_{\rm rot}\varepsilon H/\sigma_{k_0}\le\tfrac18$. Applying this bound to the query count $N_{k_0}$ yields $N'\le N+H/8<3H/8$, so $R_+\ge\tfrac58\varepsilon H$. In either case $\tfrac12(R_++R_-)\ge\varepsilon H/8$. Thus the learner must either incur regret by querying $k_0$ often under $\nu_-$ or have too little information to distinguish the signs reliably.
\hfill$\square$

\subsection{MAB lower bound (Theorem~\ref{thm:mab-lb})}\label{app:lb-theorem}
Theorem~\ref{thm:mab-lb} gives a bound for $\sigma_k=\tfrac12$ and an $\Omtil$ bound for general deviation profiles. Both statements follow from a bound for groups of arms with comparable deviations. For a deviation profile with $\sigma_{\max}:=\max_k\sigma_k>0$ and $K\ge2$, group the arms satisfying $\sigma_k\ge\sigma_{\max}/K^2$ into dyadic intervals by deviation. For each group $G$ write $S_G=\sum_{k\in G}\sigma_k$ and $\bar\sigma_G=\max_{k\in G}\sigma_k$. (i) For every such $G$ and every $V_T\in[c_1S_G/T,\,c_2\bar\sigma_G^2T/S_G]$, any learner that queries one arm at a time satisfies $\sup R(T)\ge c\sqrt{S_GV_TT}$. We take the supremum over environments in the family of Proposition~\ref{prop:family} with variation at most $V_T$. (ii) Consequently $\sup R(T)=\Omtil(\sqrt{\snorm1V_TT})$ for $V_T\in[c_1\snorm1/T,\,c_2\bar\sigma_{G^\star}^2T/S_{G^\star}]$, where $G^\star$ maximizes $S_G$. When $\sigma_k=\tfrac12$ for every $k$, all arms belong to a single group with $S_G=K/2$ and $\bar\sigma_G=\tfrac12$. Thus (i) gives Theorem~\ref{thm:mab-lb}'s bound $c\sqrt{KV_TT}$ on $[c_1K/T,c_2T/K]$ after adjusting the absolute constants.

We first prove (i) for a fixed group $G$. Write $\bar\sigma=\bar\sigma_G=\max_{k\in G}\sigma_k$, so $S_G\in(K_G\bar\sigma/2,\,K_G\bar\sigma]$. If $K_G\ge8$, place a location needle in $G$. If $K_G<8$, use a sign needle on the arm of $G$ with the largest deviation, which is $>\bar\sigma/2$. In the latter case $S_G\le8\bar\sigma$, so the constraints $\varepsilon\le S_G/(c_0'H)$ and $\varepsilon\le\sigma_{k_0}/(c_0H)$ agree up to an absolute constant. Lemma~\ref{lem:perbatch} or~\ref{lem:sign} thus gives expected regret $\ge\varepsilon H/8$ in a batch whenever $\varepsilon\le S_G/(c_0''H)$ and $\varepsilon\le\bar\sigma/8$. We draw a fresh needle independently at each batch boundary. Conditional on the past classical record and earlier needle draws, all choices of the new needle leave the learner with the same initial quantum state. Because Lemma~\ref{lem:com} allows any common initial state, Lemma~\ref{lem:perbatch} or~\ref{lem:sign} still applies even when a batch begins or ends inside a segment. Consider the $m=\lfloor T/H\rfloor$ complete batches and ignore any remaining rounds. By increasing the constant at the lower end of the variation range, we can choose the integer batch length $H$ so that $H\le T/2$ and hence $mH\ge T/2$. Summing over batches gives $R(T)\ge m\varepsilon H/8\ge\varepsilon T/16$ provided that $\varepsilon\le S_G/(c_0''H)$, the variation budget condition $2\varepsilon T/H\le V_T$ holds on every path, and $\varepsilon\le\bar\sigma/8$. We balance the first two constraints. The choice
\[
H^\star\asymp\sqrt{\tfrac{S_GT}{V_T}},\qquad \varepsilon^\star\asymp\sqrt{\tfrac{S_GV_T}{T}},
\qquad\text{gives}\qquad
R(T)\;\ge\;\varepsilon^\star T/16\;\asymp\;\sqrt{S_G\,V_T\,T}.
\]
Specifically, choose an integer $H$ within an absolute factor of $H^\star$ and set $\varepsilon=c_\varepsilon\sqrt{S_GV_T/T}$. Choose $c_\varepsilon>0$ small enough to ensure both $\varepsilon\le S_G/(c_0''H)$ and $2\varepsilon T/H\le V_T$. Increasing $c_1$ ensures $H\le T/2$ at the lower endpoint. Decreasing $c_2$ ensures $H\ge1$ and $\varepsilon\le\bar\sigma/8$ at the upper endpoint. These conditions then hold throughout $V_T\in[c_1S_G/T,\,c_2\bar\sigma^2T/S_G]$. The tighter upper limit is $c_2\bar\sigma^2T/S_G$ because $S_G\ge\bar\sigma$ implies $\bar\sigma^2/S_G\le S_G$. At a batch boundary the location needle changes each mean by at most $\varepsilon$, and the sign needle changes the chosen arm's mean by at most $2\varepsilon$. Thus every sequence of draws satisfies $2\varepsilon(m-1)\le2\varepsilon T/H\le V_T$. Each sequence specifies a deterministic admissible environment. Since the expected regret averaged over sequences meets the displayed lower bound, at least one deterministic environment meets it as well.

To prove (ii), first observe that excluding arms with $\sigma_k<\sigma_{\max}/K^2$ removes at most $K\cdot\sigma_{\max}/K^2\le\snorm1/K$ of $\snorm1$. Group the remaining arms by deviation. Specifically, let $G_i=\{k:\sigma_k\in(2^{-i-1}\sigma_{\max},2^{-i}\sigma_{\max}]\}$, $i=0,1,\ldots$. At most $\Gamma\le2\log_2K+1$ groups are nonempty, so $\max_GS_G\ge(1-\tfrac1K)\snorm1/\Gamma\ge\snorm1/(6\log_2K)$ for $K\ge2$. We can apply (i) to a maximizing group $G^\star$ throughout $V_T\in[c_1\snorm1/T,\,c_2\bar\sigma_{G^\star}^2T/S_{G^\star}]$ because $S_{G^\star}\le\snorm1$. This gives
\[
\sup R(T)\;\ge\;c\sqrt{S_{G^\star}V_TT}\;\ge\;c\sqrt{\frac{\snorm1}{6\log_2K}\,V_TT}
\;=\;\Omtil\big(\sqrt{\snorm1V_TT}\big).
\]
For comparable deviations the retained arms occupy only $O(1)$ groups and the $\log$ factor disappears. For $K<8$, a sign needle on the arm with the largest deviation already gives $\Omega(\sqrt{\sigma_{\max}V_TT})=\Omega(\sqrt{\snorm1V_TT})$, since $\snorm1\le K\sigma_{\max}=O(\sigma_{\max})$.
\hfill$\square$

%% file: appendix/G-linear-bandits.tex
\section{Linear-Bandit Proofs}\label{app:lin}

\subsection{Reduction (Theorem~\ref{thm:lin})}\label{app:lin-reduction}
\begin{algorithm}[ht]
\caption{Restarted quantum linear bandit}
\label{alg:lin-restart}
\begin{algorithmic}[1]
\STATE \textbf{Input:} horizon $T$; window $w$; action set $\A$; stationary routine $\mathsf S$.
\STATE partition $[T]$ into consecutive blocks of length at most $w$
\FOR{each block $\mathcal B$}
\STATE initialize a fresh copy $\mathsf S_{\mathcal B}$ with horizon $|\mathcal B|$
\FOR{each query-round $t\in\mathcal B$}
\STATE let $\mathsf S_{\mathcal B}$ classically select $x_t\in\A$ and its next circuit operation
\STATE execute the requested call to $\mathcal O_{x_t,t}$, its inverse, or its controlled version, with any input-independent gates prescribed by $\mathsf S_{\mathcal B}$; at the end of a stage, measure and update $\mathsf S_{\mathcal B}$
\ENDFOR
\STATE discard any unfinished stage and all state associated with $\mathcal B$
\ENDFOR
\end{algorithmic}
\end{algorithm}

Algorithm~\ref{alg:lin-restart} starts each block with a fresh copy of the stationary subroutine. Its initial state is independent of all previous calls. The stationary regret guarantee includes any unfinished stage at the end of the block. As before, let $R_{\mathrm{stat}}^{\mathrm{lin}}(w,d,\A)$ be the largest such bound over horizons of length at most $w$. Fix a block $\mathcal B=\{b,\ldots,e\}$ and denote the optimal mean reward by $h_{\A}(\theta)=\max_{x\in\A}\langle x,\theta\rangle$. Since
\[
|h_{\A}(\theta)-h_{\A}(\theta')|
\le\sup_{x\in\A}|\langle x,\theta-\theta'\rangle|,
\]
the variation measured over the action set bounds changes in both the optimal mean and the mean of any fixed action. In particular, if $x_{\mathcal B}^\star\in\argmax_{x\in\A}\langle x,\theta_b\rangle$ is optimal at the start of the block, then for any $t\in\mathcal B$,
\[
\begin{aligned}
h_{\A}(\theta_t)-\langle x_{\mathcal B}^\star,\theta_t\rangle
&=\big(h_{\A}(\theta_t)-h_{\A}(\theta_b)\big)
 +\langle x_{\mathcal B}^\star,\theta_b-\theta_t\rangle\\
&\le 2\sum_{s=b}^{t-1}
\sup_{x\in\A}|\langle x,\theta_{s+1}-\theta_s\rangle|
\le2\Vpath_{\A}(\mathcal B).
\end{aligned}
\]
Summing this gap over at most $w$ rounds in each block and adding the regret against $x_{\mathcal B}^\star$ gives
\[
R(T)\le\sum_{\mathcal B}
\left(R_{\mathcal B}^{\mathrm{fix}}+2w\Vpath_{\A}(\mathcal B)\right).
\]
Applying the assumed robustness bound in each block and using $\sum_{\mathcal B}\Vpath_{\A}(\mathcal B)\le B_T$ yields
\[
R(T)\le\left\lceil\frac{T}{w}\right\rceil R_{\mathrm{stat}}^{\mathrm{lin}}(w,d,\A)
+(\kappa_{\mathrm{lin}}(w)+2)B_Tw.
\]
If $B_T\le C_d/T$, choose $w=T$ to obtain $\Otil(C_d)$. Otherwise choose $w=\min\{T,\lceil\sqrt{C_dT/B_T}\rceil\}$. Since $B_T\le T$ for $[0,1]$-valued rewards and $C_d\ge1$, this integer lies in $[1,T]$. Up to logarithmic factors, rounding adds at most $B_T$ to the drift term, and an extra block contributes $C_d$. Both terms are absorbed by $C_d+\sqrt{C_dB_TT}$. Hence
\[
R(T)=\Otil\!\left(C_d+\sqrt{C_dB_TT}\right)
\]
for every $B_T\in[0,T]$. The argument allows the variation to be concentrated in a few rounds. \hfill$\square$

\subsection{Connection to stationary QLinUCB}\label{app:lin-qlinucb}
The QLinUCB algorithm of \citet{wan2023quantum} uses its current confidence set to choose an optimistic action $x_s$. It estimates $\langle x_s,\theta\rangle$ by quantum mean estimation to accuracy $\varepsilon_s=\|x_s\|_{V_{s-1}^{-1}}$ and gives the estimate weight $\varepsilon_s^{-2}$ in a regularized least-squares update. This adds the rank-one term $\varepsilon_s^{-2}x_sx_s^\top$ to the design matrix at stage $s$. The growth of its determinant limits the number of stages to $\Otil(d)$. For bounded rewards the stationary analysis gives $R_{\mathrm{stat}}^{\mathrm{lin}}(w,d,\A)=\Otil(d^2)$.

Substituting $C_d=d^2$ into Theorem~\ref{thm:lin} gives $\Otil(d^2+d\sqrt{B_TT})$ if QLinUCB satisfies the theorem's regret bound within each block. The analysis of \citet{wan2023quantum} holds the parameter $\theta$ fixed across stages. Proving the required regret bound when the oracle changes within a block remains open.

\subsection{Linear lower bound (Proposition~\ref{prop:lin-lb})}\label{app:lin-lb}
Take $\A=\{e_1,\dots,e_d\}$ and $\theta_t=(\mu_{1,t},\dots,\mu_{d,t})$. Then $\langle e_k,\theta_t\rangle=\mu_{k,t}$ and the oracle for action $e_k$ is the oracle for arm $k$. The variation budget $B_T=\sum_t\max_k|\mu_{k,t+1}-\mu_{k,t}|$ is exactly the MAB budget. The resulting linear bandit has the same dynamic regret, oracle access and variation budget as the $d$-armed instance in Theorem~\ref{thm:mab-lb}. Since $\snorm1=\sum_{k=1}^d\sigma_k=\Theta(d)$ when $\sigma_k=\Theta(1)$, the MAB lower bound $\Omega(\sqrt{\snorm1 B_T T})$ becomes $\Omega(\sqrt{d B_T T})$. \hfill$\square$

%% file: appendix/H-estimation-under-drift.tex
\section{Accuracy of Quantum Mean Estimation under Drift (Lemma~\ref{lem:drift})}\label{app:drift}
Fix arm $k$ and write $D:=\Vpath(\mathcal B)$. If $\sigma_k=0$, one measured query returns the current mean exactly. Since the arm's mean changes by at most $D$ over the block, this estimate satisfies $|\widehat\mu_k-\mu_{k,t}|\le D\le\varepsilon+D$ for every $t\in\mathcal B$ with certainty. Now suppose $\sigma_k>0$. To estimate the mean at resolution $\varepsilon\ge C_0D$ and confidence $\delta$, take the median of $M=\Theta(\log(1/\delta))$ consecutive runs of the variance-aware estimator. Each run uses $\ell_0=O(\max\{1,\sigma_k/\varepsilon\})$ queries and succeeds with constant probability for a fixed oracle (Lemma~\ref{lem:check}). In our setting the oracle $\mathcal O_{k,t}$ changes as $\mu_{k,t}$ varies. We compare each run with one that uses the oracle from the first round of the stage, $t_{\mathrm{ref}}$. Write $\mu_{\mathrm{ref}}=\mu_{k,t_{\mathrm{ref}}}$ and $\mathcal O_{k,\mathrm{ref}}=\mathcal O_{k,t_{\mathrm{ref}}}$. The total variation between $t_{\mathrm{ref}}$ and any other round in the stage is at most $D$.

First suppose $\varepsilon<4\sigma_k$, the variance-dominated regime. A base run applies the circuit $U=W_{\ell_0}\mathcal O^{(\pm)}_{t_{\ell_0}}\cdots W_1\mathcal O^{(\pm)}_{t_1}W_0$, which alternates oracle calls, including inverse or controlled calls, with input-independent unitaries $W_i$. Replacing each $\mathcal O_{k,t_s}$ by the reference oracle $\mathcal O_{k,\mathrm{ref}}$ gives $U_{\mathrm{ref}}$. We make these replacements one at a time. Because the $W_i$ and the oracle calls are unitary, the triangle inequality gives
\[
\|U-U_{\mathrm{ref}}\|_{\op}\;\le\;\sum_{s=1}^{\ell_0}\big\|\mathcal O_{k,t_s}-\mathcal O_{k,\mathrm{ref}}\big\|_{\op}
\;\le\;\ell_0\cdot\max_s\big\|\mathcal O_{k,t_s}-\mathcal O_{k,\mathrm{ref}}\big\|_{\op}
\;\le\;\ell_0\cdot\frac{L_{\mathcal O} D}{\sigma_k},
\]
where the last step sums the one-step bounds in Assumption~\ref{ass:oracle-smooth} from the reference round to $t_s$ and uses $\sum_u|\mu_{k,u+1}-\mu_{k,u}|\le D$. The operator-norm bound also holds for inverse and controlled calls. Since $\ell_0=O(\max\{1,\sigma_k/\varepsilon\})$ and $\varepsilon<4\sigma_k$, the bound is $O(L_{\mathcal O}D/\varepsilon)$. Thus the two output states differ by $O(D/\varepsilon)$ in trace distance and their measurement distributions differ by $O(D/\varepsilon)$ in total variation. The $M$ runs occupy different rounds, but every mean is within $D$ of the same reference $\mu_{\mathrm{ref}}$. The total variation over the entire block is $D$, so $\|U^{(m)}-U_{\mathrm{ref}}\|_{\op}=O(D/\varepsilon)$ uniformly in $m$, regardless of when the drift occurs.

In the query-floor regime $\varepsilon\ge4\sigma_k$, a single measured query gives a reward with variance at most $\sigma_k^2$. By Chebyshev's inequality, this reward lies within $\varepsilon/2$ of its current mean with probability at least $3/4$. That mean differs from $\mu_{\mathrm{ref}}$ by at most $D\le\varepsilon/2$ when $C_0\ge2$. Thus one measured query gives an estimate within $\varepsilon$ of $\mu_{\mathrm{ref}}$ with constant probability. This argument avoids dividing by $\sigma_k$.

We now bound the failure probability of the median. In the variance-dominated regime, a run with the reference oracle estimates the mean to within $\varepsilon$ of $\mu_{\mathrm{ref}}$ with probability $\ge\tfrac23$. The total-variation bound therefore gives each run with drifting oracles success probability $\ge\tfrac23-O(D/\varepsilon)$. Choose $C_0$ so that $O(D/\varepsilon)\le\tfrac1{12}$ whenever $\varepsilon\ge C_0D$. In the query-floor regime, the same success margin follows directly from Chebyshev's inequality. Choose an odd number $M$ of runs. Let $X_m$ indicate that run $m$ returns an estimate within $\varepsilon$ of $\mu_{\mathrm{ref}}$ and let $\mathcal F_{m-1}$ denote the history before run $m$. In either regime,
\[
\Pr(X_m=1\mid\mathcal F_{m-1})\ge\tfrac23-O(D/\varepsilon)\ge\tfrac{7}{12}>\tfrac12 ,
\]
because the means during run $m$ remain within $D$ of $\mu_{\mathrm{ref}}$ for every possible history. This bound does not require independence. The median lies within $\varepsilon$ of $\mu_{\mathrm{ref}}$ whenever $\sum_m X_m>M/2$, since fewer than $M/2$ outputs can then lie on either side of the interval. In the decomposition $\sum_m X_m=\sum_m\E[X_m\mid\mathcal F_{m-1}]+\sum_m(X_m-\E[X_m\mid\mathcal F_{m-1}])$, the first sum is $\ge\tfrac{7}{12}M$. The second is a martingale with increments in $[-1,1]$. Applying the Azuma--Hoeffding inequality gives
\[
\Pr\!\Big(\textstyle\sum_m X_m\le \tfrac{M}{2}\Big)\le \exp\!\big(-\tfrac12(\tfrac{7}{12}-\tfrac12)^2 M\big)=e^{-\Omega(M)}\le\delta
\]
for $M=\Theta(\log(1/\delta))$ with a sufficiently large absolute constant. Thus $|\widehat\mu_k-\mu_{\mathrm{ref}}|\le\varepsilon$ with probability $\ge1-\delta$. Since $|\mu_{\mathrm{ref}}-\mu_{k,t}|\le D$ for every $t\in\mathcal B$, we have $|\widehat\mu_k-\mu_{k,t}|\le\varepsilon+D$ throughout the block. The total query cost is $M\ell_0=O(\max\{1,\sigma_k/\varepsilon\}\log(1/\delta))$.

The condition $\varepsilon\ge C_0D$ ensures that each run succeeds with probability above one half by a fixed margin. At finer resolutions the change in the output distribution could be large enough to lose this guarantee. The proof of robustness in Appendix~\ref{app:robust} uses the lemma only at reliable levels, where $\varepsilon_r\ge C_0D$. By the time refinement reaches a finer level, all remaining arms are already nearly optimal, and further elimination can only shrink this set.

%% file: appendix/I-experiments.tex
\section{Extended Experimental Details}\label{app:experiments}
\renewcommand{\floatpagefraction}{0.8}

We use two kinds of simulations to answer the questions in Section~\ref{sec:exp}. To study regret over many rounds, we assign a cost to each estimate. To measure the accuracy of a single estimate, we simulate the quantum circuit itself. Appendix~\ref{app:exp-scaling} explains the budget and window sweeps in Figure~\ref{fig:scaling}(a)--(b), the arm sweep and the effect of stopping estimation early. Appendix~\ref{app:exp-window} examines how the choice of window affects regret. Appendix~\ref{app:exp-circuits} describes the circuits in Figure~\ref{fig:scaling}(c), and Appendix~\ref{app:exp-baselines} compares the tuned methods in Figure~\ref{fig:scaling}(d).

In Figure~\ref{fig:scaling}(a), (b) and (d) and in the arm sweep, the two restart algorithms use a model of the accuracy and cost of mean estimation. We call these algorithms the quantum and classical \emph{surrogates}. For arm $k$ and target error $\varepsilon$, the quantum surrogate spends $\lceil\max\{1,\sigma_k/\varepsilon\}\rceil$ rounds per estimate and the classical surrogate spends $\lceil\max\{1,(\sigma_k/\varepsilon)^2\}\rceil$. Both surrogates set the confidence multiplier to $1$. Each estimate fails independently with probability $\delta/(Kr_{\max})$, where $\delta=0.02$.

At each refinement level, the learner halves the target error and re-estimates every active arm. It starts a level only if it can finish all these estimates within the block. It then spends any remaining rounds on the arm with the highest estimated mean. We use the gaps at the start of the block to simulate elimination and compute the learning cost. We compute the cost of changes in the best arm from the full piecewise-linear path. As a check, we also place each query at its actual time and compute the exact regret of the same actions. This gives slopes of $0.579$, $0.332$, $0.611$ and $0.340$, close to the values of $0.583$, $0.334$, $0.631$ and $0.343$ in Table~\ref{tab:scaling}. The separate upper confidence bound (UCB) simulation in Appendix~\ref{app:exp-window} halves the target error but updates only the arm with the highest upper confidence bound. We use this simulation to check the window length. It does not simulate Algorithm~\ref{alg:elim} or the quantum circuit.

All experiments ran on CPUs. We ran the budget, arm and window sweeps on a laptop with a 12-core Apple M4 Pro processor and 24~GB of memory, using macOS~27.2.1, Python 3.12.15, NumPy 2.5.5, Numba 0.68.1, SciPy 1.18.1 and Matplotlib 3.11.2. With these versions, the original seeds reproduce all three sweeps bit for bit. Each laptop experiment took at most $42$ minutes with up to $11$ worker processes.

Two experiments ran on the CU Boulder Alpine cluster, each on a single 64-core node with Python~3.12.16 and the same versions of NumPy, Numba and SciPy. The gate-level simulation (Appendix~\ref{app:exp-gates}) used two 32-core AMD EPYC~7543 processors and took $42.5$ minutes ($44$ core-hours). The horizon sweep (Appendix~\ref{app:exp-horizon}) used one 64-core AMD EPYC~7713 processor and took $1$ hour $44$ minutes ($82$ core-hours).

For the budget, arm and window sweeps, we add offsets for each trial and parameter value to the base seed 20260728. All other experiments use NumPy's \texttt{SeedSequence} to derive seeds from a fixed root, indexed by experiment, grid point and path. The code package includes the environment generators, both estimation cost models, the baselines, the circuit simulators, the plotting scripts and the raw output of every run.

\subsection{Parameter-scaling study}\label{app:exp-scaling}

\begin{figure}[htbp]
\centering
\includegraphics{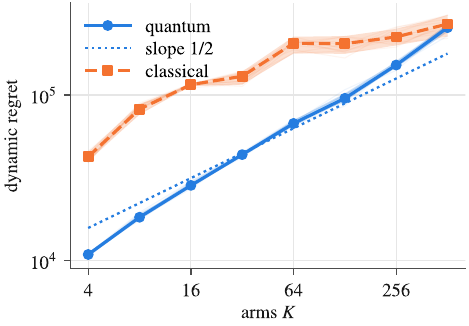}
\caption{Dynamic regret as the number of arms increases at $T=10^6$, $V_T=100$ and $\sigma_k=0.25$. The quantum learner uses $2w^\star$ and the classical learner uses its theoretical window. Lines show medians over $120$ trials, bands span the $10$th--$90$th percentiles and faint lines show individual runs. The dotted line has slope $\tfrac12$ and passes through the quantum medians.}
\label{fig:arm-sweep}
\end{figure}

At $T=10^6$ we vary the budget (Figure~\ref{fig:scaling}(a)), the number of arms (Figure~\ref{fig:arm-sweep}) and the window length (Figure~\ref{fig:scaling}(b)) in separate experiments. The budget sweep fixes $K=8$ and $\sigma_k=0.25$ and uses $V_T\in\{30,60,120,250,500,1000,2000,4000\}$. The arm sweep fixes $V_T=100$ and $\sigma_k=0.25$ and uses $K\in\{4,8,16,32,64,128,256,512\}$. For the window sweep we fix $K=8$ and $\sigma_k=0.25$ and test $w/w^\star\in\{1/8,1/4,1/2,1,2,4,8\}$ at each budget $V_T\in\{30,100,300,1000\}$.

In all three sweeps, two arms take turns as the best arm. The means of arms 0 and 1 follow triangular waves with opposite phases and extremes $\tfrac12\pm A$. All other arms have constant mean $\tfrac12-A/2$, so increasing the number of arms adds only static arms. These instances differ from the two-point family of Proposition~\ref{prop:family}. For each trial and parameter value we draw the amplitude $A$ independently in $[0.22,0.35]$. We choose the period so that the realized variation is within $1.2\%$ of the specified budget after rounding. We seed both the environment and the estimator.

Within each trial the learners see the same environment and differ only in estimation cost and window length. In the budget and arm sweeps, the quantum learner uses $w=2w^\star$. The window sweep places the minimum at $2w^\star$ or $4w^\star$. The classical learner uses the theoretical scale $w_{\mathrm{cl}}\asymp(\snorm{2}T/V_T)^{2/3}$ without tuning its constant. Appendix~\ref{app:exp-baselines} tunes both windows.

At each point we run $120$ trials and plot the median, the empirical $10$th--$90$th percentiles and selected individual runs. For the budget and arm sweeps, we fit a log--log slope to each trial across the full sweep. Table~\ref{tab:scaling} reports the median slope and the $2.5$th--$97.5$th percentiles.

\begin{table}[H]
\centering
\small
\begin{tabular}{lccc}
\toprule
Sweep & Empirical result & Trial interval & Theory (worst case) \\
\midrule
$V_T$, quantum & slope $0.583$ & $[0.567,0.594]$ & $1/2$ \\
$V_T$, classical & slope $0.334$ & $[0.296,0.367]$ & $1/3$ \\
$K$, quantum & slope $0.631$ & $[0.615,0.645]$ & $1/2$ \\
$K$, classical & slope $0.343$ & $[0.308,0.380]$ & $1/3$ \\
window $w$ & minimizer $2$--$4w^\star$ & four budgets & $\Theta(w^\star)$ \\
\midrule
$V_T$, quantum, $T=10^9$ & slope $0.507$ & $[0.507,0.509]$ & $1/2$ \\
$K$, quantum, $T=10^9$ & slope $0.556$ & $[0.553,0.558]$ & $1/2$ \\
\bottomrule
\end{tabular}
\caption{Results of the parameter sweeps at $T=10^6$. The last two rows repeat the quantum sweeps at $T=10^9$ with the failure probability proportional to $1/T$ ($40$ trials, Table~\ref{tab:refinement}). The intervals describe variation across trials. The fitted slopes describe these instances at finite horizons and need not equal the worst-case exponents.}
\label{tab:scaling}
\end{table}

The quantum learner has lower median regret across the budget and arm sweeps, though the medians are close at $K=512$. When the failure probability scales as $1/T$, the quantum slopes approach $\tfrac12$ as the horizon grows. At $T=10^9$ they are $0.507$ for the budget sweep and $0.556$ for the arm sweep (Table~\ref{tab:refinement}). Two effects explain the steeper slopes at $T=10^6$. As $V_T$ increases, drift accounts for a growing share of regret, from $8\%$ to $54\%$. As $K$ increases, the average number of refinement levels per block falls from $3.8$ to $2.0$. Holding $T/V_T$ fixed keeps every slope within $0.01$ of its value at $T=10^6$.

The classical slopes reflect the fact that the gaps in this family do not shrink with $T$. Classical regret grows as $(KV_T)^{2/3}T^{1/3}$, with fitted slopes of $0.64$ and $0.68$ at $T=10^9$. For the same reason, the ratio of classical to quantum regret does not grow with $T$. At $V_T=30$ it falls from $4.0$ to $1.7$ between $T=10^6$ and $10^9$. Appendix~\ref{app:exp-horizon} considers a different family in which the gaps shrink with $T$.

\begin{figure}[htbp]
\centering
\includegraphics{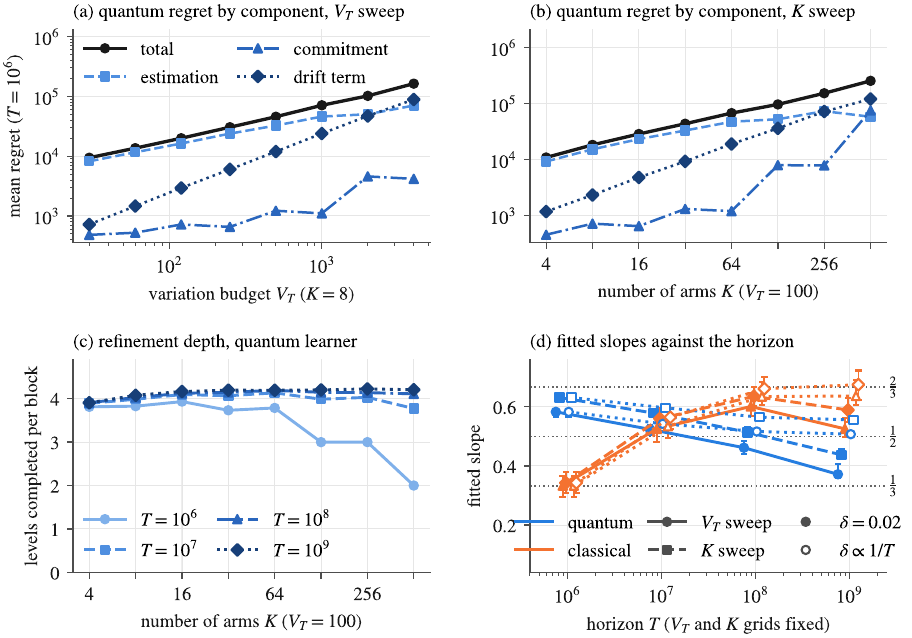}
\caption{Refinement in the budget and arm sweeps. (a), (b) Contributions of estimation, commitment and drift to mean quantum regret at $T=10^6$. (c) Levels completed per block as the number of arms increases, from $T=10^6$ to $10^9$. (d) Fitted slopes for both learners and sweeps as the horizon grows. Filled markers use $\delta=0.02$ and open markers use $\delta\propto1/T$. We show medians and trial intervals over $120$ trials, or $40$ at $T=10^9$ and for $\delta\propto1/T$. Dotted lines mark $\tfrac13$, $\tfrac12$ and $\tfrac23$.}
\label{fig:refinement}
\end{figure}

To separate the effects of drift and early stopping, we rerun both sweeps with the original seeds (Table~\ref{tab:refinement} and Figure~\ref{fig:refinement}). For each block we record how many levels the learner completes and why it stops. We split regret into three parts. Estimation regret accrues while the learner queries the active arms. Commitment regret accrues after it chooses an arm for the rest of the block. The drift term accounts for changes in the best arm.

The drift term has slopes of $0.99$ in $V_T$ and $0.97$ in $K$. Each change of leader in a block of length $w$ contributes about $(V_T/T)w^2$. With $w\propto\sqrt{\qmass T/V_T}$, the total is about $\qmass V_T/A$, linear in both $V_T$ and $K$. Its ratio to the worst-case bound $wV_T$ is of order $\sqrt{\qmass V_T/T}/A$. At $T=10^6$ this ratio rises from below $0.1$ to about $0.7$ across the budget sweep ($V_T$) and to about $0.9$ across the arm sweep ($K$). At fixed $V_T$ and $K$, the ratio falls as $T$ grows. At the largest budget, the share of regret due to drift falls from $54\%$ at $T=10^6$ to $23\%$, $9\%$ and $3\%$ at $T=10^7$, $10^8$ and $10^9$, respectively.

As $K$ increases, the number of levels per block falls from $3.8$ to $2.0$. The fraction of blocks in which the accuracy floor stops refinement rises from $5\%$ to $100\%$. At $K=512$ the learner commits to the wrong arm in $42\%$ of blocks. Commitment regret has slope $0.95$. The effect is smaller when we vary $V_T$. The number of levels falls from $4.0$ to $3.0$, and commitment accounts for only $3$--$5\%$ of regret. At $T\ge10^8$, about four levels fit in each block across both sweeps.

\begin{table}[htbp]
\centering
\small
\setlength{\tabcolsep}{5pt}
\begin{tabular}{l cccc}
\toprule
& \multicolumn{2}{c}{Budget sweep ($V_T$)} & \multicolumn{2}{c}{Arm sweep ($K$)} \\
\cmidrule(lr){2-3}\cmidrule(lr){4-5}
Run & quantum & classical & quantum & classical \\
\midrule
$T=10^6$ & $0.583$~$[0.567,0.594]$ & $0.334$~$[0.296,0.367]$ & $0.631$~$[0.615,0.645]$ & $0.343$~$[0.308,0.380]$ \\
ladder ratio $\sqrt2$ & $0.564$~$[0.556,0.575]$ & $0.307$~$[0.267,0.349]$ & $0.592$~$[0.583,0.600]$ & $0.311$~$[0.274,0.346]$ \\
estimation cost $\times3$ & $0.451$~$[0.444,0.458]$ & $0.208$~$[0.167,0.251]$ & $0.529$~$[0.516,0.541]$ & $0.246$~$[0.205,0.285]$ \\
\midrule
$T=10^7$, $V_T\times10$ & $0.578$~$[0.570,0.587]$ & $0.325$~$[0.285,0.361]$ & $0.634$~$[0.624,0.643]$ & $0.344$~$[0.308,0.379]$ \\
$T=10^8$, $V_T\times100$ & $0.581$~$[0.574,0.589]$ & $0.328$~$[0.292,0.362]$ & $0.629$~$[0.620,0.638]$ & $0.343$~$[0.307,0.379]$ \\
\midrule
$T=10^7$, $\delta=0.02$ & $0.524$~$[0.506,0.538]$ & $0.526$~$[0.483,0.562]$ & $0.579$~$[0.567,0.590]$ & $0.560$~$[0.519,0.597]$ \\
$T=10^8$, $\delta=0.02$ & $0.462$~$[0.439,0.483]$ & $0.601$~$[0.569,0.646]$ & $0.514$~$[0.499,0.532]$ & $0.635$~$[0.601,0.666]$ \\
$T=10^9$, $\delta=0.02$ & $0.372$~$[0.358,0.405]$ & $0.526$~$[0.497,0.562]$ & $0.438$~$[0.422,0.456]$ & $0.589$~$[0.549,0.630]$ \\
\midrule
$T=10^7$, $\delta\propto1/T$ & $0.542$~$[0.534,0.549]$ & $0.534$~$[0.494,0.567]$ & $0.597$~$[0.587,0.604]$ & $0.565$~$[0.525,0.596]$ \\
$T=10^8$, $\delta\propto1/T$ & $0.517$~$[0.510,0.520]$ & $0.635$~$[0.605,0.685]$ & $0.565$~$[0.560,0.570]$ & $0.661$~$[0.629,0.702]$ \\
$T=10^9$, $\delta\propto1/T$ & $0.507$~$[0.507,0.509]$ & $0.637$~$[0.606,0.689]$ & $0.556$~$[0.553,0.558]$ & $0.675$~$[0.624,0.723]$ \\
\bottomrule
\end{tabular}
\caption{Fitted slopes for the budget and arm sweeps under two ablations and at longer horizons. We use the original seeds and report the median and $2.5$th--$97.5$th percentiles of the per-trial log--log slopes. We use $120$ trials except at $T=10^9$ with $\delta=0.02$ and throughout the last group of rows, where we use $40$. The second group scales $V_T$ with $T$ so that $T/V_T$ and the windows match those at $T=10^6$. The last two groups fix $\delta=0.02$ or set $\delta=0.02\cdot10^6/T$.}
\label{tab:refinement}
\end{table}

At long horizons, the choice of failure probability matters. With $\delta=0.02$ per block, as in Figure~\ref{fig:scaling}, the probability of an inaccurate estimate does not decrease with $T$. Commitment regret then grows in proportion to $T$ and varies little with $V_T$ or $K$. As a result, the quantum slopes fall below $\tfrac12$, reaching $0.372$ and $0.438$ at $T=10^9$. Setting $\delta$ to $0.02\cdot10^6/T$ follows the theorem's choice $\delta=1/(2T)$ up to a constant factor. The slopes then approach $\tfrac12$. The slope in $K$ remains slightly higher because estimation regret has slope $0.55$. At $T=10^9$, increasing the number of arms raises the average number of levels from $3.9$ to $4.2$.

Why do the classical slopes approach $\tfrac23$? At $T\ge10^8$, estimation accounts for $98$--$99\%$ of classical regret. The learner completes about four levels per arm, so each restart costs roughly the same number of rounds per arm. Regret is therefore proportional to $KT/w_{\mathrm{cl}}\propto(KV_T)^{2/3}T^{1/3}$. At $T=10^6$, fewer levels fit in each block as we increase the budget (from $3.6$ to $2.0$ levels across $V_T$) or add arms (from $3.5$ to $1.0$ across $K$). Near the end of each sweep, the lower cost per restart offsets the increase in the number of restarts. This brings the measured slope close to $\tfrac13$. Its agreement with the minimax exponent at $T=10^6$ is a finite-horizon effect on this family.

We test this explanation by changing the refinement rule and the cost of estimation separately. With a finer grid of target errors (ratio $\sqrt2$), the share of regret due to commitment at $K=512$ falls from $30\%$ to $5\%$. The quantum slopes fall to $0.564$ and $0.592$. However, regret also rises by $15$--$52\%$ at every point, and the classical slopes fall by about $0.03$. This experiment alone cannot isolate the effect of early stopping.

Tripling the cost of estimation flattens all the slopes. Near the end of each sweep the learner completes only one level and commits to the wrong arm in $56$--$79\%$ of blocks. Regret then approaches that of uniform random play, leaving little room for further increases. These experiments illustrate how the fitted slopes depend on the cost constants and on the range of parameters tested.

\subsection{Coherence-window sweep}\label{app:exp-window}

A learner faces a similar trade-off when choosing how often to restart and how long to spend on one estimate. A short window $w$ forces frequent relearning, while a short estimation run limits precision. A longer window or run gives the mean more time to drift.

\begin{figure}[htbp]
\centering
\includegraphics{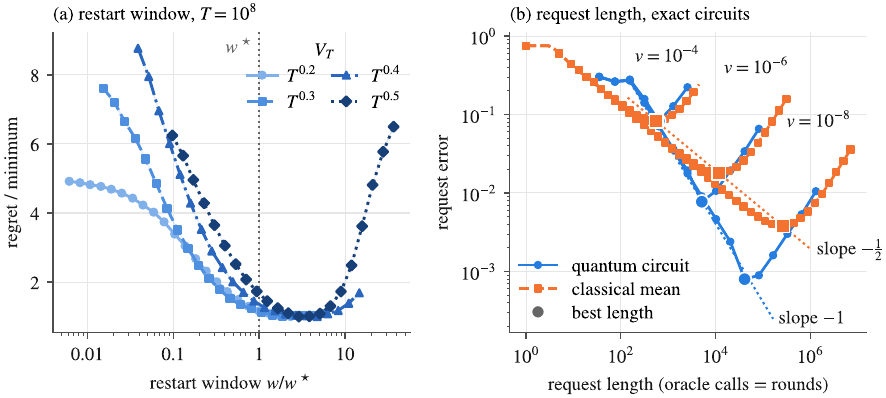}
\caption{The effect of window length on regret and of query count on estimation error. (a) Regret of the exploratory UCB surrogate as a function of the restart window in units of $w^\star=\sqrt{\qmass T/V_T}$, for $V_T=T^\beta$ ($K=4$, $\sigma=\tfrac12$, $T=10^8$). We plot the median of $4$ runs relative to its minimum, with $10$th--$90$th percentile bands. (b) Worst-case error over starting means as a function of the number of calls at drift rates $v=10^{-4}$, $10^{-6}$ and $10^{-8}$ per call. We compare exact amplitude-estimation circuits using the best vote count with sample means. Large markers indicate the best lengths. Dotted lines through the optima have slopes $-1$ and $-\tfrac12$.}
\label{fig:window-time}
\end{figure}

Figure~\ref{fig:window-time}(a) varies the restart window of the exploratory UCB surrogate for four budgets $V_T=T^\beta$. We divide each regret curve by its minimum and express window lengths in units of $w^\star=\sqrt{\qmass T/V_T}$. Panel~(b) varies the number of calls used for a single estimate at a fixed drift rate (Appendix~\ref{app:exp-request}). The best windows span $1.9$--$4.7\,w^\star$. For $\beta=0.2$ the best window, $2.3\,w^\star$, is also the longest tested, so a longer window might do better. The optimal number of calls scales as $v^{-0.52}$ for circuits and $v^{-0.67}$ for sampling. At these optima, error still follows the stationary relations $\varepsilon\propto L^{-1}$ and $\varepsilon\propto n^{-1/2}$. Drift limits how long extra queries continue to improve accuracy.

\subsection{Amplitude-estimation circuits}\label{app:exp-circuits}

We call the computation that produces a single estimate a \emph{request}. The first experiment compares a quantum estimate with a sample mean under drift (Figure~\ref{fig:scaling}(c)). The second computes the output distribution of amplitude estimation as the oracle changes. The third compiles the circuits to gates and adds depolarizing noise.

All three experiments use canonical amplitude estimation and two-point rewards $\tfrac12\pm\sigma$ with $\sigma=\tfrac12$. A single run, which we call a \emph{vote}, uses a grid of size $M$ and makes $2M-1$ oracle calls, one per round, followed by an inverse quantum Fourier transform. Each request returns the median of $R$ votes run in succession. We compute the quantum output distributions exactly.

\subsubsection{Accuracy of one request under drift}\label{app:exp-request}

More queries can improve precision, but the mean can change further during a longer request. To measure this trade-off in Figure~\ref{fig:scaling}(c), we increase the mean by $v$ per call, so $\mu_t=\mu_0+vt$. We test $25$ drift rates from $10^{-9}$ to $10^{-3}$ in steps of a quarter decade and $26$ starting means $\mu_0\in\{0.25,0.26,\dots,0.50\}$ in the lower half of the range in Proposition~\ref{prop:family}.

For each starting mean, we compute the $99\%$ quantile of $\max_t|\hat\mu-\mu_t|$ over the rounds of the request. This is the error criterion in Lemma~\ref{lem:drift}. Even an estimate halfway between the first and last means has error $v(L-1)/2$ over $L$ calls. No single estimate can do better. We evaluate each design at its worst starting mean, then select the best quantum and classical designs separately for each drift rate.

The quantum circuits use the qubit ($R_y$) completion with $M=2^m$ for $m=2,\dots,18$ and $R\in\{1,3,\dots,21\}$. A request uses $L=R(2M-1)$ calls. Because the Grover iterates commute, the distribution of a vote has a closed form in terms of sums of the rotation angles, even under drift. For classical sampling, we average $n$ draws and use eight logarithmically spaced values of $n$ per doubling. We compute the distribution exactly up to $n=4096$. For larger samples, we use an Edgeworth expansion with the exact cumulants for the linear drift path.

Table~\ref{tab:request} reports the best design at each power of ten in $v$. Across all $25$ rates, the minimum error scales as $v^{0.498}$ for circuits and $v^{0.333}$ for sampling. The corresponding numbers of calls scale as $v^{-0.515}$ and $v^{-0.666}$. These exponents are close to the predictions of $\tfrac12$, $\tfrac13$, $-\tfrac12$ and $-\tfrac23$, respectively. Setting $v=V_T/T$ gives the two error exponents from the regret rates $\sqrt{V_TT}$ and $V_T^{1/3}T^{2/3}$ after division by the horizon. The quantum query count has the same predicted exponent as $w^\star$.

The two methods are equally accurate at $v=1.0\cdot10^{-4}$ per call. Below that point the ratio of classical to quantum error grows as $v^{-1/6}$. It reaches $4.8$ at $10^{-8}$, where sampling also requires $6.4$ times as many calls. Above the crossover, sampling is more accurate. At $10^{-3}$ the quantum error is $1.36$ times the classical error.

The constants omitted from the cost model in Figure~\ref{fig:scaling} explain why the curves cross. For error $\varepsilon$, the best quantum design uses $57$--$126$ calls per unit of $\sigma/\varepsilon$. The best classical design uses $12$--$17$ calls per unit of $(\sigma/\varepsilon)^2$. The classical factor is close to $(1.5\times2.58)^2\approx15$, which accounts for both drift and the two-sided $99\%$ normal interval. For canonical amplitude estimation, one vote uses $2M-1$ calls and resolves the mean to about one grid step, at most $2\pi\sigma/M$. Five votes give the best result at every rate for $99\%$ confidence.

In the budget and arm sweeps, $v=V_T/T$ ranges from $3\cdot10^{-5}$ to $4\cdot10^{-3}$, spanning the crossover. At $T=10^9$ the experiments in Table~\ref{tab:refinement} and Figure~\ref{fig:scaling}(d) use $v$ between $3\cdot10^{-8}$ and $4\cdot10^{-6}$. In this range, sampling incurs $1.8$--$3.7$ times the error of the circuits for a single estimate.

\begin{table}[htbp]
\centering
\small
\begin{tabular}{l ccr cr c}
\toprule
& \multicolumn{3}{c}{Amplitude estimation} & \multicolumn{2}{c}{Sample mean} & \\
\cmidrule(lr){2-4}\cmidrule(lr){5-6}
$v$ & error & $M$ & length & error & length & ratio \\
\midrule
$10^{-9}$ & $2.47\cdot10^{-4}$ & $2^{14}$ & $163{,}835$ & $1.78\cdot10^{-3}$ & $1{,}143{,}480$ & $7.19$ \\
$10^{-8}$ & $7.97\cdot10^{-4}$ & $2^{12}$ & $40{,}955$ & $3.83\cdot10^{-3}$ & $262{,}144$ & $4.80$ \\
$10^{-7}$ & $2.60\cdot10^{-3}$ & $2^{11}$ & $20{,}475$ & $8.24\cdot10^{-3}$ & $55{,}109$ & $3.17$ \\
$10^{-6}$ & $7.73\cdot10^{-3}$ & $2^{9}$ & $5{,}115$ & $1.78\cdot10^{-2}$ & $11{,}585$ & $2.30$ \\
$10^{-5}$ & $2.55\cdot10^{-2}$ & $2^{7}$ & $1{,}275$ & $3.83\cdot10^{-2}$ & $2{,}656$ & $1.50$ \\
$10^{-4}$ & $8.25\cdot10^{-2}$ & $2^{6}$ & $635$ & $8.25\cdot10^{-2}$ & $558$ & $1.00$ \\
$10^{-3}$ & $2.40\cdot10^{-1}$ & $2^{4}$ & $155$ & $1.77\cdot10^{-1}$ & $99$ & $0.74$ \\
\bottomrule
\end{tabular}
\caption{Best designs at powers of ten in the drift rate $v$ per call for two-point rewards with $\sigma=\tfrac12$. Error is the $99\%$ quantile of $\max_t|\hat\mu-\mu_t|$ in the worst case over $26$ starting means. Length counts oracle calls, one per round. Five votes are optimal at every tested rate. The last column divides classical error by quantum error.}
\label{tab:request}
\end{table}

\subsubsection{Amplitude estimation under a drifting oracle}\label{app:exp-drift-qae}

To test Lemma~\ref{lem:drift}, we compute the exact probability that the error exceeds its bound during a request. For a target failure probability $\alpha=0.01$ and $R=15$ votes, the reference planner selects grid sizes $M=64$, $128$ and $256$ for target errors $\varepsilon=1/8$, $1/16$ and $1/32$, respectively.

The mean moves from $c-D/2$ to $c+D/2$ over the request, with total variation $D$. We vary $D/\varepsilon$ from $0$ to $4$ and test six paths. These are a linear ramp, a $16$-step staircase and a single jump after $1/8$, $3/8$, $5/8$ or $7/8$ of the request. We use $17$ centers $c\in[0.3,0.7]$ and compare the canonical (Givens) completion of Proposition~\ref{prop:family} with the qubit ($R_y$) completion.

We evolve the phase and reward registers using the oracle for each round. A Poisson--binomial recursion gives the distribution of the median of $R$ votes. We report worst cases over paths and centers. Testing only the center $\tfrac12$ would place the phase exactly on the grid and understate the failure probability at small drift rates.

\begin{figure}[htbp]
\centering
\includegraphics{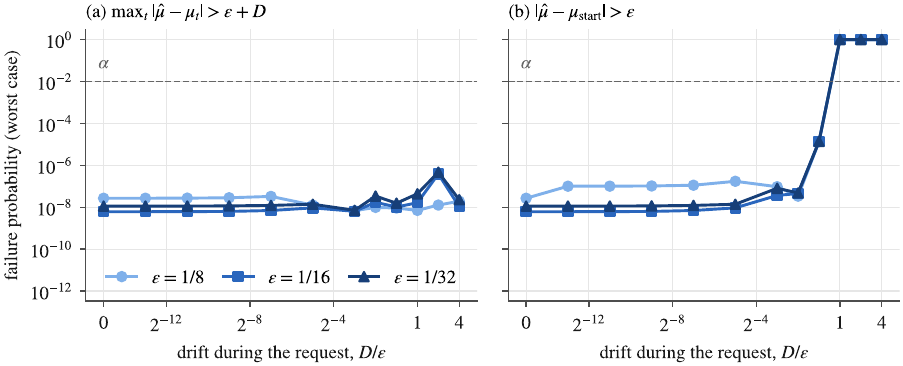}
\caption{Failure probabilities from Table~\ref{tab:drift-qae} as a function of $D/\varepsilon$ for $\varepsilon=1/8$, $1/16$ and $1/32$. Panel (a) uses the error bound in Lemma~\ref{lem:drift}. Panel (b) measures error relative to the starting mean. The dashed line marks $\alpha$.}
\label{fig:drift-qae}
\end{figure}

Lemma~\ref{lem:drift} requires $|\hat\mu-\mu_t|\le\varepsilon+D$ at every round $t$ of the request. The probability of violating this bound is at most $5\cdot10^{-7}$ for all tested $D$ up to $4\varepsilon$ (Table~\ref{tab:drift-qae} and Figure~\ref{fig:drift-qae}). This range extends beyond the lemma's sufficient condition $\varepsilon\ge C_0D$. In these tests, a single vote fails with probability $6$--$10\%$. The much smaller probabilities in the table are for the median of $15$ votes.

What if we require the estimate to be accurate relative to the starting mean? For $D\le\varepsilon/2$, the probability that the median differs from that mean by more than $\varepsilon$ is at most $1.4\cdot10^{-5}$. At $D=\varepsilon$ this probability reaches one on the worst path. The results for $D\le\varepsilon/2$ are consistent with $C_0=2$ on the tested grid. They also illustrate why Lemma~\ref{lem:drift} allows the extra error $D$. Even if we compare with the average mean over the request, the probability of exceeding error $\varepsilon$ reaches $1.4\cdot10^{-2}$ at $D=2\varepsilon$ and one at $D=4\varepsilon$.

The worst-case results for the two completions agree to three significant digits. We also compare the output distribution with the one obtained by holding the oracle fixed at the average mean. Their total variation distance reaches $0.27$--$0.34$ at $D=\varepsilon/4$ and about $0.95$ at $D=\varepsilon/2$. The output distribution shifts with the mean but remains concentrated. This explains why the error bound in Lemma~\ref{lem:drift} still holds with high probability even when the hybrid argument gives a conservative estimate.

At large drift rates, paths near the ends of the range of centers can leave the band $|\mu-\tfrac12|\le\sigma/2$ in Proposition~\ref{prop:family}. Restricting the comparison to paths inside this band changes only two entries at $D=4\varepsilon$. The largest probability of violating the bound in Lemma~\ref{lem:drift} remains $4.7\cdot10^{-7}$.

\begin{table}[htbp]
\centering
\small
\begin{tabular}{ll cccccc}
\toprule
$\varepsilon$ ($M$) & Event & $D=0$ & $D/\varepsilon\le\tfrac14$ & $D/\varepsilon=\tfrac12$ & $1$ & $2$ & $4$ \\
\midrule
$1/8$ ($64$) & Lemma~\ref{lem:drift} & $2.7\cdot10^{-8}$ & $\le3.3\cdot10^{-8}$ & $9.1\cdot10^{-9}$ & $7.1\cdot10^{-9}$ & $1.3\cdot10^{-8}$ & $2.1\cdot10^{-8}$ \\
 & start mean & $2.7\cdot10^{-8}$ & $\le1.7\cdot10^{-7}$ & $1.3\cdot10^{-5}$ & $1$ & $1$ & $1$ \\
\addlinespace
$1/16$ ($128$) & Lemma~\ref{lem:drift} & $6.1\cdot10^{-9}$ & $\le1.7\cdot10^{-8}$ & $1.0\cdot10^{-8}$ & $1.6\cdot10^{-8}$ & $3.9\cdot10^{-7}$ & $1.1\cdot10^{-8}$ \\
 & start mean & $6.1\cdot10^{-9}$ & $\le4.5\cdot10^{-8}$ & $1.4\cdot10^{-5}$ & $1$ & $1$ & $1$ \\
\addlinespace
$1/32$ ($256$) & Lemma~\ref{lem:drift} & $1.1\cdot10^{-8}$ & $\le3.4\cdot10^{-8}$ & $1.5\cdot10^{-8}$ & $4.4\cdot10^{-8}$ & $4.7\cdot10^{-7}$ & $2.3\cdot10^{-8}$ \\
 & start mean & $1.1\cdot10^{-8}$ & $\le8.0\cdot10^{-8}$ & $1.4\cdot10^{-5}$ & $1$ & $1$ & $1$ \\
\bottomrule
\end{tabular}
\caption{Exact failure probabilities for one request ($R=15$ votes, target $\alpha=0.01$) with total drift $D$. We report the worst case over six path shapes, $17$ centers and two completions. The Lemma~\ref{lem:drift} rows count a failure if $|\hat\mu-\mu_t|>\varepsilon+D$ in any round $t$. The start mean rows count a failure if $|\hat\mu-\mu_{\mathrm{start}}|>\varepsilon$.}
\label{tab:drift-qae}
\end{table}

\subsubsection{Gate-level simulation}\label{app:exp-gates}

We next simulate the individual gates in each circuit. This lets us check the exact calculations above and examine the effect of noise. We compile each vote using the gate set $\{R_Z,\sqrt X,X,\mathrm{CX}\}$. Each oracle call uses the mean for its own round. With the qubit completion, the Grover iterate between calls $t$ and $t+1$ is $\mathcal O_{t+1}Z\mathcal O_t^\dagger Z$. The gate count per vote grows linearly in $M$, with about $17$ gates in total and $3$ CX gates per oracle call (Table~\ref{tab:gate-resources}).

We test two noise models separately. In the first, we apply a two-qubit depolarizing channel at rate $p_2$ after each CX gate and a one-qubit channel at rate $p_1=p_2/10$ after each single-qubit gate. In the second, we apply a one-qubit depolarizing channel at rate $p$ to the reward qubit after each oracle call. Both models assume ideal measurements.

We compute the exact output distribution of each vote from the state vector for noiseless circuits and from the density matrix for noisy circuits. The votes run in succession and are measured independently, so their individual distributions determine the distribution of the median of $R=15$ votes. We use the designs from Appendix~\ref{app:exp-drift-qae} and add $M=32$ for $\varepsilon=1/4$. The mean either changes linearly throughout the request or jumps once, after $3/8$ or $5/8$ of the rounds. The centers are $c\in\{0.30,0.35,0.40,0.45,0.55,0.60,0.65,0.70\}$.

Without noise, the gate-level distribution agrees with the exact distribution in Appendix~\ref{app:exp-drift-qae} to within $10^{-11}$. We also checked the gate list, depth and CX count against an independent circuit implementation. The noisy output distributions agree with those of an independent simulator to within $10^{-10}$.

Table~\ref{tab:gate-noise} varies drift and per-gate noise together. For the median of $15$ votes, the failure probability stays below the target $\alpha=0.01$ in every case. It is at most $10^{-8}$ without noise and at most $2.4\cdot10^{-3}$ for $p_2$ up to $10^{-3}$. A single vote can fail with probability as high as $0.35$. To evaluate the median, we use the full distribution of each vote.

For $\varepsilon=1/16$ and $1/32$, drift up to $4\varepsilon$ increases the failure probability by at most a factor of $2.4$ relative to a stationary oracle. At $D=4\varepsilon$ the failure probability actually falls because the error tolerance in Lemma~\ref{lem:drift} increases with the range of the means. At $\varepsilon=1/8$ the stationary failure probability is unusually small ($3.4\cdot10^{-12}$ without noise). The relative increase under drift can then be large, but the probability remains at most $8.4\cdot10^{-6}$.

\begin{figure}[htbp]
\centering
\includegraphics{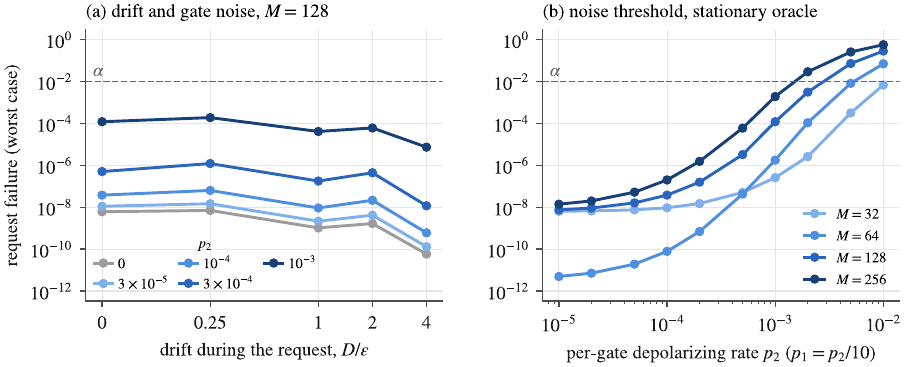}
\caption{Worst-case probability of violating the bound in Lemma~\ref{lem:drift} over paths and centers in the gate-level simulation ($R=15$ votes, target $\alpha=0.01$). (a) Failure probability as a function of $D/\varepsilon$ at $M=128$ for several two-qubit depolarizing rates $p_2$ ($p_1=p_2/10$). (b) Failure probability as a function of $p_2$ for a stationary oracle with $M=32,\dots,256$. The dashed line marks $\alpha$.}
\label{fig:gates}
\end{figure}

With a stationary oracle, the tolerable noise level falls roughly as $1/M$ (Table~\ref{tab:gate-threshold} and Figure~\ref{fig:gates}). The largest tested per-gate rate that meets the target $\alpha$ at every center is $10^{-2}$ at $M=32$, $2\cdot10^{-3}$ at $M=128$ and $10^{-3}$ at $M=256$. Each of these rates corresponds to about two expected CX errors per vote. More precise estimates therefore require proportionally lower gate error rates.

\begin{table}[htbp]
\centering
\small
\begin{tabular}{rrrrrr}
\toprule
$M$ & Qubits & Oracle calls & Gates & CX & Depth \\
\midrule
$8$ & $4$ & $15$ & $277$ & $51$ & $262$ \\
$16$ & $5$ & $31$ & $573$ & $108$ & $542$ \\
$32$ & $6$ & $63$ & $1{,}143$ & $212$ & $1{,}094$ \\
$64$ & $7$ & $127$ & $2{,}265$ & $417$ & $2{,}190$ \\
$128$ & $8$ & $255$ & $4{,}477$ & $813$ & $4{,}374$ \\
$256$ & $9$ & $511$ & $8{,}873$ & $1{,}598$ & $8{,}734$ \\
$512$ & $10$ & $1{,}023$ & $17{,}623$ & $3{,}150$ & $17{,}446$ \\
$1024$ & $11$ & $2{,}047$ & $35{,}085$ & $6{,}243$ & $34{,}862$ \\
$2048$ & $12$ & $4{,}095$ & $69{,}957$ & $12{,}407$ & $69{,}686$ \\
$4096$ & $13$ & $8{,}191$ & $139{,}653$ & $24{,}720$ & $139{,}326$ \\
\bottomrule
\end{tabular}
\caption{Gate counts and depth for one vote with grid size $M$ after compilation into the gate set $\{R_Z,\sqrt X,X,\mathrm{CX}\}$.}
\label{tab:gate-resources}
\end{table}

\begin{table}[htbp]
\centering
\small
\begin{tabular}{l ccccc}
\toprule
$\varepsilon$ ($M$) & $p_2=0$ & $3\cdot10^{-5}$ & $10^{-4}$ & $3\cdot10^{-4}$ & $10^{-3}$ \\
\midrule
$1/8$ ($64$) & $5.5\cdot10^{-9}$ & $7.6\cdot10^{-9}$ & $1.5\cdot10^{-8}$ & $9.7\cdot10^{-8}$ & $8.4\cdot10^{-6}$ \\
$1/16$ ($128$) & $7.0\cdot10^{-9}$ & $1.5\cdot10^{-8}$ & $6.3\cdot10^{-8}$ & $1.2\cdot10^{-6}$ & $1.9\cdot10^{-4}$ \\
$1/32$ ($256$) & $9.6\cdot10^{-9}$ & $2.9\cdot10^{-8}$ & $2.8\cdot10^{-7}$ & $1.3\cdot10^{-5}$ & $2.4\cdot10^{-3}$ \\
\bottomrule
\end{tabular}
\caption{Probability that a single request ($R=15$ votes, target $\alpha=0.01$) violates the bound in Lemma~\ref{lem:drift} under drift and per-gate depolarizing noise at rates $p_2$ and $p_1=p_2/10$. Each entry is the maximum over paths, centers and $D/\varepsilon\in\{0,\tfrac14,1,2,4\}$.}
\label{tab:gate-noise}
\end{table}

\begin{table}[htbp]
\centering
\small
\begin{tabular}{r rcc rcc}
\toprule
& \multicolumn{3}{c}{Per-gate noise} & \multicolumn{3}{c}{Per-oracle noise} \\
\cmidrule(lr){2-4}\cmidrule(lr){5-7}
$M$ & CX per vote & $p_2$ & $p_2\times{}$CX & calls per vote & $p$ & $p\times{}$calls \\
\midrule
$32$ & $212$ & $10^{-2}$ & $2.1$ & $63$ & $10^{-1}$ & $6.3$ \\
$64$ & $417$ & $5\cdot10^{-3}$ & $2.1$ & $127$ & $3\cdot10^{-2}$ & $3.8$ \\
$128$ & $813$ & $2\cdot10^{-3}$ & $1.6$ & $255$ & $10^{-2}$ & $2.6$ \\
$256$ & $1{,}598$ & $10^{-3}$ & $1.6$ & $511$ & $3\cdot10^{-3}$ & $1.5$ \\
\bottomrule
\end{tabular}
\caption{Noise tolerance for stationary requests. We report the largest tested rate at which the failure probability is at most $\alpha=0.01$ at every center, along with the expected number of errors per vote at that rate. Successive test rates differ by factors of $2$ to $3.3$. When the largest rate tested still meets the target, it gives only a lower bound on the threshold.}
\label{tab:gate-threshold}
\end{table}

\subsection{Tuned baselines and the horizon}\label{app:exp-baselines}

We tune one parameter for each method and call it the window. For the two surrogates in Figure~\ref{fig:scaling} and for successive elimination with sampled rewards (SE-restart), the window is the restart period. For SW-UCB it is the sliding window length, and for D-UCB it is the effective memory $1/(1-\gamma)$ \citep{garivier2011switching}. For Rexp3 it is the batch length \citep{besbes2014nonstationary}.

We test windows equal to $2^j$ times a reference length, with $j=-3,\dots,10$, and include the full horizon $w=T$. The reference length is $w^\star=\sqrt{\qmass T/V_T}$ for the quantum surrogate, $(\snorm2T/(2V_T))^{2/3}$ for the classical surrogate and SE-restart, and $(K\log K)^{1/3}(T/V_T)^{2/3}$ for the other three methods. We select the window with the lowest mean regret on $20$ development paths, breaking ties in favor of the smaller window. We record all choices before drawing any test paths.

All methods use the same fresh set of test paths. For methods that sample rewards, we generate $Y=\mu_{k,t}\pm\sigma_k$ using a hash of the seed, $k$ and $t$ to choose the sign. This ensures that methods pulling the same arm in the same round see the same draw. Rexp3 receives $(Y+\sigma_{\max})/(1+2\sigma_{\max})\in[0,1]$. The UCB confidence bounds use $B=2\sigma_{\max}$ and $\xi=0.6$. SE-restart draws up to $\lceil L\max\{1,(\sigma_k/\varepsilon_r)^2\}\rceil$ samples per arm per level, with $L=2\log(2/0.05)$. It skips a level if there are too few rounds left in the block.

For each sequence of actions, we compute regret exactly against the best arm in each round. We report ratios of mean regret with $95\%$ paired bootstrap intervals. To measure sensitivity to the cost model, we also multiply the quantum surrogate's idealized cost $\lceil\max\{1,\sigma_k/\varepsilon\}\rceil$ by $c=2,4,8,\dots$. The break-even cost $c^\star$ is the multiplier at which the quantum surrogate and the best tuned classical method have equal mean regret. We estimate this point by interpolating in $\log c$ and $\log$ regret.

\subsubsection{The budget and arm sweeps}\label{app:exp-leader-swap}

\begin{figure}[!htbp]
\centering
\includegraphics[width=\textwidth]{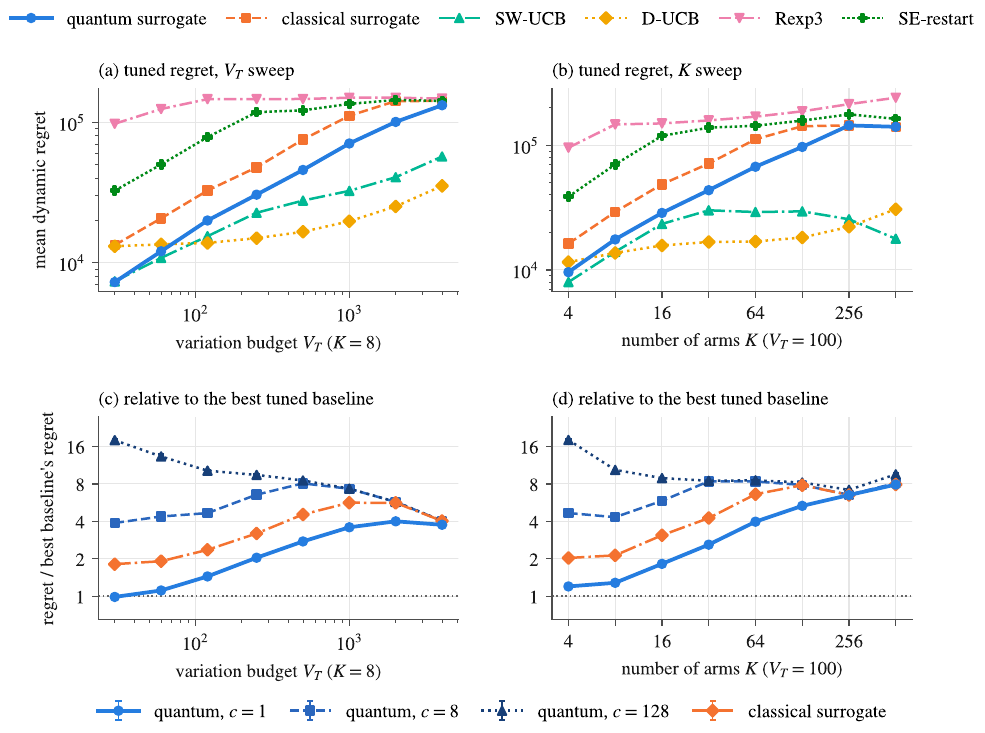}
\caption{Tuned methods in the budget and arm sweeps ($T=10^6$). Panels (a) and (b) show mean dynamic regret over $120$ test paths. Panels (c) and (d) show mean regret relative to the best tuned baseline using sampled rewards, with $95\%$ paired bootstrap intervals. We show the classical surrogate and the quantum surrogate at $c=1$, $8$ and $128$ times the idealized cost.}
\label{fig:baselines}
\end{figure}

Table~\ref{tab:leader-swap} and Figure~\ref{fig:baselines} compare the tuned methods at $T=10^6$ on $120$ test paths per point. First consider the two surrogates in Figure~\ref{fig:scaling}, which use the same elimination rule. Even after we tune both windows, the classical surrogate incurs $1.4$--$1.8$ times the quantum surrogate's regret from $V_T=30$ to $2000$ and $1.5$--$1.7$ times its regret from $K=4$ to $128$. The ratio falls to $1.07$ at $V_T=4000$ and to $1.00$ at $K\ge256$. At the largest arm counts, both learners restart at most once and incur nearly the regret of the best fixed arm. SE-restart uses sampled rewards and chooses its sample counts using Hoeffding's inequality. Its regret is $1.1$--$4.5$ times that of the quantum surrogate.

The UCB methods perform better on these instances. The better of SW-UCB and D-UCB nearly ties the quantum surrogate at $V_T=30$ and has lower regret everywhere else. Across the remaining budgets $V_T$, the quantum surrogate incurs $1.1$--$4.0$ times the regret of the better UCB method. Across arm counts $K$, the ratio ranges from $1.2$ to $7.9$. At large $V_T$ or $K$, some methods select a window covering the full horizon.

Only two arms change, and they have equal long-run means. Even a UCB policy that retains its full history switches between them near each crossing. Once it identifies the $K-2$ static arms, it samples them rarely. A learner that restarts must explore them again in every block. The resulting break-even cost is $c^\star<1$ at $15$ of the $16$ points and $c^\star=1.0$ at $V_T=30$.

\begin{table}[!htbp]
\centering
\small
\setlength{\tabcolsep}{4.5pt}
\begin{tabular}{l r cc l cc c}
\toprule
& & \multicolumn{2}{c}{Restart learner $\div$ quantum} & \multicolumn{3}{c}{Quantum $\div$ best baseline} & \\
\cmidrule(lr){3-4}\cmidrule(lr){5-7}
Point & Quantum regret & classical & SE-restart & baseline & ratio & $95\%$ interval & $c^\star$ \\
\midrule
$V_T=30$ & $7{,}256$ & $1.83$ & $4.48$ & SW-UCB & $0.99$ & $[0.97,1.01]$ & $1.0$ \\
$V_T=60$ & $12{,}028$ & $1.72$ & $4.16$ & SW-UCB & $1.11$ & $[1.10,1.13]$ & $<1$ \\
$V_T=120$ & $19{,}942$ & $1.64$ & $3.93$ & D-UCB & $1.45$ & $[1.42,1.48]$ & $<1$ \\
$V_T=250$ & $30{,}490$ & $1.57$ & $3.88$ & D-UCB & $2.04$ & $[2.00,2.09]$ & $<1$ \\
$V_T=500$ & $45{,}749$ & $1.65$ & $2.66$ & D-UCB & $2.76$ & $[2.72,2.80]$ & $<1$ \\
$V_T=1000$ & $70{,}653$ & $1.58$ & $1.92$ & D-UCB & $3.59$ & $[3.55,3.62]$ & $<1$ \\
$V_T=2000$ & $100{,}711$ & $1.41$ & $1.43$ & D-UCB & $4.01$ & $[4.00,4.02]$ & $<1$ \\
$V_T=4000$ & $132{,}378$ & $1.07$ & $1.07$ & D-UCB & $3.76$ & $[3.69,3.82]$ & $<1$ \\
\midrule
$K=4$ & $9{,}588$ & $1.69$ & $4.03$ & SW-UCB & $1.20$ & $[1.18,1.22]$ & $<1$ \\
$K=8$ & $17{,}565$ & $1.66$ & $4.00$ & D-UCB & $1.28$ & $[1.24,1.33]$ & $<1$ \\
$K=16$ & $28{,}641$ & $1.70$ & $4.16$ & D-UCB & $1.82$ & $[1.77,1.87]$ & $<1$ \\
$K=32$ & $43{,}591$ & $1.64$ & $3.17$ & D-UCB & $2.60$ & $[2.51,2.70]$ & $<1$ \\
$K=64$ & $67{,}252$ & $1.66$ & $2.13$ & D-UCB & $3.98$ & $[3.87,4.09]$ & $<1$ \\
$K=128$ & $97{,}024$ & $1.47$ & $1.63$ & D-UCB & $5.33$ & $[5.23,5.44]$ & $<1$ \\
$K=256$ & $144{,}311$ & $1.00$ & $1.23$ & D-UCB & $6.52$ & $[6.39,6.64]$ & $<1$ \\
$K=512$ & $140{,}662$ & $1.00$ & $1.16$ & SW-UCB & $7.91$ & $[7.84,7.98]$ & $<1$ \\
\bottomrule
\end{tabular}
\caption{Tuned methods in the budget and arm sweeps at $T=10^6$. We average over $120$ test paths after tuning each window on $20$ development paths. Quantum regret uses the idealized cost. The next two columns divide the regret of the classical surrogate and SE-restart by quantum regret. The best baseline is the method using sampled rewards with the lowest mean regret on the development paths. We report quantum regret relative to this baseline and the break-even cost $c^\star$.}
\label{tab:leader-swap}
\end{table}

\subsubsection{Varying the horizon on the switching-leader family}\label{app:exp-horizon}

To study how regret scales with $T$, we use mean paths inspired by the classical lower bound. Every arm has mean $\tfrac12$ except the leader, whose mean is $\tfrac12+g$ with $g=(K\sigma^2V_T/T)^{1/3}$. Every $gT/V_T$ rounds, a new leader is drawn uniformly from the other arms. Uniform random play incurs regret of order $gT(1-1/K)$, which grows as $T^{2/3}$ for fixed $K$, $\sigma$ and $V_T$. If a learner's regret grew as $\sqrt{T}$, its regret relative to random play would decline as $T^{-1/6}$. We use this slope as a benchmark. With our additive noise, the leader and the other arms have disjoint reward supports between switches. The classical lower bound therefore need not apply to these instances.

We test $T\in\{10^6,10^7,10^8,10^9\}$ with $K=8$, $\sigma=\tfrac14$ and $V_T\in\{30,250\}$. We vary the quantum cost multiplier up to $c=1024$ and use $20$ development paths and $60$ test paths per point. Both surrogates use $\delta=0.02$ at every $T$. The cost model omits the $\log(1/\delta)$ factor, so lowering $\delta$ would otherwise improve reliability at no additional cost. We divide each method's regret by the exact regret of uniform random play on the same path.

\begin{figure}[!htbp]
\centering
\includegraphics[width=\textwidth]{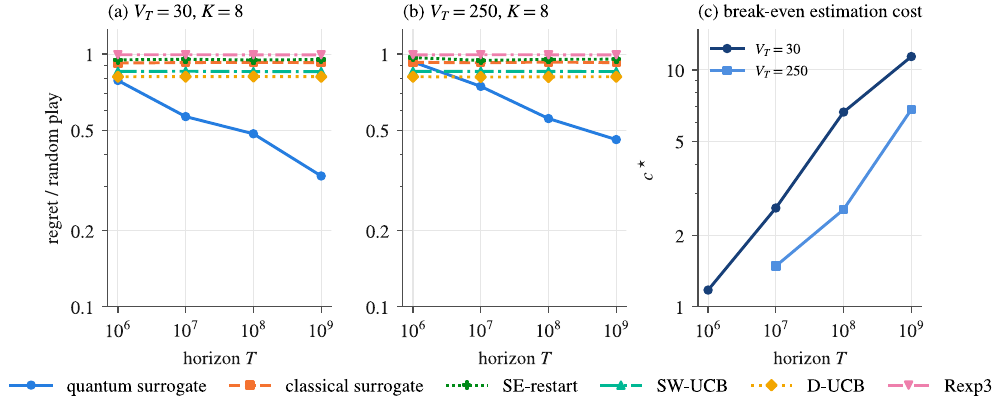}
\caption{Regret relative to uniform random play as the horizon grows in the switching-leader family ($K=8$, $\sigma=\tfrac14$). We tune each method on $20$ development paths and evaluate it on $60$ test paths. Panels (a) and (b) use $V_T=30$ and $V_T=250$, respectively. Panel (c) shows the break-even cost $c^\star$, the multiplier of $\lceil\sigma/\varepsilon\rceil$ at which the quantum surrogate and the best tuned classical method (discounted UCB at every point) have equal mean regret. We omit the point at $T=10^6$ and $V_T=250$ because the multiplier is below $1$.}
\label{fig:horizon-cost}
\end{figure}

Table~\ref{tab:horizon} and Figure~\ref{fig:horizon-cost} give the full results for Figure~\ref{fig:scaling}(d). Each classical method incurs a nearly constant fraction of the regret of random play. The slopes of $\log(\text{regret}/\text{random play})$ against $\log T$ are below $0.0015$ in magnitude, with bootstrap intervals inside $\pm0.002$. Discounted UCB has the lowest classical ratio at every point, about $0.81$. The classical surrogate stays between $0.92$ and $0.93$.

The quantum surrogate's ratio falls from $0.79$ to $0.33$ at $V_T=30$ and from $0.93$ to $0.46$ at $V_T=250$. The fitted slopes, with bootstrap intervals in brackets, are $-0.120$ $[-0.121,-0.120]$ and $-0.105$ $[-0.105,-0.105]$, respectively. Both declines are slower than the asymptotic prediction of $-\tfrac16$. The break-even cost $c^\star$ grows as $T^{0.34}$ and $T^{0.33}$ for the two budgets. Both are close to the $T^{1/3}$ dependence predicted by equating the two rates, which gives $c^\star\propto(T/V_T)^{1/3}$.

The observed break-even costs are still well below the $57$--$126$ calls per unit of $\sigma/\varepsilon$ that canonical amplitude estimation uses at $99\%$ confidence (Appendix~\ref{app:exp-request}). Extrapolating the fitted growth rates puts the earliest crossover beyond $T\approx10^{11}$ at $V_T=30$ and $6\cdot10^{11}$ at $V_T=250$. These horizons are optimistic. Matching the surrogates' failure probability per estimate, about $2\cdot10^{-4}$ at $T=10^9$, would require more calls. Even at $c=64$, near the low end of the circuit costs, the quantum surrogate incurs $0.98$ and $0.99$ times the regret of random play at $T=10^9$, compared with $0.81$ for discounted UCB.

\begin{table}[!htbp]
\centering
\small
\setlength{\tabcolsep}{4pt}
\begin{tabular}{rr cccccc cc c}
\toprule
& & \multicolumn{6}{c}{Regret relative to random play} & \multicolumn{2}{c}{Quantum $\div$ D-UCB} & \\
\cmidrule(lr){3-8}\cmidrule(lr){9-10}
$T$ & $V_T$ & quantum & classical & SE-restart & SW-UCB & D-UCB & Rexp3 & ratio & $95\%$ interval & $c^\star$ \\
\midrule
$10^{6}$ & $30$ & $0.786$ & $0.922$ & $0.948$ & $0.853$ & $0.813$ & $0.994$ & $0.97$ & $[0.96,0.97]$ & $1.2$ \\
$10^{6}$ & $250$ & $0.931$ & $0.927$ & $0.968$ & $0.854$ & $0.814$ & $0.993$ & $1.14$ & $[1.14,1.15]$ & $<1$ \\
\addlinespace
$10^{7}$ & $30$ & $0.566$ & $0.925$ & $0.954$ & $0.855$ & $0.814$ & $0.993$ & $0.70$ & $[0.69,0.70]$ & $2.6$ \\
$10^{7}$ & $250$ & $0.745$ & $0.923$ & $0.944$ & $0.854$ & $0.811$ & $0.994$ & $0.92$ & $[0.92,0.92]$ & $1.5$ \\
\addlinespace
$10^{8}$ & $30$ & $0.484$ & $0.928$ & $0.947$ & $0.853$ & $0.815$ & $0.993$ & $0.59$ & $[0.59,0.59]$ & $6.6$ \\
$10^{8}$ & $250$ & $0.556$ & $0.930$ & $0.953$ & $0.854$ & $0.812$ & $0.993$ & $0.68$ & $[0.68,0.68]$ & $2.6$ \\
\addlinespace
$10^{9}$ & $30$ & $0.329$ & $0.924$ & $0.951$ & $0.852$ & $0.813$ & $0.993$ & $0.40$ & $[0.40,0.41]$ & $11.4$ \\
$10^{9}$ & $250$ & $0.459$ & $0.924$ & $0.954$ & $0.853$ & $0.814$ & $0.993$ & $0.56$ & $[0.56,0.56]$ & $6.8$ \\
\bottomrule
\end{tabular}
\caption{Horizon sweep in Figure~\ref{fig:scaling}(d) at $K=8$ and $\sigma=\tfrac14$. We average over $60$ test paths after tuning each window on $20$ development paths. The quantum and classical columns use the surrogates in Figure~\ref{fig:scaling}(a) at their idealized costs. D-UCB has the lowest classical regret on the development paths at every point. The last column gives the break-even cost $c^\star$.}
\label{tab:horizon}
\end{table}

\clearpage
\renewcommand{\floatpagefraction}{0.5}

%% file: appendix/J-superposition.tex
\section{Querying Arms in Superposition and a Possible $\ell_2$ Bound}\label{app:coherent}
We briefly consider the stronger coherent oracle mentioned in Section~\ref{sec:model}, which allows the learner to query $\sum_a|a\rangle\langle a|\otimes\mathcal{O}_{a,t}$ with the arm register in superposition. Finding the needle among $K$ arms then becomes a search in which the time needed to check an arm depends on its deviation bound. By Lemma~\ref{lem:check} the check takes $t_k=\Theta(\max\{1,\sigma_k/\varepsilon\})$ queries. Variable-time quantum search costs $\Otil(\lVert t\rVert_2)$ \citep{ambainis2010search,ambainis2012variable}. When $\varepsilon\le\min_k\sigma_k$, the cost reduces to $\Otil(\lVert\sigma\rVert_2/\varepsilon)$. Applying the same budget calculation suggests a regret rate of $\Otil(\sqrt{\lVert\sigma\rVert_2 V_T T})$. Outside this regime each check still requires at least one query, giving the cost $\varepsilon^{-1}\sqrt{\sum_k\max\{\varepsilon,\sigma_k\}^2}$. We leave both a proof of the suggested rate and a lower bound for this stronger model open.

%% file: appendix/K-related-work.tex
\section{Extended Related Work}\label{app:related}
This appendix places our work in the wider bandit literature. The introduction covers the closest work on non-stationary and quantum bandits; here we add the classical background, the main variants of the model, and further work on drift and on quantum estimation.

\paragraph{Stochastic bandits.}
The model goes back to \citet{thompson1933likelihood}, who proposed assigning patients to two treatments by sampling from the posterior, and to \citet{robbins1952some}, who posed it as a problem in the sequential design of experiments. For discounted Bayesian bandits, \citet{gittins1979bandit} showed that an index policy is optimal. In the frequentist setting, \citet{lai1985asymptotically} proved that the regret of every consistent policy grows at least logarithmically in $T$, with a constant set by the Kullback--Leibler divergences between arms, and gave policies that attain this rate. \citet{auer2002finite} showed that UCB1 has logarithmic regret at every finite horizon, and \citet{auer2002nonstochastic} proved that no policy has worst-case regret below order $\sqrt{KT}$. Thompson sampling \citep{russo2018tutorial} and successive elimination \citep{evendar2006action} are the other standard strategies; Algorithm~\ref{alg:elim} is a quantum version of successive elimination. Books and surveys include \citet{berry1985bandit}, \citet{bubeck2012regret}, \citet{slivkins2019introduction} and \citet{lattimore2020bandit}. In all of these analyses, separating two arms whose means differ by $\Delta$ costs about $\sigma^2/\Delta^2$ samples. Quantum mean estimation lowers this cost to about $\sigma/\Delta$ queries (Lemma~\ref{lem:check}), and our results follow how this saving interacts with drift.

\paragraph{Applications and variants.}
Bandit algorithms have been applied to clinical trials \citep{thompson1933likelihood,press2009bandit,villar2015multi}, news recommendation \citep{li2010contextual}, the ranking of search results \citep{radlinski2008learning} and channel allocation in cognitive radio networks \citep{gai2010learning}. Many variants change what the learner can choose or observe. Contextual and linear bandits share information across arms through features \citep{li2010contextual,dani2008linear}. Lipschitz bandits place the arms in a metric space and assume that the mean reward is Lipschitz \citep{kleinberg2008multi,kleinberg2019bandits}, and \citet{chakraborty2026multi} extend this model to several players who receive no reward when they collide. \citet{rege2027decentralized} let players collide whenever their points lie within a fixed distance of each other. In feedback-graph bandits, playing an arm also reveals the rewards of its neighbors \citep{mannor2011bandits,alon2017nonstochastic}. In graph bandits, the learner moves along edges and can play only its current node or a neighbor, on a fixed graph \citep{zhang2023multi,paschalidis2024cooperative} or on a graph whose edges change over time \citep{rege2025bandit,chakraborty2026flickering,chakraborty2026learning}. Switching costs charge the learner each time it changes arms \citep{dekel2014bandits}. In incentivized exploration, a principal pays or informs myopic agents so that they explore \citep{frazier2014incentivizing,mansour2015bayesian,wang2018multi,sellke2023price}. Later work allows feedback that the payments bias \citep{liu2020incentivized}, non-stationary rewards \citep{chakraborty2024incentivized} and continuous arm spaces \citep{chakraborty2025incentivized}. In all of these models a pull returns one classical sample. We keep the plain multi-armed and linear models and change how rewards are accessed.

\paragraph{Non-stationary bandits.}
Work on changing rewards follows two models. In the switching model the means are piecewise constant. \citet{garivier2011switching} discount old samples or keep a sliding window. Change-detection methods restart the learner when a test on recent rewards fires \citep{liu2018change,cao2019nearly}, and \citet{auer2019adaptively} attain the optimal switching regret without knowing the number of changes. In the variation-budget model, \citet{besbes2014nonstationary,besbes2015nonstationary} established the minimax rate $\Thetil((KV_T)^{1/3}T^{2/3})$ and attained it by restarting EXP3 at fixed intervals. For linear bandits, \citet{cheung2019nonstationary} proved a lower bound of order $d^{2/3}B_T^{1/3}T^{2/3}$ and chose the window with a second bandit algorithm, and \citet{zhao2020simple} proposed restarting LinUCB periodically. \citet{wei2021nonstationary} turn a stationary algorithm into one that adapts to an unknown amount of drift. Windows, discounting and restarts all trade the bias of old samples against the variance of a short window. Quantum estimation lowers the cost of a fresh estimate, so in the moderate-drift regime the best restart interval is shorter than the classical one (Theorem~\ref{thm:mab-ub}).

\paragraph{Quantum estimation and quantum bandits.}
Quantum speedups for bandits rest on amplitude estimation \citep{brassard2002quantum}, which yields mean estimators that need quadratically fewer queries than classical sampling \citep{montanaro2015quantum,hamoudi2021quantum,kothari2023mean}. \citet{nayak1999quantum} show that this dependence on the accuracy cannot be improved. With coherent access to all arms, quantum algorithms speed up best-arm identification \citep{casale2020quantum,wang2021quantum}. In the oracle model we use, \citet{wan2023quantum} obtained regret $O(K\log T)$ for multi-armed bandits and $O(d^2\,\mathrm{polylog}\,T)$ for linear bandits, and \citet{liu2026quantum} proved that the minimax regret for multi-armed bandits is $\Theta(K\log(1+T/K))$. For learners that query one arm at a time, \citet{hu2026regret} prove lower bounds of order $K\sigma\log T$ for multi-armed bandits and $\sigma d\log T$ for linear bandits on the standard basis, where $\sigma$ bounds the standard deviation of every reward. The oracle model has been extended to kernelized rewards \citep{dai2023quantum,hikima2024quantum}, heavy-tailed rewards \citep{wu2023quantum}, Lipschitz bandits \citep{yi2025quantum} and sparse linear bandits \citep{HuSparse2025}. In the sparse setting, \citet{hu2027sparse} use quantum mean estimation to test groups of coordinates. Their algorithms achieve expected regret that grows only polylogarithmically with the horizon. The speedup depends on the access model. It disappears when the reward randomness enters through a quantum channel \citep{buchholz2025multiarmed}, and a separate line studies arms that are measurements of an unknown quantum state \citep{lumbreras2022multiarmed}. These works assume that the oracles stay fixed. With $V_T=0$, Theorem~\ref{thm:mab-ub} gives $\Otil(K)$, which matches the stationary rate of \citet{liu2026quantum} up to logarithmic factors. \citet{fanizza2023ultimate} characterize the quickest detection of a change in a stream of quantum states; combining such tests with quantum mean estimation is one route to windows that adapt to local drift.